\documentclass[10pt,twocolumn,letterpaper]{article}

\usepackage[pagenumbers]{cvpr}
\usepackage{pifont}
\usepackage{colortbl}
\usepackage{multirow}
\usepackage{tabularx}
\usepackage{array}

\definecolor{swgreen}{RGB}{40,145,90}
\definecolor{swred}{RGB}{205,72,72}
\definecolor{swamber}{RGB}{205,142,42}
\definecolor{swrow}{RGB}{242,245,248}

\newcommand{\cmark}{\textcolor{swgreen}{\ding{51}}}
\newcommand{\xmark}{\textcolor{swred}{\ding{55}}}
\newcommand{\pmark}{\textcolor{swamber}{$\triangle$}}

\newcolumntype{Y}{>{\centering\arraybackslash}X}

\newcommand{\bcmark}{\ding{51}}
\newcommand{\bxmark}{\ding{55}}

\definecolor{groupgray}{gray}{0.94}

\DeclareRobustCommand{\swname}{\mbox{\textnormal{\bfseries\scshape SeeWorld}}}

\usepackage{titletoc}

\usepackage{longtable}

\usepackage{makecell} % Multiline table headers in the appendix

\definecolor{cvprblue}{rgb}{0.21,0.49,0.74}
\usepackage[pagebackref,breaklinks,colorlinks,allcolors=cvprblue]{hyperref}

\def\confName{CVPR}
\def\confYear{2027}

\title{\begin{minipage}{\textwidth}
\setlength{\parskip}{5.5pt}
\hrule height 4pt
\vskip 0.25in
\vskip -\parskip
\centering
{\fontfamily{ptm}\fontsize{17}{20}\selectfont\bfseries \swname{}: From Solving Physics to Seeing Physics\par}
\vskip 0.29in
\vskip -\parskip
\hrule height 1pt
\vskip 0.09in
\end{minipage}}

\author{%
\begin{minipage}{0.96\textwidth}
\fontfamily{ptm}\fontsize{10}{11}\selectfont
\centering
\textbf{Kun Xiang}\textsuperscript{1}, \textbf{Yina Zhuang}\textsuperscript{1}, \textbf{Terry Jingchen Zhang}\textsuperscript{2},
\textbf{Bokai Zhou}\textsuperscript{1}, \textbf{Tao Su}\textsuperscript{1}\\
\textbf{Rishit Dagli}\textsuperscript{3}, \textbf{Haoyuan Li}\textsuperscript{1}, \textbf{Quanlin Chen}\textsuperscript{1},
\textbf{Boqi Chen}\textsuperscript{4}\\
\textbf{Wenyuan Jiang}\textsuperscript{4}, \textbf{Lijing Luo}\textsuperscript{1}, \textbf{Jingbin Tan}\textsuperscript{1},
\textbf{Xiaodan Liang}\textsuperscript{1}\\[4pt]
{\normalfont\fontfamily{ptm}\fontsize{10}{11}\selectfont
\textsuperscript{1}Sun Yat-sen University\quad
\textsuperscript{2}University of Oxford\\
\textsuperscript{3}University of Toronto\quad
\textsuperscript{4}ETH Zurich}
\end{minipage}%
}

\makeatletter
\g@addto@macro\@maketitle{%
\begin{minipage}{\textwidth}
    \captionsetup{type=figure}
    \centering
    \includegraphics[width=0.98\linewidth]{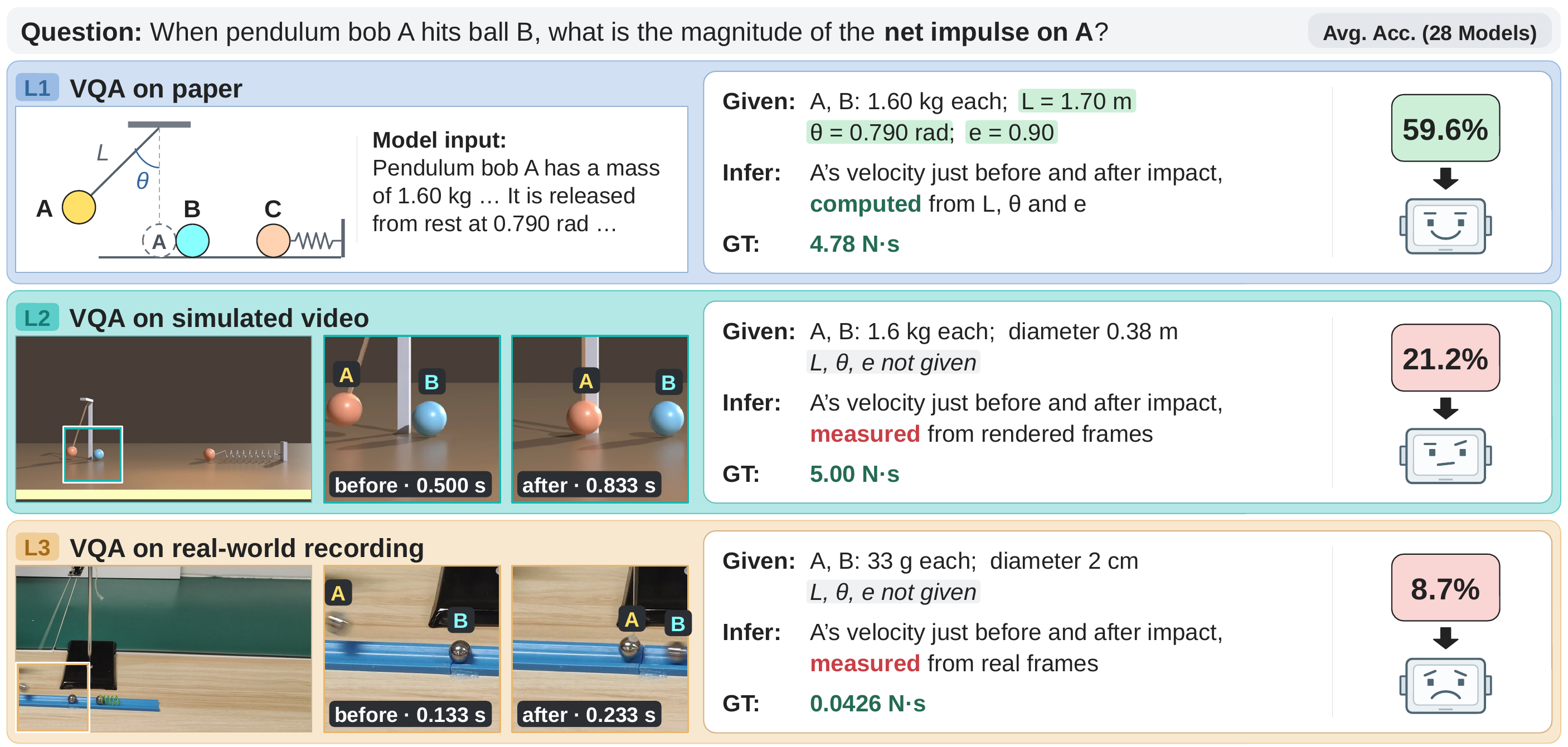}
    \caption{
    \textbf{Overview of \swname{}.} Physically aligned triplets with three levels: on paper (Level 1), simulated video (Level 2), and real-world recording (Level 3). Green marks given or derivable information in text; red marks those that must be inferred from visual.
    }
    \label{fig:overview}
\end{minipage}
\par\vspace{12pt}
}
\makeatother

\ExplSyntaxOn
\AddToHook{begindocument/end}{
  \NewCommandCopy{\OriginalRef}{\ref}
  \RenewDocumentCommand{\ref}{s m}{
    \IfBooleanTF{#1}
      {\OriginalRef*{#2}}
      {
        \group_begin:
        \regex_match:nnT {\A(fig|tab|table|app):} {#2}
          {\hypersetup{linkcolor=red}}
        \OriginalRef{#2}
        \group_end:
      }
  }
}
\ExplSyntaxOff

\begin{document}
\maketitle
\begin{abstract}

We introduce \textbf{\swname{}}, a benchmark for assessing how physical reasoning transfer across problem on-paper, simulated and real-world videos using 551 physically aligned problem triplets, each comprising a physics question on paper, a video of generated 3D simulation, and a real-world video recorded in our laboratory.
Within each triplet, these 3 questions are based on exactly the same physical scenario.
Our evaluation of frontier VLMs reveals that their strong performance on paper does not carry over to video,  particularly when relevant physical states need to be inferred from real-world dynamics. For example, GPT-6.1-Sol achieves 96.4\% accuracy on paper but only 25.6\% on corresponding real-world video questions, even with a 10\% error tolerance.
We further find that visual measurement is a major challenge for reasoning with simulated videos, while real-world failures more often involve selecting the wrong event or motion stage and applying inappropriate physical models that do not match the observed dynamics. We highlight that for models it's often much easier to solve a physics problem on paper than understanding the same law of physics in the real world, calling for more thorough investigation into the transfer dynamic of their physical reasoning capability.
\end{abstract}    
\section{Introduction}
\label{sec:intro}
Vision-language models (VLMs) have made substantial progress on IPhO\footnote{The International Physics Olympiad.}-style benchmarks~\cite{pmlr-v306-yu26ay,luo2026p1vl,huang2026perfect} where most relevant quantities and assumptions are explicitly given~\cite{he-etal-2024-olympiadbench,pmlr-v306-yu26ay,xu2026physelite}, yet operating in the physical world usually does not enjoy the same luxury: agents often need to first identify key physical assumptions under often imperfect observation, take measurement of key physical quantities before proceeding to derivation, computation and result interpretation~\cite{chow2025physbench,peng2026physvista,puyin2026quantiphy}.
This raises our key motivation: \emph{When models can ace Physics Olympiads, can they actually understand how the same physics work in the real world?}

Existing benchmarks address different parts of this question.
Scientific reasoning benchmarks evaluate problem solving on paper~\cite{wang2023scibench,xu2025ugphysics}, whereas visual perception benchmarks probe whether models can effectively process and utilize visual observations~\cite{xiang2026seephys,yi2019clevrer,bear2021physion,zheng2024contphy,chow2025physbench}.
More recent efforts extend quantitative evaluation to simulated and real-world videos~\cite{puyin2026quantiphy,mak2026physicsmind} or examine aligned modality transfer between text and static diagrams~\cite{xiang2026seephyspro}.
However, they do not jointly align textual, simulated, and real-world evidence for corresponding quantitative reasoning problems~\cite{puyin2026quantiphy,mak2026physicsmind,xiang2026seephyspro}.

% SeeWorld
To study this question, we introduce \textbf{\swname{}}, a benchmark of 551 physically aligned triplets across three levels: VQA on paper (Level~1), corresponding simulated video (Level~2), and real-world recording (Level~3).
Within each triplet, all 3 instances describe the same physical scenarios: 
Level~1 explicitly gives the conditions needed in IPhO-style QA, whereas Levels~2 and~3 require models to recover relevant physical states from video.

We conduct extensive experiments on 28 frontier VLMs, alongside specialized models for video reasoning and embodied understanding.
The results reveal a substantial gap between solving physics problems on paper and video-grounded physical reasoning. For example, GPT-6.1-Sol achieves 96.4\% accuracy on Level~1, 52.6\% on Level~2, and only 25.6\% on Level~3. Across all the evaluated models, at most 15.2\% of triplets are answered correctly at all three levels.

We further analyzed all the reasoning traces to better understand models fail. The most prominent failure mode at Level~2 is visual measurement, followed by selecting the wrong event or motion stage and applying physical models unsupported by the observed dynamics. At Level~3, errors are dominated by the latter two. Through controlled ablations, we also find that visual metric distance reasoning depends critically on jointly specifying physical scale and camera intrinsics. 
Moreover, reasoning traces diagnosis shows that correct final answers often mask flawed derivations. We also reveal attribution leakage in automated trace evaluation, where an LLM judge counts downstream consequences of an earlier mistake as independent defects. Our main contributions are:

\begin{itemize}

    \item We introduce \textbf{\swname{}}, a benchmark comprising 551 physically aligned triplets spanning paper, simulated video, and real-world recording, with matched object roles and queried physical quantities across levels.
    
    \item Our evaluations on 28 VLMs reveal sharp accuracy drops from paper to simulation and reality, alongside a bottleneck shift from visual measurement to event misalignment and unsupported physical assumptions, while controlled ablations show that metric distance reasoning critically requires both physical scale and camera intrinsics.

    \item Through process-level trace analysis, we show that correct final answers can mask flawed intermediate derivations and uncover attribution leakage in automated process judging.

\end{itemize}

\begin{table*}[!t]
\centering
\caption{
\textbf{Comparison with representative physical-reasoning benchmarks.}
\swname{} evaluates physical reasoning across textual, simulated, and real-world evidence using aligned triplets.
}

\label{tab:benchmark_comparison}

\vspace{2pt}
\small
\renewcommand{\arraystretch}{1.10}

\begin{tabularx}{0.94\textwidth}{
@{}
>{\raggedright\arraybackslash}p{0.18\textwidth}
YYYY
>{\centering\arraybackslash}p{0.14\textwidth}
>{\centering\arraybackslash}p{0.15\textwidth}
@{}
}
\toprule

\multirow{2}{*}{\textbf{Benchmark}}
& \multicolumn{4}{c}{\textbf{Evidence}}
& \multirow{2}{*}{
    \shortstack[c]{\textbf{Quantitative}\\[-1pt]\textbf{Reasoning}}
  }
& \multirow{2}{*}{
    \shortstack[c]{\textbf{Evidence}\\[-1pt]\textbf{Alignment}}
  }
\\

\cmidrule(lr){2-5}

&
\textbf{Text}
& \textbf{Diagram}
& \textbf{Sim.}
& \textbf{Real}
& &
\\

\midrule

UGPhysics~\cite{xu2025ugphysics}
& \cmark
& \xmark
& \xmark
& \xmark
& \pmark
& \xmark
\\

SeePhys~\cite{xiang2026seephys}
& \cmark
& \cmark
& \xmark
& \xmark
& \pmark
& \pmark
\\

SeePhys Pro~\cite{xiang2026seephyspro}
& \cmark
& \cmark
& \xmark
& \xmark
& \pmark
& \cmark
\\

CLEVRER~\cite{yi2019clevrer}
& \xmark
& \xmark
& \cmark
& \xmark
& \xmark
& \xmark
\\

Physion~\cite{bear2021physion}
& \xmark
& \xmark
& \cmark
& \xmark
& \xmark
& \xmark
\\

PhysBench~\cite{chow2025physbench}
& \xmark
& \xmark
& \cmark
& \cmark
& \xmark
& \xmark
\\

QuantiPhy~\cite{puyin2026quantiphy}
& \xmark
& \xmark
& \cmark
& \cmark
& \cmark
& \xmark
\\

PhysicsMind~\cite{mak2026physicsmind}
& \xmark
& \xmark
& \cmark
& \cmark
& \pmark
& \pmark
\\

PhysVista~\cite{peng2026physvista}
& \xmark
& \xmark
& \xmark
& \cmark
& \pmark
& \xmark
\\

\midrule

\rowcolor{swrow}
\multicolumn{1}{
@{}>{\columncolor{swrow}[0pt][\tabcolsep]\raggedright\arraybackslash}
p{0.18\textwidth}
}{\textbf{\swname{} (Ours)}}
& \cmark
& \xmark
& \cmark
& \cmark
& \cmark
& \multicolumn{1}{
>{\columncolor{swrow}[\tabcolsep][0pt]\centering\arraybackslash}
p{0.15\textwidth}@{}
}{\cmark}
\\

\bottomrule
\end{tabularx}

\vspace{3pt}

{\footnotesize
\cmark~Full coverage
\qquad
\pmark~Partial or subset-level coverage
\qquad
\xmark~Not covered
}

\end{table*}

\section{Related Work}
\label{sec:related_work}

\noindent\textbf{VQA on Paper.}
Physics reasoning benchmarks such as SciBench~\cite{wang2023scibench}, UGPhysics~\cite{xu2025ugphysics}, and PhysReason~\cite{zhang2025physreason} assess numerical problem solving from stated conditions and, where applicable, accompanying diagrams. Visual physics reasoning additionally requires models to recover task-relevant information from visual evidence. SeePhys~\cite{xiang2026seephys} evaluates physics problem solving with diverse diagrams, while SeePhys Pro~\cite{xiang2026seephyspro} examines whether reasoning remains reliable as critical information is progressively transferred from texts to images. Broader evaluations, including PhysBench~\cite{chow2025physbench} and DeepPhy~\cite{xu2026deepphy}, examine physical properties, relations, and reasoning in visual settings. These studies motivate evaluating both numerical correctness and the use of visual evidence.
\swname{} extends this investigation to dynamic observations through corresponding problems grounded in simulated and real-world videos.

\noindent\textbf{VQA on Simulated Video.}
Simulated environments enable controlled variation of physical conditions and access to ground-truth states~\cite{Greff_2022_CVPR}. IntPhys~\cite{riochet2018intphys} evaluates physical plausibility, CLEVRER~\cite{yi2019clevrer} probes descriptive, predictive, explanatory, and counterfactual reasoning, and PHYRE~\cite{bakhtin2019phyre} studies physical reasoning through action selection. CRAFT~\cite{ates2022craft} and Physion~\cite{bear2021physion} further examine causal interactions and prediction from observed dynamics. Physion++~\cite{tung2023physion++} emphasizes latent physical properties, while ContPhy~\cite{zheng2024contphy} extends reasoning to fluids, cloth, and other deformable materials. Simulation tools such as Kubric~\cite{Greff_2022_CVPR} support the construction of annotated physical scenes.
These resources provide controlled tests of physical reasoning, but performance within simulation alone does not establish reliability on real recordings.
\swname{} combines simulated scenes with corresponding textual QA pairs and real-world experiments to examine whether models retain their understanding of symbolically expressed physical laws.

\noindent\textbf{VQA on Real World Recording.}
Navigating the real world requires models to interpret physical processes under often imperfect observations. Early work, such as Physics 101~\cite{wu2016physics101}, learns physical object properties from unlabeled videos.
Recent benchmarks broaden evaluation to causal reasoning: CausalVQA~\cite{foss2506causalvqa} uses real-world videos to assess counterfactual, hypothetical, and anticipatory reasoning. QuantiPhy~\cite{puyin2026quantiphy} evaluates numerical estimates of size, velocity, and acceleration across simulated and real-world videos, while PhysicsMind~\cite{mak2026physicsmind} combines simulated and real mechanics settings for physical reasoning and prediction. IRIS~\cite{khanbayov2026iris} targets physical parameter estimation and governing-equation identification from real-world monocular video. PhysVista~\cite{peng2026physvista} evaluates physical perception, reasoning, and plausibility using both real-world and AI-generated videos.
Building on these directions, \swname{} aligns real-world questions with textual and simulated counterparts, enabling problem-level analysis of correctness and failure patterns across evidence settings.

\section{SeeWorld Benchmark}
\label{sec:methods}

\begin{figure*}[t]
    \centering
    \includegraphics[width=0.98\linewidth]{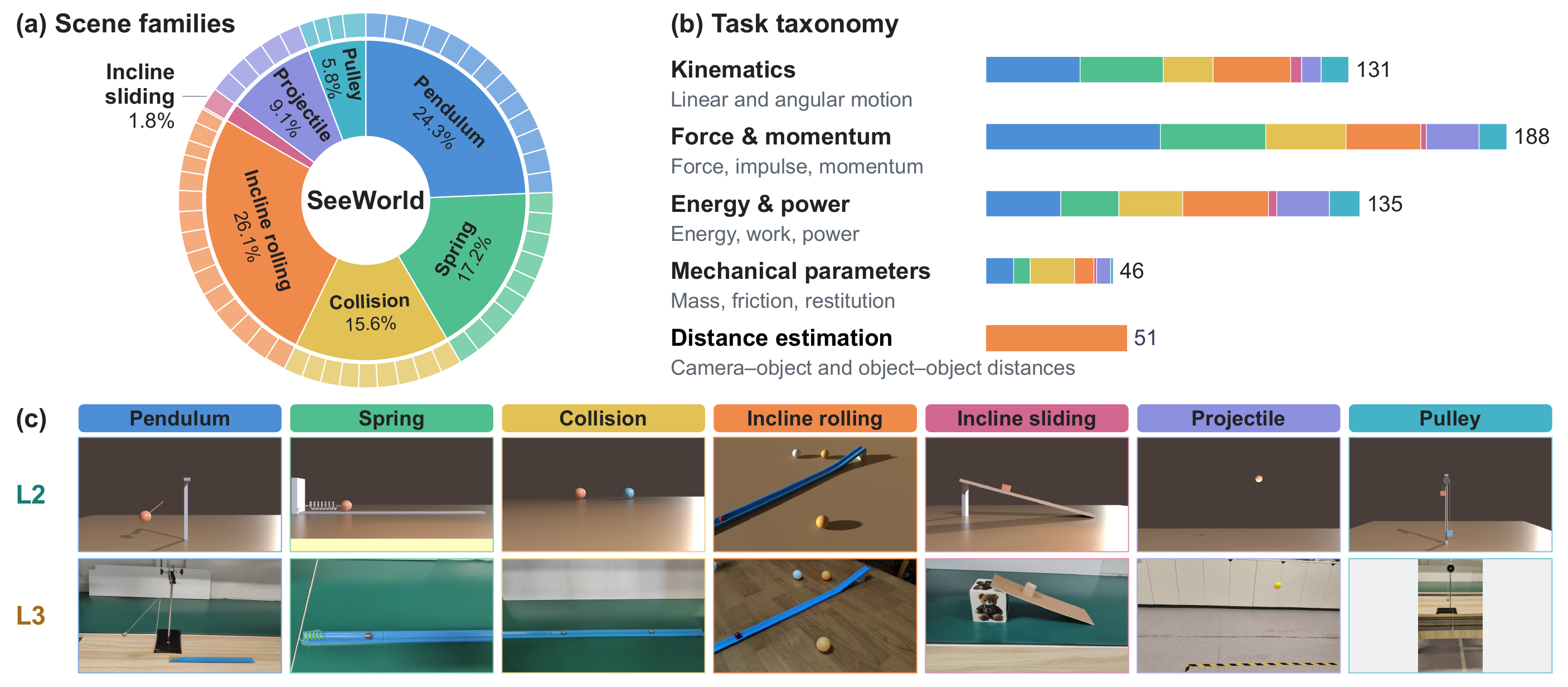}
    \caption{
    \textbf{Dataset statistics and representative video frames of \swname{}.}
    (a) Distribution of physically aligned triplets across seven mechanics families (inner ring) and paired scenes (outer ring).
    (b) Distribution across five task categories, with bars colored by mechanics family.
    (c) Representative paired video frames from Levels~2 and~3 across the seven mechanics families.
    }
    \label{fig:benchmark_statistics}
\end{figure*}

\subsection{Overview}
\label{sec:overview}

\noindent\textbf{Design Principle.}
\swname{} is a benchmark designed to evaluate physical reasoning across three levels: VQA on paper (Level~1), simulated video (Level~2), and real-world recording (Level~3).
Each physically aligned triplet contains one question at each level.
Within each triplet, the physical setup and question are aligned across the three levels.
The setups preserve the same object roles, relations, and interaction process, and the questions target the same physical quantity at corresponding stages, events, or time intervals. This design allows us to examine whether models reason consistently about the same physical phenomenon across different modalities.

Figure~\ref{fig:overview} illustrates the three levels with a physically aligned triplet.
Level~1 is text-only: the problem statement provides the conditions and numerical values needed to calculate the target quantity.
Level~2 combines a textual prompt containing the question and given conditions, such as object diameter, with a simulated video showing object motion and spatial configuration.
Level~3 replaces the simulated video with a recording of the corresponding real-world experiment under the same input protocol.
At Levels~2 and~3, the model identifies the relevant frames, estimates quantities not provided in the text, such as velocity, position, or distance, and combines these estimations with the given conditions to calculate the target quantity.
Across all three levels, the model returns an open numerical answer in the specified physical unit.

\noindent\textbf{Benchmark Statistics.}
Figure~\ref{fig:benchmark_statistics} summarizes the composition of \swname{}. 
It contains 551 physically aligned triplets (1,653 questions) constructed from 57 pairs of simulated and real-world scenes (114 videos).
Each scene pair supports multiple triplets targeting different objects, physical quantities, or stages of the physical process.
The benchmark covers seven families of classical mechanics.
We further group the triplets into five task categories: kinematics, force and momentum, energy and power, mechanical parameters, and distance estimation.

\subsection{Benchmark Construction}
\label{sec:benchmark_construction}

For each scene pair, we first define a physical scenario specifying the apparatus configuration, participating objects and their roles, interaction sequence, and key events or motion stages.
This scenario guides the construction of the corresponding simulated scene and real-world recording.

\noindent\textbf{Simulation and Recording.}
Level~2 scenes are rendered with the Omniverse RTX Renderer~\cite{nvidia_omniverse_rtx}, with NVIDIA PhysX~\cite{nvidia_physx} governing object motion and interactions.
For each scene, the simulator records the positions, orientations, and linear and angular velocities of the relevant objects over time.
These recorded states and rendered frames share the same simulation timeline, enabling each frame to be matched to its corresponding simulator state.
We then compute the Level~2 reference answers from these state trajectories using the corresponding physical relations.

\begin{table*}[t]
\centering
\caption{
Overall results on \swname{} for 28 models evaluated on 551 physically aligned triplets.
Level~1 uses exact numerical matching; Levels~2 and~3 use Accuracy@10\%.
Best and second-best results at each level are shown in \textbf{bold} and \underline{underlined} respectively.
}
\label{tab:main_results}

\footnotesize
\definecolor{swmainband}{gray}{0.965}
\newcommand{\swMainNum}[1]{\makebox[1.75em][r]{#1}}
\renewcommand{\arraystretch}{1.08}
\setlength{\tabcolsep}{5.2pt}

\begin{tabular}{@{}p{\dimexpr0.465\textwidth-8pt\relax}@{\hspace{16pt}}p{\dimexpr0.535\textwidth-8pt\relax}@{}}
\toprule
\begin{tabular}[t]{@{}>{\raggedright\arraybackslash}p{\dimexpr\linewidth-84pt-6\tabcolsep\relax}*{3}{>{\centering\arraybackslash}p{28pt}}@{}}
\textbf{General-Purpose Models} & \textbf{Level 1} & \textbf{Level 2} & \textbf{Level 3} \\
\end{tabular}
&
\begin{tabular}[t]{@{}>{\raggedright\arraybackslash}p{\dimexpr\linewidth-84pt-6\tabcolsep\relax}*{3}{>{\centering\arraybackslash}p{28pt}}@{}}
\textbf{Specialized Models} & \textbf{Level 1} & \textbf{Level 2} & \textbf{Level 3} \\
\end{tabular} \\
\midrule
\begin{tabular}[t]{@{}>{\raggedright\arraybackslash}p{\dimexpr\linewidth-84pt-6\tabcolsep\relax}*{3}{>{\centering\arraybackslash}p{28pt}}@{}}
\multicolumn{4}{l}{\cellcolor{swmainband}\color{black!85}\textit{Closed Source Models}} \\

GPT-6.1-Sol~\cite{openai2026gpt61sol} & \swMainNum{\textbf{96.4}} & \swMainNum{\underline{52.6}} & \swMainNum{\textbf{25.6}} \\
GPT-6-Astra~\cite{openai2026gpt6astra} & \swMainNum{\textbf{96.4}} & \swMainNum{50.5} & \swMainNum{\underline{23.0}} \\
GPT-6-Sol~\cite{openai2026gpt6sol_luna} & \swMainNum{94.6} & \swMainNum{49.7} & \swMainNum{18.7} \\
GPT-6-Luna~\cite{openai2026gpt6sol_luna} & \swMainNum{88.9} & \swMainNum{41.6} & \swMainNum{13.8} \\
Gemini-4-Argon~\cite{deepmind2026gemini4argon} & \swMainNum{\underline{96.2}} & \swMainNum{41.9} & \swMainNum{16.7} \\
Gemini-3.8-Flash~\cite{deepmind2026gemini38flash} & \swMainNum{94.4} & \swMainNum{39.0} & \swMainNum{17.4} \\
Gemini-3.5-Flash~\cite{deepmind2026gemini35flash} & \swMainNum{93.8} & \swMainNum{29.9} & \swMainNum{14.0} \\
Claude-Opus-5.5~\cite{anthropic2026opus55} & \swMainNum{\textbf{96.4}} & \swMainNum{\textbf{57.7}} & \swMainNum{22.1} \\
Claude-Sonnet-5~\cite{anthropic2026sonnet5} & \swMainNum{85.5} & \swMainNum{23.2} & \swMainNum{8.5} \\
\arrayrulecolor{black!40}
\cmidrule(lr){1-4}
\arrayrulecolor{black}
\multicolumn{4}{l}{\cellcolor{swmainband}\color{black!85}\textit{Open Source Models}} \\
Qwen3.8-27B~\cite{qwen2026qwen38} & \swMainNum{\textit{85.3}} & \swMainNum{\textit{27.0}} & \swMainNum{\textit{10.7}} \\
Qwen3.5-27B~\cite{qwen2026qwen35} & \swMainNum{78.6} & \swMainNum{16.7} & \swMainNum{10.0} \\
Qwen3.5-9B~\cite{qwen2026qwen35} & \swMainNum{50.8} & \swMainNum{8.2} & \swMainNum{3.8} \\
Qwen3-VL-32B-Thinking~\cite{bai2025qwen3} & \swMainNum{74.8} & \swMainNum{10.7} & \swMainNum{4.0} \\
Qwen3-VL-32B-Instruct~\cite{bai2025qwen3} & \swMainNum{62.6} & \swMainNum{14.2} & \swMainNum{6.2} \\
Qwen3-VL-8B-Instruct~\cite{bai2025qwen3} & \swMainNum{41.9} & \swMainNum{6.4} & \swMainNum{1.3} \\
\end{tabular}
&
{\renewcommand{\arraystretch}{1.152004}
\begin{tabular}[t]{@{}>{\raggedright\arraybackslash}p{\dimexpr\linewidth-84pt-6\tabcolsep\relax}*{3}{>{\centering\arraybackslash}p{28pt}}@{}}
\multicolumn{4}{l}{\cellcolor{swmainband}\color{black!85}\textit{Video Reasoning Models}} \\
OneThinker-8B~\cite{feng2026onethinker} & \swMainNum{\textit{34.1}} & \swMainNum{\textit{11.6}} & \swMainNum{\textit{5.3}} \\
VideoKR-Qwen3-VL-8B~\cite{fu2026videokr} & \swMainNum{22.1} & \swMainNum{11.3} & \swMainNum{3.3} \\
VideoKR-Qwen2.5-VL-7B~\cite{fu2026videokr} & \swMainNum{9.6} & \swMainNum{7.6} & \swMainNum{3.1} \\
Video-R2~\cite{maaz2025video} & \swMainNum{14.9} & \swMainNum{9.4} & \swMainNum{4.0} \\
\arrayrulecolor{black!40}
\cmidrule(lr){1-4}
\arrayrulecolor{black}
\multicolumn{4}{l}{\cellcolor{swmainband}\color{black!85}\textit{Embodied Models}} \\
Hy-Embodied-VLM-1.0~\cite{wang2607hy} & \swMainNum{\textit{68.4}} & \swMainNum{\textit{15.8}} & \swMainNum{\textit{8.3}} \\
Cosmos-Reason2-32B~\cite{nvidia2026cosmosreason2} & \swMainNum{54.8} & \swMainNum{9.6} & \swMainNum{1.6} \\
Cosmos-Reason2-8B~\cite{nvidia2026cosmosreason2} & \swMainNum{32.5} & \swMainNum{8.7} & \swMainNum{2.7} \\
Cosmos3-Super (Reasoner)$^{\dagger}$~\cite{agarwal2026cosmos} & 
\swMainNum{47.4} & \swMainNum{13.4} & \swMainNum{4.5} \\
\mbox{Cosmos3-Super (Reasoner + Generator)$^{\dagger}$~\cite{agarwal2026cosmos}} & \swMainNum{48.5} & \swMainNum{7.8} & \swMainNum{4.4} \\
Cosmos3-Nano~\cite{agarwal2026cosmos} & \swMainNum{25.8} & \swMainNum{8.3} & \swMainNum{3.1} \\
RynnBrain1.1-9B~\cite{li2026rynnbrain} & \swMainNum{28.1} & \swMainNum{3.8} & \swMainNum{2.2} \\
RynnBrain-8B~\cite{dang2026rynnbrain} & \swMainNum{15.2} & \swMainNum{5.3} & \swMainNum{2.4} \\
RynnUnify-Reasoner-8B~\cite{zhu2026rynnunify} & \swMainNum{32.1} & \swMainNum{10.3} & \swMainNum{3.6} \\

\end{tabular}} \\
\bottomrule
\end{tabular}

\vspace{2pt}
{\footnotesize\raggedright
$^{\dagger}$ For Cosmos3-Super, we evaluate the Reasoner alone and the Reasoner together with the Generator.\par}

\end{table*}

\noindent\textbf{Real-World Experiments.}
At Level~3, we build the corresponding physical setup and record the motion of the objects. 
To recover metric positions and distances from the videos, we calibrate the cameras to estimate their intrinsic parameters and lens distortion coefficients~\cite{zhang2000flexible}. 
When the motion is planar, we annotate object positions in Tracker~\cite{tracker_software} and map them to metric coordinates using a homography~\cite{hartley2004multiple}.
The recovered positions are then combined with frame timestamps to reconstruct the object trajectories.
For questions involving distance estimation, we triangulate sphere centers from synchronized camera views~\cite{hartley2004multiple}, and use the 3D coordinates to compute the distance from the camera center to a sphere center or between two sphere centers.
We then compute the Level~3 reference answers from the reconstructed trajectories, distances, and recorded physical parameters.

\noindent\textbf{Question Construction and Verification.}
From each pair of visual scenes, we select corresponding events or motion stages and formulate questions for Levels~2 and~3 targeting the same physical quantity.
Afterwards, we construct the Level~1 counterpart from the same physical scenario specification. 
The Level~1 question preserves the object roles and relations, interaction process, queried event or motion stage, and target physical quantity, while providing the conditions needed for calculation in text.
The resulting questions and candidate solutions are manually reviewed for physical correctness and correspondence across the three levels.
Final Level~1 answers are recomputed from the stated conditions, and the Level~2 and Level~3 answers are checked against the recorded simulator states and calibrated measurements respectively.

\section{Experiments}
\label{sec:experiments}

% 4.1节
\subsection{Evaluation Protocol}
\label{sec:evaluation_protocol}

To assess physical reasoning across the physically aligned triplets, our evaluation includes 28 VLMs, comprising 15 general-purpose models and 13 specialized models.
The general-purpose set includes proprietary models from the GPT, Gemini, and Claude families, along with open-weight models from the Qwen series.
The specialized models span video reasoning and embodied reasoning (as listed in Table~\ref{tab:main_results}).
Each model is evaluated zero-shot on all 1,653 questions from the 551 aligned triplets. 
Level~1 uses only the textual problem. 
At Levels~2 and~3, the textual prompt is accompanied by sampled frames from the corresponding simulated video or real-world recording.
Each sampled frame is paired with its timestamp.

We adopt LMMS-Eval~\cite{zhang2025lmms} as our codebase for evaluation and apply deterministic rules to parse numerical answers.
Level~1 is scored by exact numerical matching under the prescribed significant-digit rule, and Levels~2 and~3 use Accuracy@10\%, with predictions counted as correct when the relative error is at most 10\%.
Model versions, prompts, generation settings, frame-sampling procedures, and answer parsing details are provided in Appendix~\ref{app:model_versions}--Appendix~\ref{app:answer_parsing}.

\begin{table}[t]
\centering
\definecolor{swjointband}{gray}{0.965}
\caption{Joint correctness profiles for 551 aligned triplets and 14 representative models. Only profiles with correct answers at Level~1 are shown.
Each profile indicates correctness at Levels~1/2/3 (\bcmark{} correct; \bxmark{} incorrect).Values are percentages,with the largest value in each column shown in \textbf{bold}. Results for all 28 models are in Appendix \ref{app:supp_results}.}
\label{tab:cross_level_consistency}

\footnotesize
\newcommand{\swJointNum}[1]{\makebox[1.75em][r]{#1}}
\renewcommand{\arraystretch}{1.08}
\setlength{\tabcolsep}{1.2pt}

\begin{tabular*}{\linewidth}{@{\extracolsep{\fill}}lcccc@{}}
\toprule
\textbf{Model}
& \bcmark\,\bcmark\,\bcmark
& \bcmark\,\bcmark\,\bxmark
& \bcmark\,\bxmark\,\bcmark
& \bcmark\,\bxmark\,\bxmark \\
\midrule

\rowcolor{swjointband}
\multicolumn{5}{l}{\textit{Proprietary Models}} \\
GPT-6.1-Sol~\cite{openai2026gpt61sol} & \swJointNum{13.8} & \swJointNum{37.9} & \swJointNum{\textbf{11.4}} & \swJointNum{33.2} \\
GPT-6-Sol~\cite{openai2026gpt6sol_luna} & \swJointNum{10.3} & \swJointNum{36.8} & \swJointNum{7.8} & \swJointNum{39.6} \\
GPT-6-Luna~\cite{openai2026gpt6sol_luna} & \swJointNum{6.9} & \swJointNum{31.4} & \swJointNum{6.4} & \swJointNum{44.3} \\
Gemini-4-Argon~\cite{deepmind2026gemini4argon} & \swJointNum{6.2} & \swJointNum{34.7} & \swJointNum{10.3} & \swJointNum{45.0} \\
Gemini-3.8-Flash~\cite{deepmind2026gemini38flash} & \swJointNum{7.6} & \swJointNum{30.3} & \swJointNum{9.3} & \swJointNum{47.2} \\
Claude-Opus-5.5~\cite{anthropic2026opus55} & \swJointNum{\textbf{15.2}} & \swJointNum{\textbf{41.0}} & \swJointNum{6.4} & \swJointNum{33.8} \\

\addlinespace[1pt]
\rowcolor{swjointband}
\multicolumn{5}{l}{\textit{Open-Weight Models}} \\
Qwen3.8-27B~\cite{qwen2026qwen38} & \swJointNum{4.4} & \swJointNum{20.7} & \swJointNum{5.3} & \swJointNum{55.0} \\
Qwen3-VL-32B-Thinking~\cite{bai2025qwen3} & \swJointNum{1.5} & \swJointNum{8.9} & \swJointNum{2.2} & \swJointNum{\textbf{62.3}} \\
Qwen3-VL-32B-Instruct~\cite{bai2025qwen3} & \swJointNum{0.9} & \swJointNum{10.0} & \swJointNum{3.3} & \swJointNum{48.5} \\
Qwen3-VL-8B-Instruct~\cite{bai2025qwen3} & \swJointNum{0.5} & \swJointNum{3.4} & \swJointNum{0.4} & \swJointNum{37.6} \\

\addlinespace[1pt]
\rowcolor{swjointband}
\multicolumn{5}{l}{\textit{Specialized Models}} \\
OneThinker-8B~\cite{feng2026onethinker} & \swJointNum{0.7} & \swJointNum{5.1} & \swJointNum{1.3} & \swJointNum{27.0} \\
Hy-Embodied-VLM-1.0~\cite{wang2607hy} & \swJointNum{2.7} & \swJointNum{10.2} & \swJointNum{3.4} & \swJointNum{52.1} \\
Cosmos-Reason2-32B~\cite{nvidia2026cosmosreason2} & \swJointNum{1.1} & \swJointNum{7.3} & \swJointNum{0.4} & \swJointNum{46.1} \\
RynnBrain1.1-9B~\cite{li2026rynnbrain} & \swJointNum{0.2} & \swJointNum{0.9} & \swJointNum{0.5} & \swJointNum{26.5} \\
\bottomrule
\end{tabular*}
\end{table}

\subsection{Benchmark Results}
\label{sec:benchmark_results}

\noindent\textbf{Performance across levels.} 
Results in Table~\ref{tab:main_results} show the average accuracy is highest at Level~1, where the required physical states are provided explicitly, and drops once the states must be inferred from visual observations.
Even the strongest models, including Claude-Opus-5.5, GPT-6.1-Sol, and GPT-6-Astra, achieve 96.4\% accuracy at Level~1 and above 50\% on Level~2, yet reach only 22.1\%--25.6\% on Level~3. 
Across all evaluated models, only these three exceed 20\% accuracy on real-world recording.

Model rankings also change across different levels.
GPT-6-Luna and Claude-Sonnet-5 outperform Gemini-3.8-Flash and Qwen3.5-27B on Level~2, but both orderings reverse on Level~3. 
Within the Qwen3-VL-32B pair, the Thinking variant improves Level~1 accuracy by 12.8 percentage points over the Instruct variant and performs worse at Levels~2 and~3, showing that its Level~1 gain does not carry over to the visual levels.

To examine how performance varies with model scale, we compare different model sizes within the same family.
For Qwen3.5, moving from 9B to 27B improves accuracy by 27.8, 8.5, and 6.2 percentage points across the three levels.
Qwen3-VL-Instruct shows the same pattern, with the 32B model outperforming the 8B model at all three levels and achieving its largest gain on Level~1.
Across both families, the gain from the larger model becomes smaller from Level~1 to Level~3.

\noindent\textbf{Specialized vs.\ Base Models.}
The evaluated specialized models show varying performance relative to their general-purpose counterparts. OneThinker-8B, VideoKR-Qwen3-VL-8B, and RynnUnify-Reasoner-8B outperform Qwen3-VL-8B-Instruct on both levels, while scoring lower only at Level~1. In contrast, Cosmos-Reason2-32B and RynnBrain1.1-9B score below their respective Qwen counterparts on all three levels. Among all evaluated specialized models, Hy-Embodied-VLM-1.0 achieves the highest accuracy on both visual levels, but remains below Qwen3.8-27B. Together, these results show that some specialized models attain stronger simulated/real-world understanding capability than their general-purpose counterparts, while this advantage does not extend to text-only reasoning.

\begin{figure}[!t]
    \centering
    \includegraphics[width=\columnwidth]{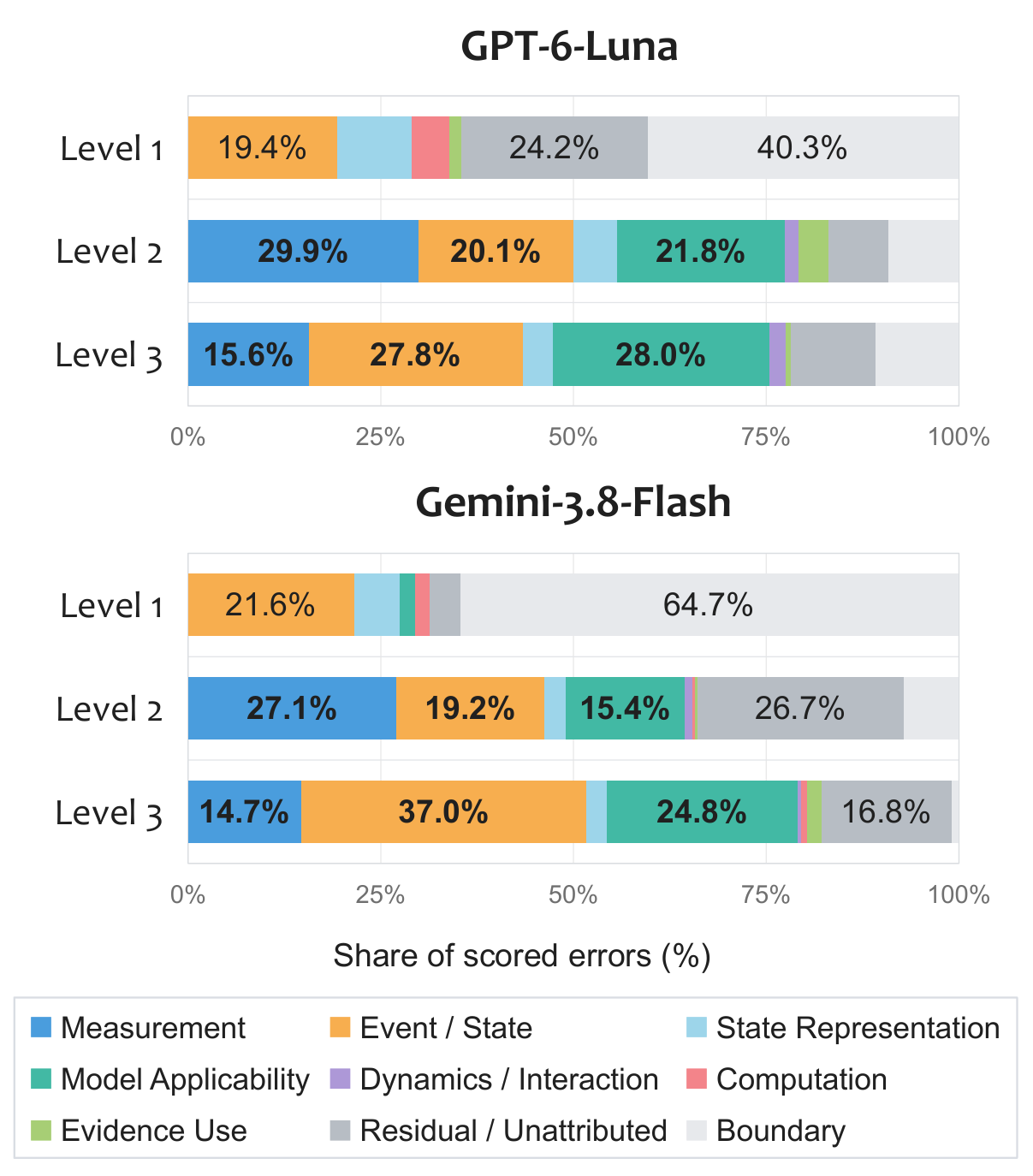}
    \caption{
    Failure distributions for GPT-6-Luna and Gemini-3.8-Flash across Levels~1--3.
    Percentages are computed relative to the total number of scored errors for each model at each level.
    \emph{Residual / Unattributed} combines residual, unattributed, and unresolved cases;
    \emph{Boundary} denotes scoring, reference, or problem-boundary cases outside the seven failure families.}
    \label{fig:failure_distribution}
\end{figure}

\begin{figure*}[!t]
    \centering
    \includegraphics[width=\textwidth]{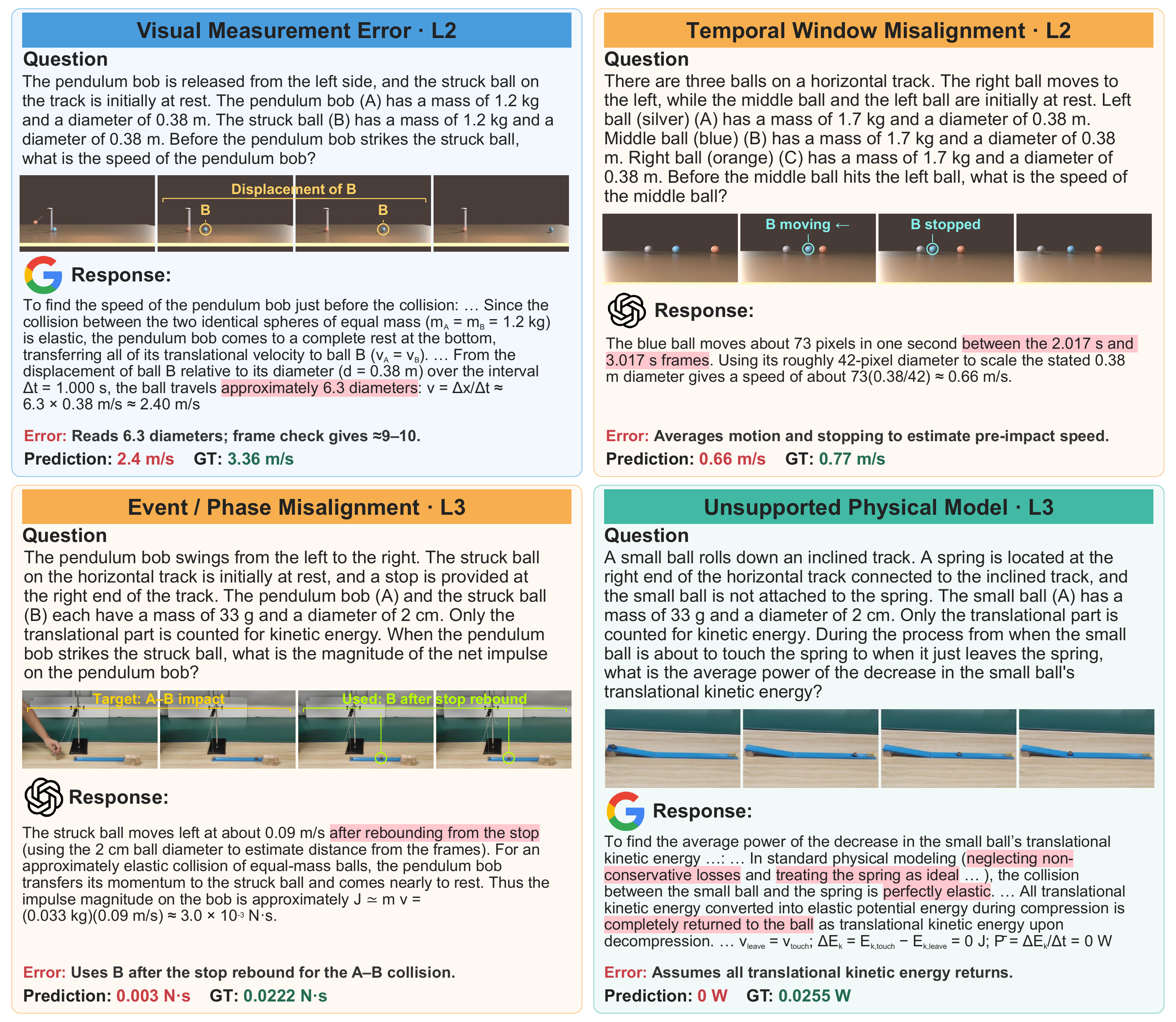}
    \caption{
    Representative failure cases from GPT-6-Luna and Gemini-3.8-Flash at Levels~2 and~3.
    Highlighted passages in the model responses mark the reasoning associated with each failure.
    }
    \label{fig:failure_cases}
\end{figure*}

\noindent\textbf{Performance Gap on Aligned Triplets.}
Table~\ref{tab:cross_level_consistency} reports the four joint correctness profiles for triplets answered correctly at Level~1, showing whether the corresponding questions at Levels~2 and~3 are also answered correctly.
Across all 28 evaluated models, at most 15.2\% of the aligned triplets are answered correctly at all three levels (\bcmark\,\bcmark\,\bcmark). 
Among all triplets answered correctly at Level~2, only 2.2\%--26.5\% remain correct on their aligned Level~3 instances, with GPT-6.1-Sol reaching the highest preservation rate. 
These results reveal a substantial sim-to-real gap in current models, suggesting that their physical understanding does not yet generalize from solving textual problems to reasoning about the real world.

\subsection{Scale and FOV Sensitivity}
\label{sec:metric_distance}
While most tasks follow the overall degradation trend across evidence levels, distance estimation presents a notable exception.
It exhibits a different Level~2--Level~3 improvement from the benchmark overall. Under our standard setting, which specifies the ball diameter as a scale reference while withholding the camera's horizontal field of view (FOV), 17 of the 28 evaluated models achieve higher accuracy at Level~3 than at Level~2. To test whether missing camera intrinsics explain this Level~2 bottleneck, we evaluate GPT-6.1-Sol, GPT-6-Astra, and Qwen3.8-27B across four conditions that systematically ablate the ball diameter and FOV.

\begin{table}[!t]
\centering
\caption{
We ablate the diameter of ball as referential object and the camera's horizontal field of view (FOV).
Values are mean Acc@10\% over three runs on the same 51 distance estimate triplets.
Bold indicates the best result in each row.
}
\label{tab:depth_scale_camera}
\definecolor{swjointband}{gray}{0.965}

\footnotesize
\renewcommand{\arraystretch}{1.08}
\setlength{\tabcolsep}{4pt}

\begin{tabular*}{\linewidth}{@{\extracolsep{\fill}}lcccc@{}}
\toprule
\textbf{Level}
& \textbf{None}
& \textbf{Diameter}
& \textbf{FOV}
& \textbf{Both} \\
\midrule

\rowcolor{swjointband}
\multicolumn{5}{l}{\textit{GPT-6.1-Sol}} \\
Level~2
& 4.6
& 19.0
& 25.5
& \textbf{54.2} \\
Level~3
& 35.9
& 57.5
& 51.0
& \textbf{60.8} \\

\addlinespace[2pt]

\rowcolor{swjointband}
\multicolumn{5}{l}{\textit{GPT-6-Astra}} \\
Level~2
& 4.6
& 16.3
& 24.8
& \textbf{69.3} \\
Level~3
& 32.7
& 57.5
& 48.4
& \textbf{61.4} \\

\addlinespace[2pt]

\rowcolor{swjointband}
\multicolumn{5}{l}{\textit{Qwen3.8-27B}} \\
Level~2
& 10.5
& 11.1
& 11.1
& \textbf{32.7} \\
Level~3
& 12.4
& 20.9
& 13.1
& \textbf{32.0} \\

\bottomrule
\end{tabular*}
\end{table}

As shown in Table~\ref{tab:depth_scale_camera}, explicitly providing FOV yields far larger gains at Level~2 than at Level~3. Adding FOV to the standard diameter-only condition boosts Level~2 accuracy by 21.6--53.0 percentage points across the three models, compared with only 3.3--11.1 points at Level~3. Providing both cues shrinks the absolute Level~2--Level~3 gap from 9.8--41.2 points to 0.7--7.9 points, enabling GPT-6-Astra and Qwen3.8-27B to outperform their Level~3 scores at Level~2. Notably, the Level~3 advantage still holds when neither cue is supplied, confirming that this inversion is not merely an artifact of providing the ball diameter alone.

Moreover, the two cues exhibit strong synergy at Level~2, where joint provision improves accuracy by 21.6--44.5 points over the better single-cue condition across all models, versus 3.3--11.1 points at Level~3. Inspecting responses under single-cue settings explains this disparity. When only the ball diameter is given, GPT-6.1-Sol and GPT-6-Astra hallucinate camera FOV or focal length values, with much larger deviations from true camera settings at Level~2 than at Level~3. Conversely, when only FOV is given, both models guess the ball's physical size with greater error at Level~2. Thus, reliable metric distance estimation at Level~2 critically requires specifying both physical scale and camera intrinsics.

% 4.4节
\subsection{Failure Mode Analysis}
\label{sec:failure_modes}

To examine how visually grounded physical reasoning fails, we conduct a detailed error analysis of GPT-6-Luna and Gemini-3.8-Flash on the 500 problem triplets.
We identify seven major error types: visual measurement, event and temporal alignment, object and state representation, physical modeling and unsupported assumptions, dynamics and interaction reasoning, numerical calculation, and failure to use available evidence or constraints. Residual and boundary cases are tracked separately. Figure~\ref{fig:failure_distribution} compares the error distributions across evidence levels.
At Level~2, \textit{visual measurement} is a primary bottleneck, accounting for 29.9\% of scored errors for GPT-6-Luna and 27.1\% for Gemini-3.8-Flash.
At Level~3, these shares decrease to 15.6\% and 14.7\%.
In contrast, \textit{event and temporal alignment} and \textit{physical modeling and unsupported assumptions} become more prominent, jointly comprising 55.8\% and 61.8\% of Level~3 errors.

\noindent\textbf{Event and Temporal Misalignment.}
One recurring pattern is to associate the queried physical quantity with the wrong temporal interval or motion stage.
As illustrated in Fig.~\ref{fig:failure_cases}, a model may estimate velocity over an interval spanning an event when the question requires the state on one side of the event.
The estimate can be numerically plausible for the selected frames, but it describes a different motion stage from the one asked in the question.

\noindent\textbf{Unsupported Physical Modeling.}
A separate source of error is the use of idealized  physical relations under assumptions that are not supported by the observed motion.
Representative cases include assuming pure rolling without slipping, treating dissipative impacts as perfectly elastic, and inferring complete velocity exchange from equal masses alone.
The derivation can remain internally consistent even though the assumed process does not match the observed interaction. This behavior likely arises from excessive idealized assumptions baked into the model's priors over physical scenes.

\noindent\textbf{Bottleneck in Real-World Reasoning.}
We further conduct Level~3 error analyses on additional seven models in Appendix~\ref{app:failure_analysis}, finding that the first incorrect step most often involves selecting the wrong event or motion state or an unsuitable physical relation, whereas errors that first arise in numerical calculation are rare. Collectively, these results demonstrate that perceiving physical states is the true bottleneck rather than numerical reasoning. This limitation directly explains the large performance gap between Level~1 and Levels~3 in Table~\ref{tab:cross_level_consistency}.

\begin{table}[t]
\centering
\caption{Exact agreement (\%) between each judge and human annotations at each problem-solving stage.}
\label{tab:process_human}

\footnotesize
\newcommand{\swHumanNum}[1]{\makebox[1.75em][r]{#1}}
\renewcommand{\arraystretch}{1.08}
\setlength{\tabcolsep}{2.6pt}
\begin{tabular*}{\linewidth}{@{\extracolsep{\fill}}lcccc@{}}
\toprule
& \multicolumn{2}{c}{\textbf{Level~2}} & \multicolumn{2}{c}{\textbf{Level~3}} \\
\cmidrule(lr){2-3}\cmidrule(lr){4-5}
\textbf{Stage} & \textbf{Sol} & \textbf{Luna} & \textbf{Sol} & \textbf{Luna} \\
\midrule
A: Event and Motion Stage Identification
& \swHumanNum{88.7} & \swHumanNum{83.1} & \swHumanNum{93.8} & \swHumanNum{87.7} \\
B: Physical Quantity Measurement
& \swHumanNum{45.1} & \swHumanNum{54.9} & \swHumanNum{40.0} & \swHumanNum{50.8} \\
C: Physical Model Selection
& \swHumanNum{42.3} & \swHumanNum{29.6} & \swHumanNum{63.1} & \swHumanNum{50.8} \\
D: Derivation and Computation
& \swHumanNum{93.0} & \swHumanNum{94.4} & \swHumanNum{93.8} & \swHumanNum{90.8} \\
\bottomrule
\end{tabular*}
\end{table}

\subsection{Reasoning Traces Analysis}
\label{sec:process_analysis}
Because manual error analysis is costly to scale, we further investigate the accuracy of LLM-as-a-Judge for step-by-step error diagnosis. We analyze the model-generated solution traces at Levels~2 and~3 as four sequential stages of the problem-solving process:
\textbf{A.} identifying event and motion stage required by the question;
\textbf{B.} measuring physical quantities from respective frames,
\textbf{C.} selecting an applicable physical model, and
\textbf{D.} deriving and computing the right answer.
We adopt a strong model (GPT-6.1-Sol) and a weaker model (GPT-5.6-Luna) as judges to compare their accuracy in this setup.
We manually annotate 160 responses from 20 aligned problem units using the same rubric to evaluate the judges against human annotations.
Table~\ref{tab:process_human} reports their agreement at each stage.
The complete rubric and judging prompts are provided
in Appendix~\ref{app:process_analysis}.

\noindent\textbf{Answer/Reasoning Misalignment.}
Manual inspection identifies responses that satisfy Accuracy@10\% despite using an incorrect intermediate state, measurement, or physical assumption.
Representative errors include locating a pendulum at its extreme position at the wrong time, misreading the displacement of an object across sampled frames when estimating its speed, and treating a collision as perfectly elastic without support from the provided evidence. 
These cases show that final-answer evaluation can miss errors in how the physical quantity is obtained.

\noindent\textbf{Errors across Process Dimensions.}
The judges agree more often with human annotators on event and phase understanding and mathematical derivation than on video measurement and physical model selection (Table~\ref{tab:process_human}).
Both judges frequently flag video measurement errors across the four evaluated models, primarily involving inaccurate estimates of displacement, velocity, or scene geometry from sampled frames.
However, the lower agreement with human annotations indicates that these judgments are less reliable.
Physical model selection presents a different difficulty because the available frames often do not establish whether the assumptions used in a response are supported by the observed motion, leaving many cases unverifiable.

\noindent\textbf{Judges Suffer from Attribution Leakage.}
In the full-scale evaluation, GPT-5.6-Luna assigns an additional Stage~C defect more often than GPT-6.1-Sol when both judges agree on an upstream Stage~A or B defect.
An additional Stage~C label can indicate an independent error in physical model selection, but it can also arise from an earlier mistake in identifying the relevant event or measuring the physical quantities.
In the latter case, subsequent physical reasoning may be judged as incorrect because it relies on an erroneous state or measurement, even when no independent modeling error has occurred.

To distinguish these cases, we inspect 60 targeted disagreements in which the judges differ on Stage~C after agreeing on upstream Stage~A or B defect.
Most Luna-only Stage~C labels can be traced to the same upstream error, whereas the Sol-only labels correspond to independently identifiable modeling errors.
This comparison exposes a risk in automated judging that we term attribution leakage: an upstream reasoning error propagates into later steps, and its downstream consequence is judged as a new, independent defect rather than as part of the same error chain.

\section{Limitations and Future Work} 
\swname{} currently covers seven families of classical mechanics, leaving other physical phenomena and more complex interactions for future investigation. 
In addition, process-level diagnosis is evaluated using two automated judges and a manually annotated subset.
Future work could extend the benchmark to broader physical domains and more diverse real-world conditions, while evaluating process diagnosis across additional judge models and larger independently annotated samples.

\section{Conclusion}
\label{sec:conclusion}

We introduce \textbf{\swname{}}, a benchmark of 551 physically aligned triplets evaluating physical reasoning across paper, simulation, and real-world recordings. Across 28 VLMs, strong textbook performance poorly transfers to dynamic visual observations, with failures shifting from visual measurement in simulation to event misalignment and unsupported physical modeling in reality. This confirms that physical perception is the core bottleneck for VLMs to generalize to real-world dynamics. Our analyses also uncover attribution leakage in automated process judging and show that distance estimation critically depends on explicit scale and camera intrinsics. Ultimately, advancing physical AI requires grounding perceptual states in real-world dynamics rather than relying on numerical reasoning alone.

{
    \small
    \bibliographystyle{ieeenat_fullname}
    \bibliography{main}
}

% % WARNING: do not forget to delete the supplementary pages from your submission 
% Single-column appendix entry point. Add content in suppl/sections/A--D.tex.
\clearpage
\onecolumn
\appendix
\section*{Appendix Contents}
\startcontents[appendix]
\begingroup
\hypersetup{linkcolor=red}
\titlecontents{section}[1.8em]
  {\addvspace{9pt}\normalsize\bfseries}
  {\contentslabel{1.8em}}{}
  {\titlerule*[0.5pc]{.}\contentspage}
\titlecontents{subsection}[4.2em]
  {\addvspace{5pt}\normalsize}
  {\contentslabel{2.4em}}{}
  {\titlerule*[0.5pc]{.}\contentspage}
\printcontents[appendix]{}{1}[2]{}
\endgroup
\clearpage
\begingroup
% Show a visible placeholder while referenced figure files are being prepared.
\let\swAppendixIncludeGraphics\includegraphics
\renewcommand{\includegraphics}[2][]{%
  \IfFileExists{#2}{\swAppendixIncludeGraphics[#1]{#2}}{%
    \fbox{\parbox[c][1.2cm][c]{0.9\linewidth}{\centering
      Figure file pending: \texttt{\detokenize{#2}}}}%
  }%
}
\begingroup
\section{Benchmark Construction and Evaluation}
\label{app:benchmark_evaluation}
\raggedbottom
\clubpenalty=10000
\widowpenalty=10000

\subsection{\swname{} Construction}
\label{app:data_construction}

\noindent\textbf{Simulated motion data.}
The simulated scenes use NVIDIA PhysX for rigid-body simulation and the NVIDIA Omniverse RTX Renderer for video rendering. We integrate a culostom state recorder to capture the rigid-body states during each simulation. The recorder samples object states at 60~Hz, while PhysX advances at the higher rate specified for each scene. 
The recorded states include positions and orientations in the simulator world coordinate system, linear velocities in m/s, and angular velocities in rad/s.
Object masses and physical parameters such as friction coefficients, spring stiffnesses, and pendulum lengths are specified in the corresponding scene configurations.
Each state sample is stored with its simulation timestamp, and the state trace and rendered video use the first visible video frame as the same temporal origin.

Reference values are obtained either directly from the recorded PhysX states or from estimates based on the recorded positions, depending on the quantity and event specified by the question. For example, a velocity immediately before a collision can be estimated by fitting the recorded positions before contact. Questions that refer to a particular event or stage of motion use the states or frames corresponding to that event or stage. The required physical quantities are then computed from these states together with the parameters specified for the scene.

\noindent\textbf{Real-world motion data.}
We record the real-world experiments at a nominal 60~FPS, with landscape videos at (3840$\times$2160) pixels and portrait videos at (2160$\times$3840) pixels. 
For each camera setup, we additionally record a ChArUco calibration sequence and use frames showing the calibration board at different poses to estimate the camera intrinsics and distortion coefficients. 
The calibration board uses an \(8\times6\) grid with \(40\,\mathrm{mm}\) squares and \(28\,\mathrm{mm}\) markers.
These calibration parameters are later combined with the tracked image coordinates to reconstruct motion in physical coordinates.

Object trajectories are extracted from the recorded videos using Tracker. Each target is initialized manually on a key frame and, where applicable, tracked in subsequent frames using Tracker's Autotracker. Autotracker searches for the target by template matching and refines the matched position to sub-pixel precision. The automatically obtained tracks are checked and corrected manually when necessary.
The resulting tracks provide the pixel coordinates \((u,v)\) of each tracked object in each frame.

The tracked pixel coordinates are first undistorted using the estimated camera intrinsics and distortion coefficients, yielding corrected image coordinates \((u',v')\). The physical motion plane is defined from the geometry of the corresponding apparatus. The mapping from the image to this plane is determined using fixed structures visible in the scene together with their known positions or measured dimensions. For example, the collision recordings use fixed points on the rails, the obstacle, and the supporting surface for registration, while the measured rail length provides the physical scale. In the pendulum recordings, the calibration board provides the reference camera orientation, the vertical support constrains the direction of the plane, and the measured rail length sets the scale.

The resulting homography maps the corrected image coordinates to the corresponding physical plane,
\[
\lambda
\begin{bmatrix}
X\\
Y\\
1
\end{bmatrix}
=
H
\begin{bmatrix}
u'\\
v'\\
1
\end{bmatrix},
\]
where \((X,Y)\) denotes the physical position in the coordinate system defined for that apparatus. The trajectory records retain the original pixel coordinates, the undistorted image coordinates, and the corresponding physical coordinates.

The coordinate system follows the geometry of each apparatus. Separate homographies are used when objects move in different planes. When the mapping changes during a recording, each frame uses its corresponding homography.

The reconstructed trajectories are used according to the event or stage of motion specified by each question. For collision sequences, we mark the last observation before contact, the contact interval, and the first observation after contact. We also record the observations used to estimate quantities before and after the collision.

We then use the selected observations to estimate the motion quantities required by each question. Let \(\mathbf{x}_i\) and \(t_i\) denote the reconstructed physical position and timestamp of two consecutive valid observations. The velocity over this interval is computed as \(\mathbf{v}_{i+\frac{1}{2}} = (\mathbf{x}_{i+1}-\mathbf{x}_i) / (t_{i+1}-t_i)\), and is associated with the midpoint of the two observation times. For questions that use a longer non-contact segment, velocity is instead obtained from the slope of a linear least-squares fit of position against time over the selected observations.

For acceleration estimated from a motion segment, the reconstructed positions are projected onto the direction of motion and fitted as \(s(t)=c_0+c_1t+c_2t^2\) with \(a=2c_2\), where \(s(t)\) denotes position along that direction. For questions that define acceleration over a specified interval, it is instead obtained from the change in the corresponding velocity component over that interval.

These motion estimates are combined with the measured masses and other apparatus parameters required by the question to compute the Level~3 reference answers.

\noindent\textbf{Distance-estimation data.}
For Level~2, each simulated distance scene has a state trace that stores the 3D positions of the objects at every video frame in the simulator world coordinate system. For each question, we use the position \(\mathbf p_f\) of the specified sphere at the specified frame \(f\). The camera center \(\mathbf c\) is expressed in the same coordinate system, and the distance from the camera to the sphere is \(d_{\mathrm{cam}}(f)=\|\mathbf p_f-\mathbf c\|_2\).

For Level~3, we record each scene with two calibrated cameras, \(M\) and \(G\). Camera \(M\) provides the main view, and camera \(G\) provides a second view of the same scene. For each state used by a question, the position of a sphere in camera \(M\) is paired with the position of the same sphere at the same time in camera \(G\). Given the calibrated positions and orientations of the two cameras, the two image observations determine two viewing rays, which are triangulated to recover the 3D sphere center. The reconstructed point \(\mathbf X_M=(X,Y,Z)\) is expressed in the coordinate system of camera \(M\), with \(X\) pointing right, \(Y\) downward, and \(Z\) forward, in metres. Since the origin of this coordinate system is the center of camera \(M\), the distance from the camera to the sphere is \(d_{\mathrm{cam}}=\|\mathbf X_M\|_2\).

The distance questions use three reference quantities. A camera-distance question uses the Euclidean distance from the camera center to the specified sphere center. When a question asks for the difference between two camera distances \(d_1\) and \(d_2\), the reference value is \(|d_1-d_2|\). The two distances can correspond to different spheres or to different states of the same sphere. For a question asking for the distance between two spheres, the reference value is the Euclidean distance between their centers, \(d_{\mathrm{sphere}}=\|\mathbf p_1-\mathbf p_2\|_2\). For Level~2, these quantities are computed from the 3D coordinates in the simulated scene. For Level~3, they are computed from the sphere centers reconstructed from cameras \(M\) and \(G\).

\noindent\textbf{Question and reference-answer construction.}
For each simulated--real scene pair, we first choose a physical event or stage of motion and the quantity to be measured at that event. The question then specifies the relevant object and state. For example, a collision scene can support a question about the velocity immediately before contact, a question about the velocity after contact, or a quantity such as impulse or coefficient of restitution that depends on both sides of the collision. In these cases, the same event is used, but the states and physical quantities required for the answer differ. Distance questions are defined in the same way by specifying the sphere or spheres and the state at which the distance is measured.

The Level~2 and Level~3 questions are written for the same physical target. Their numerical values are obtained separately from the simulated and real scenes. After these two questions are fixed, we construct the Level~1 counterpart as a paper problem. The quantities required for the calculation are stated explicitly in the text, and the Level~1 answer is recomputed from those stated conditions.

For Level~2, the question determines which simulator states enter the calculation. A quantity defined before or after an event uses the states on the corresponding side of that event; quantities defined along a particular direction use the corresponding motion component. For Level~3, the same physical definition is applied to the measured or reconstructed quantities from the real experiment. Thus, the three levels ask for the same physical quantity under the same question structure, while the numerical states and reference answers are obtained independently at each level.

% A.2
\subsection{Dataset Statistics}
\label{app:dataset_statistics}

\swname{} contains 551 aligned triplets, each comprising one question at each of the three evidence levels, for 1,653 level-specific questions in total. Levels~2 and~3 are constructed from 57 paired simulated and real-world scenes, corresponding to 114 videos. As shown in Fig.~\ref{fig:supp_dataset_statistics}(a), each scene pair supports between 1 and 12 triplets. Triplets from the same scene pair can query different objects, physical quantities, or events and motion stages within the same physical process.

Figure~\ref{fig:supp_dataset_statistics}(b) cross-tabulates the mechanics family and task category assigned to each triplet. Mechanics families group triplets by the type of physical scenario, whereas task categories are defined by the physical quantity requested in the question. Each triplet therefore contributes to one mechanics-family row and one task-category column. Figure~\ref{fig:supp_dataset_statistics}(c) groups the same triplets by the unit of the reference answer.
\begin{center}
\begin{minipage}{\linewidth}
\captionsetup{type=figure,skip=5pt}
    \centering
    \includegraphics[width=\textwidth,height=0.82\textheight,keepaspectratio]{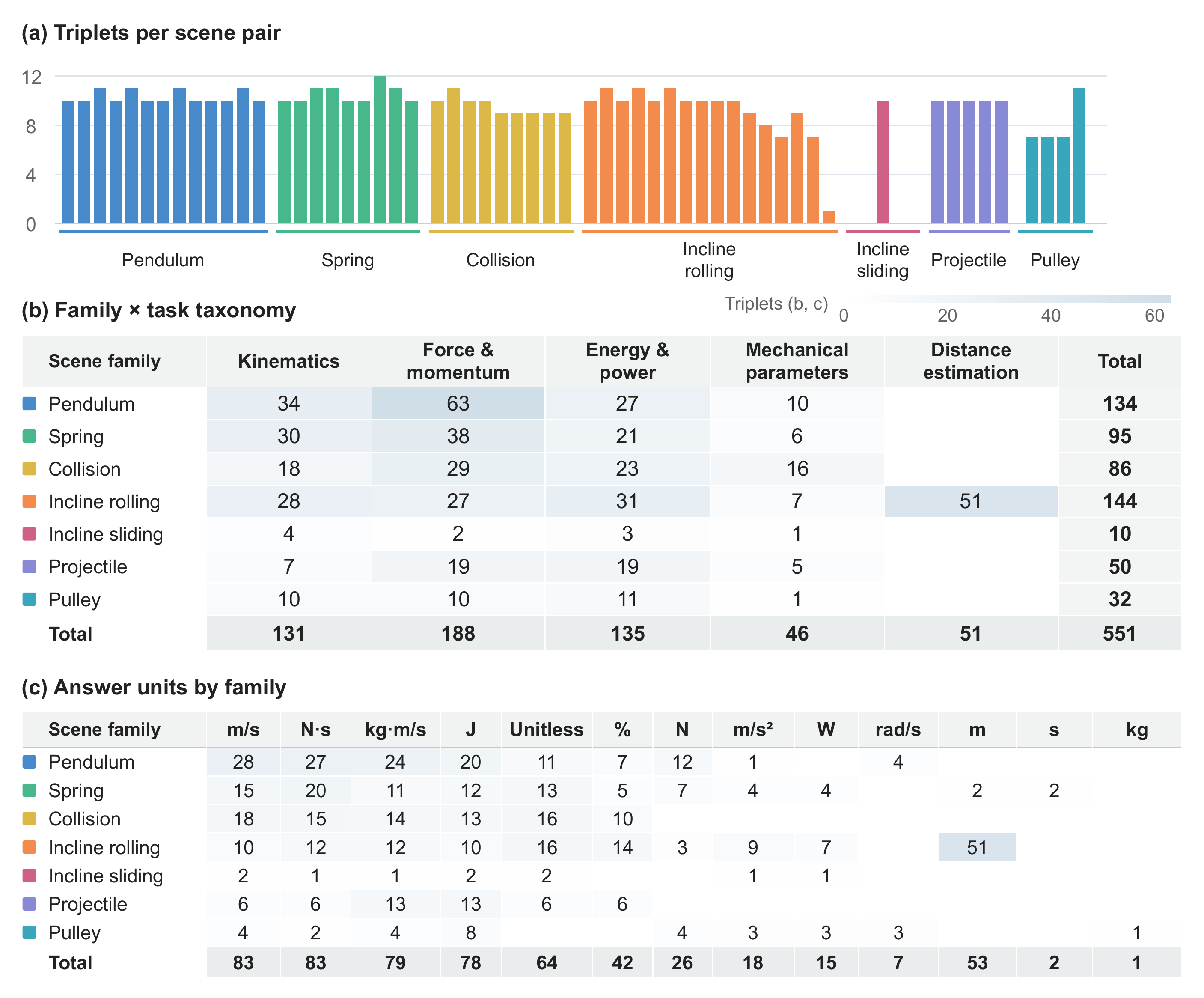}
    \caption{
    \textbf{Detailed dataset statistics of \swname{} across 551 aligned triplets.}
    (a) Number of triplets associated with each of the 57 paired simulated--real scenes, grouped by mechanics family.
    (b) Joint distribution of mechanics families and task categories.
    (c) Distribution of answer units across mechanics families.
    Numbers indicate triplet counts; color intensity in (b) and (c) encodes the same counts, and blank cells denote zero.
    }
    \label{fig:supp_dataset_statistics}
    \label{fig:supp_category_statistics}
\end{minipage}
\end{center}

% A.3 
\begingroup
\providecommand{\modelgroup}[1]{}
\renewcommand{\modelgroup}[1]{%
  \par\addvspace{9pt}%
  \noindent{\normalfont\bfseries #1}\par\nobreak
}
\setlist[itemize]{
  leftmargin=*,
  topsep=3pt,
  itemsep=4pt,
  parsep=0pt,
  partopsep=0pt,
  before={\clubpenalty=10000\widowpenalty=10000\interlinepenalty=10000}
}

\subsection{Models}
\label{app:model_versions}

In our experiments, we evaluate 28 MLLMs, comprising 9 proprietary models, 6 general-purpose open-weight models, and 13 specialized open-weight models. 
All 19 open-weight models are evaluated in BF16 precision on NVIDIA RTX 5090 GPUs with 32 GB memory per GPU.
For open-weight inference, we set the temperature to 0 and top-$p$ to 1, with a maximum output length of 32,768 tokens and a maximum context length of 49,152 tokens.
The random seed is fixed to 0 for all models, except for RynnUnify-Reasoner-8B, which retains the default vLLM seed. 
Unless otherwise noted, model-specific hyperparameters follow the default settings in the corresponding papers, repositories, or Hugging Face model cards.

We serve the open-weight models with vLLM~0.31.0, except for Hy-Embodied-VLM-1.0 and the Cosmos3 models, which use vLLM~0.14.1 and vLLM~0.21.0 respectively. 
Each open-weight model is prompted using its official chat template. 
To recover model-generated reasoning content from the vLLM outputs, we use the Qwen3 reasoning parser for Qwen3.8, Qwen3.5, Qwen3-VL-Thinking, and RynnBrain1.1, and the Hunyuan reasoning parser for Hy-Embodied-VLM-1.0.

\clearpage
\modelgroup{Proprietary models.}

The nine proprietary models are from OpenAI, Google DeepMind, and Anthropic. 
We use medium reasoning effort when this setting is exposed by the interface.
Claude-Opus-5.5 is evaluated without an explicitly specified reasoning effort.

\begin{itemize}

\item \textbf{GPT-6-Astra.}
It is the highest-capability model in the GPT-6 family. Its training incorporates advances in pre-training, reinforcement learning, and alignment, with an emphasis on complex reasoning and scientific problem solving, including data analysis, simulation, and mathematical reasoning.

\item \textbf{GPT-6.1-Sol.}
This model is an updated version of GPT-6-Sol. The update improves complex reasoning and the interpretation of visually dense inputs, including tables, charts, diagrams, and other fine-grained document content.

\item \textbf{GPT-6-Sol.}
It belongs to the reasoning-oriented GPT-6 family and is trained using methods developed for GPT-6-Astra. It retains the family's emphasis on reasoning and long-horizon problem solving while providing a more efficient model configuration than Astra.

\item \textbf{GPT-6-Luna.}
It is the lightweight model in the GPT-6 family. It retains the reasoning-oriented design of the family while targeting lower-latency and higher-throughput inference.

\item \textbf{Gemini-4-Argon.}
It is a large-scale sparse Mixture-of-Experts (MoE) Transformer with native multimodal processing of text, vision, and audio. It accepts video inputs and supports multimodal contexts of up to 1M tokens, enabling reasoning over both individual visual observations and long visual sequences.

\item \textbf{Gemini-3.8-Flash.}
This model builds on Gemini-3.7-Flash and retains its native multimodal processing and video-understanding capabilities. It also provides configurable reasoning effort, allowing the amount of inference-time reasoning to be adjusted for a given task.

\item \textbf{Gemini-3.5-Flash.}
It is based on the Gemini-3-Flash reasoning foundation and belongs to Google's natively multimodal model family. It accepts both image and video inputs and provides configurable reasoning effort.

\item \textbf{Claude-Opus-5.5.}
This model combines extended reasoning with strong visual analysis. 
It is capable of interpreting dense documents, charts, screenshots, diagrams, and real-world imagery, and achieves strong performance on multidisciplinary reasoning and scientific-research evaluations.

\item \textbf{Claude-Sonnet-5.}
It combines multi-step reasoning with multimodal text-and-image understanding and is designed for reasoning and planning over extended sequences of intermediate steps while retaining visual analysis capabilities.

\end{itemize}

\modelgroup{General-purpose open-weight models.}

\begin{itemize}

\item \textbf{Qwen3.8-27B.}
It is a natively multimodal model trained from scratch on interleaved text, image, and video tokens. Its 64-layer language backbone uses a 3:1 hybrid attention stack, with three Gated DeltaNet layers for each Gated Attention layer. The vision tower reuses the Qwen3-VL encoder.

\item \textbf{Qwen3.5-27B.}
It is a natively multimodal foundation model trained from scratch on interleaved text, image, and video tokens. Its 64-layer language backbone uses a 3:1 hybrid attention stack, with three Gated DeltaNet (linear-attention) layers for each Gated Attention (full-attention) layer. The vision tower reuses the Qwen3-VL encoder.

\item \textbf{Qwen3.5-9B.}
The model has 9B parameters and a 32-layer language backbone. It follows the same 3:1 Gated DeltaNet/Gated Attention arrangement and reuses the Qwen3-VL vision encoder, supporting native processing of interleaved text, image, and video inputs.

\item \textbf{Qwen3-VL-32B-Thinking.}
It is the reasoning-oriented variant of Qwen3-VL-32B. Qwen3-VL uses a dynamic-resolution vision encoder and DeepStack to inject intermediate visual features into the language model. Interleaved-MRoPE encodes spatial and temporal positions, with explicit timestamp tokens marking video-frame groups. The Thinking variant is post-trained with Chain-of-Thought (CoT) formatted supervision for intermediate reasoning.

\item \textbf{Qwen3-VL-32B-Instruct.}
The Instruct variant follows the non-thinking post-training path using standard-format supervised fine-tuning data. It retains the Qwen3-VL architecture for processing text, images, and video.

\item \textbf{Qwen3-VL-8B-Instruct.}
It has an 8B dense language backbone and follows the same non-thinking training formulation. It retains the Qwen3-VL architecture for image and video understanding.

\end{itemize}

\clearpage
\modelgroup{Specialized open-weight models.}

The 13 specialized configurations comprise four video-reasoning models and nine configurations for embodied or physical-world understanding, including the two Cosmos3-Super configurations.

\begin{itemize}

\item \textbf{OneThinker-8B.}
It is built on Qwen3-VL-8B-Instruct and is trained across multiple image- and video-understanding tasks, including spatial and temporal grounding. Its OneThinker-600K training corpus contains 340K CoT-annotated examples for supervised fine-tuning. Post-training further uses EMA-GRPO to balance reward signals across tasks.

\item \textbf{VideoKR-Qwen3-VL-8B.}
It is based on Qwen3-VL-8B-Instruct and is post-trained on VideoKR, a corpus of 315K video-reasoning examples collected from 145K expert-domain videos. The corpus combines direct video comprehension with knowledge-intensive and multi-step video reasoning. Training uses supervised fine-tuning with CoT rationales followed by GRPO with verifiable rewards.

\item \textbf{VideoKR-Qwen2.5-VL-7B.}
This variant uses Qwen2.5-VL-7B-Instruct as its backbone and follows the same VideoKR training framework and two-stage post-training procedure.

\item \textbf{Video-R2.}
It is based on Qwen2.5-VL-Instruct (7B) and targets temporally grounded reasoning over video. It uses timestamp-aware supervised fine-tuning followed by GRPO to encourage reasoning that is aligned with the relevant moments in the video.

\item \textbf{Hy-Embodied-VLM-1.0.}
Developed by Tencent, it combines the Hy3-A3B language backbone with the Hy-ViT2 vision encoder in a Mixture-of-Experts architecture, with approximately 30B total parameters and 3B active parameters per token. Its action-centric training targets state understanding and reasoning over action transitions. Post-training combines reinforcement learning with rejection-sampling fine-tuning.

\item \textbf{Cosmos-Reason2-32B.}
NVIDIA's Cosmos-Reason2 is a vision-language model developed for physical AI and embodied reasoning. The 32B version is post-trained from Qwen3-VL-32B-Instruct and retains its Vision Transformer encoder and dense language-model architecture. Its training targets spatial and temporal understanding, physical reasoning, and physical common sense, and the model also supports structured spatial grounding in 2D and 3D.

\item \textbf{Cosmos-Reason2-8B.}
The 8B version follows the same design and is post-trained from Qwen3-VL-8B-Instruct. It retains the physical-reasoning and spatial-grounding objectives of the larger model.

\item \textbf{Cosmos3-Super-Reasoner.}
Cosmos3 is NVIDIA's omnimodal world-model family, built on a Mixture-of-Transformers (MoT) architecture with two complementary pathways. The Reasoner uses autoregressive modeling to interpret multimodal observations and perform world understanding, spatial grounding, temporal reasoning, and action understanding. The Generator uses diffusion-based modeling to generate future images, videos, audio, and action sequences conditioned on the Reasoner's representations. Cosmos3-Super contains 64B parameters and is initialized from Qwen3-VL-32B. The configuration evaluated here uses the Reasoner pathway alone.

\item \textbf{Cosmos3-Super (Reasoner + Generator).}
This configuration pairs the Reasoner with the Generator to provide additional visual evidence. Given the problem text and the first input frame, the Generator produces an auxiliary video, from which five frames are sampled and appended to the original input frames at Levels~2 and~3. The Level~1 input remains unchanged.

\item \textbf{Cosmos3-Nano.}
The 16B Nano variant follows the same MoT design as Cosmos3-Super, with a smaller architecture based on Qwen3-VL-8B. The evaluated configuration uses the Reasoner pathway.

\item \textbf{RynnBrain1.1-9B.}
Developed by Alibaba DAMO Academy, this 9B model extends embodied understanding with native 3D grounding and contact-point prediction. Its 3D grounding component performs language-conditioned localization in metric physical space, while contact-point prediction identifies task-relevant interaction locations and grasp orientations.

\item \textbf{RynnBrain-8B.}
Built on Qwen3-VL-8B-Instruct, this model serves as a spatiotemporal foundation model for embodied understanding. Its capabilities include fine-grained video understanding, spatial localization, and trajectory prediction across video sequences. 

\item \textbf{RynnUnify-Reasoner-8B.}
RynnUnify is a 16B embodied model that combines an autoregressive Reasoner with a video-prediction Generator through joint attention. The model supports interleaved video-language reasoning for spatial relationships and physical prediction. In our evaluation, only the Reasoner is used, without invoking the video Generator.

\end{itemize}

% A.4

\endgroup

\clearpage
\subsection{Evaluation Input Protocol}
\label{app:input_prompts}

We use fixed prompts for each evidence level. Level~1 presents the question as a text-only physics problem, while Levels~2 and~3 provide the question with sampled frames from the corresponding video. The system prompt used for Level~1 is shown in Fig.~\ref{fig:prompt_level1}.

\begin{center}
\begin{minipage}{0.80\linewidth}
\captionsetup{type=figure,skip=5pt}
\centering
\includegraphics[width=\linewidth]{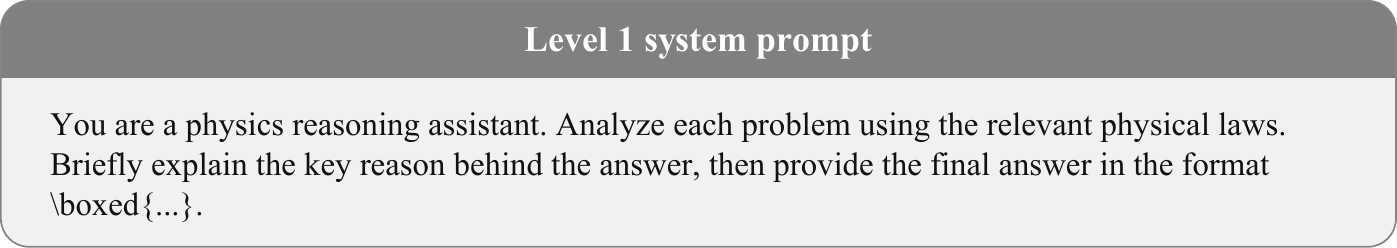}
\caption{System prompt for Level~1 physics reasoning.}
\label{fig:prompt_level1}
\end{minipage}
\end{center}

Levels~2 and~3 use the system prompt shown in Fig.~\ref{fig:prompt_levels2_3}.

\begin{center}
\begin{minipage}{0.80\linewidth}
\captionsetup{type=figure,skip=5pt}
\centering
\includegraphics[width=\linewidth]{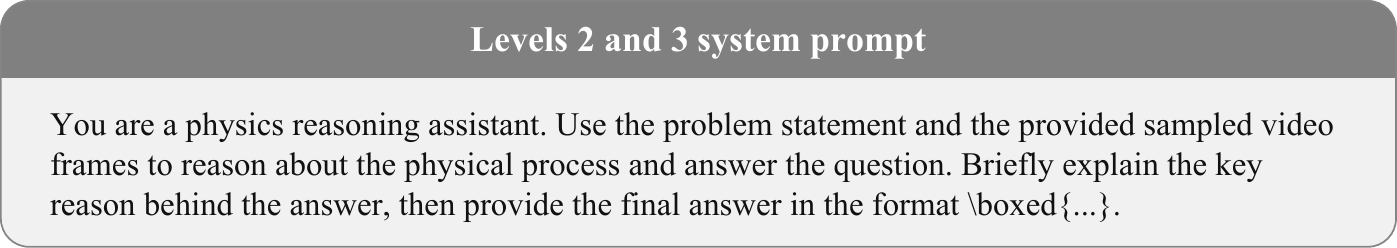}
\caption{System prompt for physics reasoning at Levels~2 and~3.}
\label{fig:prompt_levels2_3}
\end{minipage}
\end{center}

At Level~1, the user message additionally includes the instruction: ``The final answer should retain 3 significant figures. If the answer is exactly zero, write 0.'' At Levels~2 and~3, sampled frames are provided in chronological order, with each frame preceded by its source-frame index and timestamp (e.g., \texttt{Frame 000 | t = 0.000 s}). For Hy-Embodied-VLM-1.0, whose released chat template does not retain system messages, the same system instruction is prepended to the user message.

For the 51 triplets targeting distance estimation, Level~1 follows the same text-only input protocol. 
At Levels~2 and~3, we use the task-specific prompt in Fig.~\ref{fig:prompt_distance_estimation}, which asks the model to estimate the requested 3D distance from the provided visual information.

\begin{center}
\begin{minipage}{0.80\linewidth}
\captionsetup{type=figure,skip=5pt}
\centering
\includegraphics[width=\linewidth]{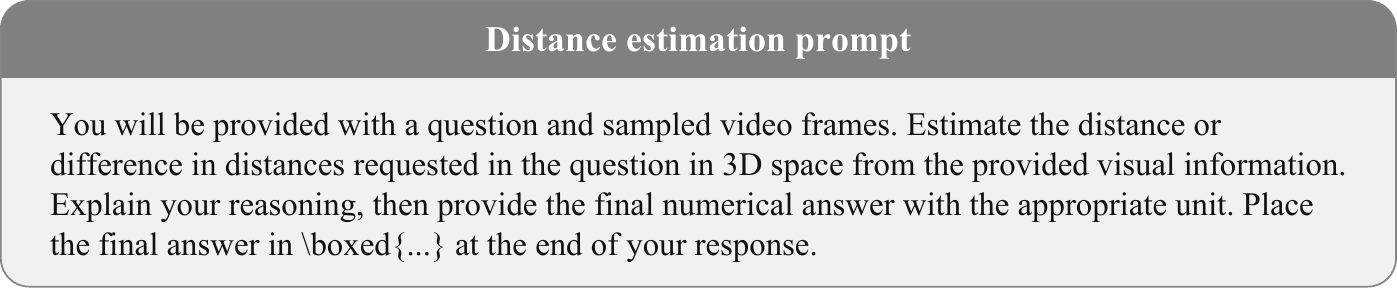}
\caption{Task-specific prompt for distance estimation at Levels~2 and~3.}
\label{fig:prompt_distance_estimation}
\end{minipage}
\end{center}

\par\addvspace{8pt}
\noindent\begin{minipage}{\linewidth}
For Levels~2 and~3, frames are sampled according to the source-video duration (D), as summarized in Table~\ref{tab:frame_sampling}. Sampling starts from the first source frame, and the final source frame is included for every video.

The selected frames preserve the source aspect ratio and are resized so that the longest side is at most 720 pixels. Frames are encoded as JPEG images with quality 90. Each source video is sampled once, and the same sampled frames are used for all questions associated with that video. Models receive these frames as individual image inputs with their timestamps.

\par\addvspace{10pt}
\noindent\begin{minipage}{\linewidth}
\captionsetup{type=table,skip=5pt}
\centering
\caption{Frame sampling protocol for Levels~2 and~3.}
\label{tab:frame_sampling}
\small
\begin{tabular}{lc}
\toprule
\textbf{Video duration} & \textbf{Frame sampling} \\
\midrule
\(D < 1\)~s & 4~FPS \\
\(1 \leq D < 2\)~s & 2~FPS \\
\(2 \leq D < 4\)~s & 1~FPS \\
\(4 \leq D \leq 5\)~s & 5 uniformly sampled frames \\
\(D > 5\)~s & 1~FPS \\
\bottomrule
\end{tabular}
\end{minipage}
\end{minipage}\par\addvspace{10pt}

Cosmos3-Super (Reasoner + Generator) additionally invokes the Generator at Levels~2 and~3. The Generator is conditioned on the problem text and the first source frame at \(t=0\), and generates an auxiliary video at \(832\times480\) resolution and 12~FPS. We use the model's built-in negative prompt, 35 generation steps, a guidance scale of 6.0, a flow shift of 10, and seed 0. The generated sequence uses the smallest supported \((4k+1)\) frame count that covers the source-video duration \((T)\).

Five generated frames are then selected at target times (Tk/5), for (k=1,\ldots,5), using the generated frame nearest to each target time. The frame at (t=0) is excluded because the first source frame already serves as the generation condition. The five generated frames are appended after the original sampled frames, while the Level~2 or Level~3 reasoning prompt remains unchanged. They are introduced by the text shown in Fig.~\ref{fig:prompt_generated_frames}.

\begin{center}
\begin{minipage}{0.80\linewidth}
\captionsetup{type=figure,skip=5pt}
\centering
\includegraphics[width=\linewidth]{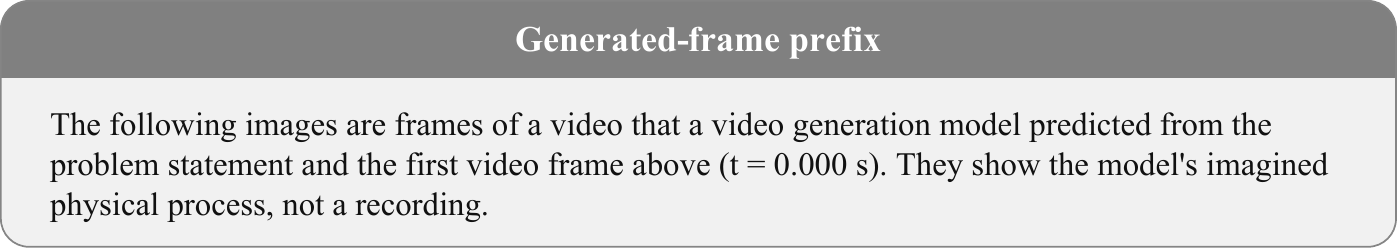}
\caption{Text introducing the auxiliary generated frames for Cosmos3-Super.}
\label{fig:prompt_generated_frames}
\end{minipage}
\end{center}

Each generated image is preceded by its timestamp label in the format \texttt{Generated frame 000 | t = x.xxx s}. The Level~1 input is unchanged.

% A.5
\subsection{Answer Parsing and Scoring}
\label{app:answer_parsing}

We re-evaluate all saved model responses with the same deterministic parser. Only the answer text returned by the model is parsed; any separately stored reasoning trace is ignored. The parser extracts the final numerical answer to the quantity requested in the question. If the response explicitly replaces an earlier answer with a corrected one, the corrected answer is used. If it gives multiple different values for the requested quantity without selecting one as final, the response is scored as incorrect.

For questions requiring a scalar answer, the extracted answer must be a single numerical value. A range, inequality, vector, unevaluated expression, placeholder, refusal, or any response from which no unique numerical answer can be extracted is scored as incorrect. Empty responses, failed requests, and responses truncated by the output-length limit are also scored as incorrect and remain in the evaluation denominator.

The parser extracts the physical unit together with the numerical value. Answers expressed in units compatible with the target unit are converted before scoring, whereas dimensionally incompatible answers are scored as incorrect. A value written with a percentage sign is interpreted as a percentage. For the predefined relative-decrease questions, a bare numerical value is interpreted as a dimensionless ratio.

For Level~1, the full-precision ground-truth value is first rounded to three significant figures. Except when the ground truth is exactly zero, a prediction is correct only if it is itself written to three significant figures and equals the rounded ground truth after any required unit conversion. The parser does not round the model prediction or add trailing zeros to meet this requirement. Levels~2 and~3 are evaluated using Accuracy@10\%, as defined in Sec.~\ref{sec:experiments}.
\endgroup

\clearpage
\begingroup
\section{Additional Experimental Results}
\raggedbottom
\clubpenalty=10000
\widowpenalty=10000
\label{app:supp_results}

% B.1 
\subsection{Joint Correctness Across Levels}
\label{app:joint_correctness}

Table~\ref{tab:joint_correctness} reports the joint correctness profiles of all 28 evaluated models over the 551 aligned triplets. The strongest models are concentrated in the \(\checkmark\checkmark\times\) profile: Claude-Opus-5.5, GPT-6.1-Sol, and GPT-6-Astra frequently solve the corresponding Level~1 and Level~2 questions but fail on Level~3. Across all models, the fraction of Level~2-correct triplets that remain correct on the aligned Level~3 instances ranges from 2.2\% to 26.5\%, showing that success on simulated video transfers only weakly to the corresponding real-world recording.

\par\addvspace{10pt}
\noindent\begin{minipage}{\linewidth}
\captionsetup{type=table,skip=5pt}
\centering
\definecolor{swjointband}{gray}{0.965}

\caption{\textbf{Joint correctness across the three levels for all 28 evaluated models.}
Each aligned triplet is assigned to one of the eight correctness profiles over Levels~1/2/3, where \(\checkmark\) and \(\times\) denote correct and incorrect answers, respectively. \(P_{2\rightarrow3}\) is the percentage of Level~2-correct triplets that are also correct on the aligned Level~3 instance. Values are percentages of the 551 aligned triplets. Bold indicates the highest all-level correctness rate and the highest Level~2-to-Level~3 preservation rate across models.}
\label{tab:joint_correctness}

\footnotesize
\newcommand{\swSuppJointNum}[1]{\makebox[1.72em][r]{#1}}
\newcommand{\swSuppPresNum}[1]{\makebox[1.85em][r]{#1}}
\renewcommand{\arraystretch}{1.12}
\setlength{\tabcolsep}{1.45pt}

\begin{tabular*}{\textwidth}{
@{\extracolsep{\fill}}
l
cccc
cccc
@{\hspace{4pt}}
c
@{}
}
\toprule

&
\multicolumn{4}{c}{\textbf{Level~1 Correct}}
&
\multicolumn{4}{c}{\textbf{Level~1 Incorrect}}
&
\multicolumn{1}{c}{\textbf{Preservation}}
\\
\cmidrule(lr){2-5}
\cmidrule(lr){6-9}
\cmidrule(lr){10-10}

\textbf{Model}
& \bcmark\,\bcmark\,\bcmark
& \bcmark\,\bcmark\,\bxmark
& \bcmark\,\bxmark\,\bcmark
& \bcmark\,\bxmark\,\bxmark
& \bxmark\,\bcmark\,\bcmark
& \bxmark\,\bcmark\,\bxmark
& \bxmark\,\bxmark\,\bcmark
& \bxmark\,\bxmark\,\bxmark
& \textbf{$P_{2\rightarrow3}$ (\%)}
\\
\midrule

\rowcolor{swjointband}
\multicolumn{10}{l}{\textit{Proprietary Models}} \\

GPT-6.1-Sol
& \swSuppJointNum{13.8}
& \swSuppJointNum{37.9}
& \swSuppJointNum{11.4}
& \swSuppJointNum{33.2}
& \swSuppJointNum{0.2}
& \swSuppJointNum{0.7}
& \swSuppJointNum{0.2}
& \swSuppJointNum{2.5}
& \swSuppPresNum{\textbf{26.5}} \\

GPT-6-Astra
& \swSuppJointNum{12.5}
& \swSuppJointNum{37.2}
& \swSuppJointNum{10.3}
& \swSuppJointNum{36.3}
& \swSuppJointNum{0.0}
& \swSuppJointNum{0.7}
& \swSuppJointNum{0.2}
& \swSuppJointNum{2.7}
& \swSuppPresNum{24.8} \\

GPT-6-Sol
& \swSuppJointNum{10.3}
& \swSuppJointNum{36.8}
& \swSuppJointNum{7.8}
& \swSuppJointNum{39.6}
& \swSuppJointNum{0.2}
& \swSuppJointNum{2.4}
& \swSuppJointNum{0.4}
& \swSuppJointNum{2.5}
& \swSuppPresNum{21.2} \\

GPT-6-Luna
& \swSuppJointNum{6.9}
& \swSuppJointNum{31.4}
& \swSuppJointNum{6.4}
& \swSuppJointNum{44.3}
& \swSuppJointNum{0.2}
& \swSuppJointNum{3.1}
& \swSuppJointNum{0.4}
& \swSuppJointNum{7.4}
& \swSuppPresNum{17.0} \\

Gemini-4-Argon
& \swSuppJointNum{6.2}
& \swSuppJointNum{34.7}
& \swSuppJointNum{10.3}
& \swSuppJointNum{45.0}
& \swSuppJointNum{0.2}
& \swSuppJointNum{0.9}
& \swSuppJointNum{0.0}
& \swSuppJointNum{2.7}
& \swSuppPresNum{15.2} \\

Gemini-3.8-Flash
& \swSuppJointNum{7.6}
& \swSuppJointNum{30.3}
& \swSuppJointNum{9.3}
& \swSuppJointNum{47.2}
& \swSuppJointNum{0.4}
& \swSuppJointNum{0.7}
& \swSuppJointNum{0.2}
& \swSuppJointNum{4.4}
& \swSuppPresNum{20.5} \\

Gemini-3.5-Flash
& \swSuppJointNum{6.4}
& \swSuppJointNum{22.9}
& \swSuppJointNum{6.9}
& \swSuppJointNum{57.7}
& \swSuppJointNum{0.2}
& \swSuppJointNum{0.5}
& \swSuppJointNum{0.5}
& \swSuppJointNum{4.9}
& \swSuppPresNum{21.8} \\

Claude-Opus-5.5
& \swSuppJointNum{\textbf{15.2}}
& \swSuppJointNum{41.0}
& \swSuppJointNum{6.4}
& \swSuppJointNum{33.8}
& \swSuppJointNum{0.0}
& \swSuppJointNum{1.5}
& \swSuppJointNum{0.5}
& \swSuppJointNum{1.6}
& \swSuppPresNum{26.4} \\

Claude-Sonnet-5
& \swSuppJointNum{2.7}
& \swSuppJointNum{18.0}
& \swSuppJointNum{4.7}
& \swSuppJointNum{60.1}
& \swSuppJointNum{0.2}
& \swSuppJointNum{2.4}
& \swSuppJointNum{0.9}
& \swSuppJointNum{11.1}
& \swSuppPresNum{12.5} \\

\addlinespace[1pt]
\rowcolor{swjointband}
\multicolumn{10}{l}{\textit{General-Purpose Open-Weight Models}} \\

Qwen3.8-27B
& \swSuppJointNum{4.4}
& \swSuppJointNum{20.7}
& \swSuppJointNum{5.3}
& \swSuppJointNum{55.0}
& \swSuppJointNum{0.2}
& \swSuppJointNum{1.8}
& \swSuppJointNum{0.9}
& \swSuppJointNum{11.8}
& \swSuppPresNum{16.8} \\

Qwen3.5-27B
& \swSuppJointNum{2.0}
& \swSuppJointNum{12.3}
& \swSuppJointNum{5.8}
& \swSuppJointNum{58.4}
& \swSuppJointNum{0.4}
& \swSuppJointNum{2.0}
& \swSuppJointNum{1.8}
& \swSuppJointNum{17.2}
& \swSuppPresNum{14.1} \\

Qwen3.5-9B
& \swSuppJointNum{0.9}
& \swSuppJointNum{4.5}
& \swSuppJointNum{2.0}
& \swSuppJointNum{43.4}
& \swSuppJointNum{0.0}
& \swSuppJointNum{2.7}
& \swSuppJointNum{0.9}
& \swSuppJointNum{45.6}
& \swSuppPresNum{11.1} \\

Qwen3-VL-32B-Thinking
& \swSuppJointNum{1.5}
& \swSuppJointNum{8.9}
& \swSuppJointNum{2.2}
& \swSuppJointNum{62.3}
& \swSuppJointNum{0.0}
& \swSuppJointNum{0.4}
& \swSuppJointNum{0.4}
& \swSuppJointNum{24.5}
& \swSuppPresNum{13.6} \\

Qwen3-VL-32B-Instruct
& \swSuppJointNum{0.9}
& \swSuppJointNum{10.0}
& \swSuppJointNum{3.3}
& \swSuppJointNum{48.5}
& \swSuppJointNum{0.2}
& \swSuppJointNum{3.1}
& \swSuppJointNum{1.8}
& \swSuppJointNum{32.3}
& \swSuppPresNum{7.7} \\

Qwen3-VL-8B-Instruct
& \swSuppJointNum{0.5}
& \swSuppJointNum{3.4}
& \swSuppJointNum{0.4}
& \swSuppJointNum{37.6}
& \swSuppJointNum{0.4}
& \swSuppJointNum{2.0}
& \swSuppJointNum{0.0}
& \swSuppJointNum{55.7}
& \swSuppPresNum{14.3} \\

\addlinespace[1pt]
\rowcolor{swjointband}
\multicolumn{10}{l}{\textit{Specialized Models}} \\

OneThinker-8B
& \swSuppJointNum{0.7}
& \swSuppJointNum{5.1}
& \swSuppJointNum{1.3}
& \swSuppJointNum{27.0}
& \swSuppJointNum{0.2}
& \swSuppJointNum{5.6}
& \swSuppJointNum{3.1}
& \swSuppJointNum{57.0}
& \swSuppPresNum{7.8} \\

VideoKR-Qwen3-VL-8B
& \swSuppJointNum{0.2}
& \swSuppJointNum{4.2}
& \swSuppJointNum{1.3}
& \swSuppJointNum{16.5}
& \swSuppJointNum{0.5}
& \swSuppJointNum{6.4}
& \swSuppJointNum{1.3}
& \swSuppJointNum{69.7}
& \swSuppPresNum{6.5} \\

VideoKR-Qwen2.5-VL-7B
& \swSuppJointNum{0.0}
& \swSuppJointNum{2.2}
& \swSuppJointNum{0.0}
& \swSuppJointNum{7.4}
& \swSuppJointNum{0.5}
& \swSuppJointNum{4.9}
& \swSuppJointNum{2.5}
& \swSuppJointNum{82.4}
& \swSuppPresNum{7.1} \\

Video-R2
& \swSuppJointNum{0.2}
& \swSuppJointNum{2.5}
& \swSuppJointNum{0.4}
& \swSuppJointNum{11.8}
& \swSuppJointNum{0.5}
& \swSuppJointNum{6.2}
& \swSuppJointNum{2.9}
& \swSuppJointNum{75.5}
& \swSuppPresNum{7.7} \\

Hy-Embodied-VLM-1.0
& \swSuppJointNum{2.7}
& \swSuppJointNum{10.2}
& \swSuppJointNum{3.4}
& \swSuppJointNum{52.1}
& \swSuppJointNum{0.2}
& \swSuppJointNum{2.7}
& \swSuppJointNum{2.0}
& \swSuppJointNum{26.7}
& \swSuppPresNum{18.4} \\

Cosmos-Reason2-32B
& \swSuppJointNum{1.1}
& \swSuppJointNum{7.3}
& \swSuppJointNum{0.4}
& \swSuppJointNum{46.1}
& \swSuppJointNum{0.0}
& \swSuppJointNum{1.3}
& \swSuppJointNum{0.2}
& \swSuppJointNum{43.7}
& \swSuppPresNum{11.3} \\

Cosmos-Reason2-8B
& \swSuppJointNum{0.7}
& \swSuppJointNum{5.3}
& \swSuppJointNum{0.9}
& \swSuppJointNum{25.6}
& \swSuppJointNum{0.0}
& \swSuppJointNum{2.7}
& \swSuppJointNum{1.1}
& \swSuppJointNum{63.7}
& \swSuppPresNum{8.3} \\

Cosmos3-Super (Reasoner)
& \swSuppJointNum{1.3}
& \swSuppJointNum{7.3}
& \swSuppJointNum{1.6}
& \swSuppJointNum{37.2}
& \swSuppJointNum{0.2}
& \swSuppJointNum{4.7}
& \swSuppJointNum{1.5}
& \swSuppJointNum{46.3}
& \swSuppPresNum{10.8} \\

Cosmos3-Super (Reasoner + Generator)
& \swSuppJointNum{1.3}
& \swSuppJointNum{4.9}
& \swSuppJointNum{1.3}
& \swSuppJointNum{41.0}
& \swSuppJointNum{0.2}
& \swSuppJointNum{1.5}
& \swSuppJointNum{1.6}
& \swSuppJointNum{48.3}
& \swSuppPresNum{18.6} \\

Cosmos3-Nano
& \swSuppJointNum{0.0}
& \swSuppJointNum{2.9}
& \swSuppJointNum{0.7}
& \swSuppJointNum{22.1}
& \swSuppJointNum{0.2}
& \swSuppJointNum{5.3}
& \swSuppJointNum{2.2}
& \swSuppJointNum{66.6}
& \swSuppPresNum{2.2} \\

RynnBrain1.1-9B
& \swSuppJointNum{0.2}
& \swSuppJointNum{0.9}
& \swSuppJointNum{0.5}
& \swSuppJointNum{26.5}
& \swSuppJointNum{0.4}
& \swSuppJointNum{2.4}
& \swSuppJointNum{1.1}
& \swSuppJointNum{68.1}
& \swSuppPresNum{14.3} \\

RynnBrain-8B
& \swSuppJointNum{0.4}
& \swSuppJointNum{1.5}
& \swSuppJointNum{0.2}
& \swSuppJointNum{13.2}
& \swSuppJointNum{0.5}
& \swSuppJointNum{2.9}
& \swSuppJointNum{1.3}
& \swSuppJointNum{80.0}
& \swSuppPresNum{17.2} \\

RynnUnify-Reasoner-8B
& \swSuppJointNum{0.7}
& \swSuppJointNum{3.8}
& \swSuppJointNum{0.2}
& \swSuppJointNum{27.4}
& \swSuppJointNum{0.4}
& \swSuppJointNum{5.4}
& \swSuppJointNum{2.4}
& \swSuppJointNum{59.7}
& \swSuppPresNum{10.5} \\

\bottomrule
\end{tabular*}
\end{minipage}\par\addvspace{10pt}

% B.2 
\clearpage
\subsection{Distance Estimation}
\label{app:distance_estimation}

Table~\ref{tab:distance_full} gives the complete results on the 51 distance-estimation triplets. Unlike the overall benchmark, where performance drops substantially from Level~2 to Level~3, 17 of the 28 models achieve higher accuracy on Level~3 than on Level~2 for this subset. We therefore examine how metric scale and camera field of view affect this reversal in the controlled study reported in Table~\ref{tab:depth_scale_camera}.

\par\addvspace{10pt}
\noindent\begin{minipage}{\linewidth}
\captionsetup{type=table,skip=5pt}
\centering
\definecolor{swmainband}{gray}{0.965}

\caption{
Distance-estimation accuracy on the 51 aligned triplets for all 28 evaluated models.
Values are Accuracy@10\% at Levels~2 and~3.
 Bold indicates the highest accuracy at each level across all models.}
\label{tab:distance_full}

\footnotesize
\newcommand{\swDepthNum}[1]{\makebox[1.75em][r]{#1}}
\renewcommand{\arraystretch}{1.08}
\setlength{\tabcolsep}{5.2pt}

\begin{tabular}{
@{}
p{\dimexpr0.465\textwidth-8pt\relax}
@{\hspace{16pt}}
p{\dimexpr0.535\textwidth-8pt\relax}
@{}
}
\toprule

\begin{tabular}[t]{
@{}
>{\raggedright\arraybackslash}
p{\dimexpr\linewidth-56pt-4\tabcolsep\relax}
*{2}{>{\centering\arraybackslash}p{28pt}}
@{}
}
\textbf{General-Purpose Models}
& \textbf{Level 2}
& \textbf{Level 3} \\
\end{tabular}
&
\begin{tabular}[t]{
@{}
>{\raggedright\arraybackslash}
p{\dimexpr\linewidth-56pt-4\tabcolsep\relax}
*{2}{>{\centering\arraybackslash}p{28pt}}
@{}
}
\textbf{Specialized Models}
& \textbf{Level 2}
& \textbf{Level 3} \\
\end{tabular}
\\
\midrule

\begin{tabular}[t]{
@{}
>{\raggedright\arraybackslash}
p{\dimexpr\linewidth-56pt-4\tabcolsep\relax}
*{2}{>{\centering\arraybackslash}p{28pt}}
@{}
}

\multicolumn{3}{l}{
\cellcolor{swmainband}
\color{black!85}
\textit{Proprietary Models}
}
\\

GPT-6.1-Sol
& \swDepthNum{21.6}
& \swDepthNum{\textbf{64.7}} \\

GPT-6-Astra
& \swDepthNum{11.8}
& \swDepthNum{47.1} \\

GPT-6-Sol
& \swDepthNum{25.5}
& \swDepthNum{27.5} \\

GPT-6-Luna
& \swDepthNum{25.5}
& \swDepthNum{21.6} \\

Gemini-4-Argon
& \swDepthNum{21.6}
& \swDepthNum{45.1} \\

Gemini-3.8-Flash
& \swDepthNum{13.7}
& \swDepthNum{17.6} \\

Gemini-3.5-Flash
& \swDepthNum{3.9}
& \swDepthNum{17.6} \\

Claude-Opus-5.5
& \swDepthNum{\textbf{33.3}}
& \swDepthNum{37.3} \\

Claude-Sonnet-5
& \swDepthNum{11.8}
& \swDepthNum{15.7} \\

\arrayrulecolor{black!40}
\cmidrule(lr){1-3}
\arrayrulecolor{black}

\multicolumn{3}{l}{
\cellcolor{swmainband}
\color{black!85}
\textit{Open-Weight Models}
}
\\

Qwen3.8-27B
& \swDepthNum{11.8}
& \swDepthNum{15.7} \\

Qwen3.5-27B
& \swDepthNum{2.0}
& \swDepthNum{5.9} \\

Qwen3.5-9B
& \swDepthNum{0.0}
& \swDepthNum{2.0} \\

Qwen3-VL-32B-Thinking
& \swDepthNum{2.0}
& \swDepthNum{0.0} \\

Qwen3-VL-32B-Instruct
& \swDepthNum{7.8}
& \swDepthNum{3.9} \\

Qwen3-VL-8B-Instruct
& \swDepthNum{2.0}
& \swDepthNum{0.0} \\

\end{tabular}

&

{\renewcommand{\arraystretch}{1.152004}
\begin{tabular}[t]{
@{}
>{\raggedright\arraybackslash}
p{\dimexpr\linewidth-56pt-4\tabcolsep\relax}
*{2}{>{\centering\arraybackslash}p{28pt}}
@{}
}

\multicolumn{3}{l}{
\cellcolor{swmainband}
\color{black!85}
\textit{Video Reasoning Models}
}
\\

OneThinker-8B
& \swDepthNum{0.0}
& \swDepthNum{0.0} \\

VideoKR-Qwen3-VL-8B
& \swDepthNum{0.0}
& \swDepthNum{0.0} \\

VideoKR-Qwen2.5-VL-7B
& \swDepthNum{3.9}
& \swDepthNum{0.0} \\

Video-R2
& \swDepthNum{0.0}
& \swDepthNum{3.9} \\

\arrayrulecolor{black!40}
\cmidrule(lr){1-3}
\arrayrulecolor{black}

\multicolumn{3}{l}{
\cellcolor{swmainband}
\color{black!85}
\textit{Embodied Models}
}
\\

Hy-Embodied-VLM-1.0
& \swDepthNum{5.9}
& \swDepthNum{3.9} \\

Cosmos-Reason2-32B
& \swDepthNum{0.0}
& \swDepthNum{0.0} \\

Cosmos-Reason2-8B
& \swDepthNum{0.0}
& \swDepthNum{2.0} \\

Cosmos3-Super (Reasoner)
& \swDepthNum{3.9}
& \swDepthNum{0.0} \\

Cosmos3-Super (Reasoner + Generator)
& \swDepthNum{2.0}
& \swDepthNum{2.0} \\

Cosmos3-Nano
& \swDepthNum{0.0}
& \swDepthNum{5.9} \\

RynnBrain1.1-9B
& \swDepthNum{0.0}
& \swDepthNum{3.9} \\

RynnBrain-8B
& \swDepthNum{13.7}
& \swDepthNum{19.6} \\

RynnUnify-Reasoner-8B
& \swDepthNum{5.9}
& \swDepthNum{13.7} \\

\end{tabular}}
\\

\bottomrule
\end{tabular}
\end{minipage}\par\addvspace{10pt}

To separate these two factors, we evaluate GPT-6.1-Sol, GPT-6-Astra, and Qwen3.8-27B under four input conditions: neither cue, scale prior only (D), horizontal field of view only (F), and both cues (D+F). D denotes the physical-size prior associated with the reference object in each instance, while F denotes the horizontal field of view of the corresponding camera. The standard benchmark setting corresponds to D-only. The question, sampled frames, timestamps, and reasoning prompt remain unchanged across the four conditions. Each condition is evaluated in three runs on the same 51 triplets.

\par\addvspace{10pt}
\noindent\begin{minipage}{\linewidth}
\captionsetup{type=table,skip=5pt}
\centering
\caption{
Sensitivity of distance estimation to the ball-diameter prior (D) and horizontal field of view (F).
Results are mean Accuracy@10\% $\pm$ sample standard deviation over three independent runs of 51 questions.
 Bold indicates the highest mean accuracy across the four input conditions for each model and level.}
\label{tab:scale_fov_ablation}

\footnotesize
\renewcommand{\arraystretch}{1.10}
\setlength{\tabcolsep}{6pt}

\begin{tabular*}{0.92\textwidth}{
@{\extracolsep{\fill}}
l
cc
cc
cc
cc
@{}
}
\toprule
&
\multicolumn{2}{c}{\textbf{None}}
&
\multicolumn{2}{c}{\textbf{Diameter}}
&
\multicolumn{2}{c}{\textbf{FOV}}
&
\multicolumn{2}{c}{\textbf{Both}}
\\
\cmidrule(lr){2-3}
\cmidrule(lr){4-5}
\cmidrule(lr){6-7}
\cmidrule(lr){8-9}

\textbf{Model}
& \textbf{L2} & \textbf{L3}
& \textbf{L2} & \textbf{L3}
& \textbf{L2} & \textbf{L3}
& \textbf{L2} & \textbf{L3}
\\
\midrule

GPT-6.1-Sol
& $4.6{\pm}2.3$
& $35.9{\pm}1.1$
& $19.0{\pm}2.3$
& $57.5{\pm}4.9$
& $25.5{\pm}0.0$
& $51.0{\pm}9.0$
& $\mathbf{54.2}{\pm}4.9$
& $\mathbf{60.8}{\pm}2.0$
\\

GPT-6-Astra
& $4.6{\pm}1.1$
& $32.7{\pm}1.1$
& $16.3{\pm}4.1$
& $57.5{\pm}7.4$
& $24.8{\pm}4.1$
& $48.4{\pm}1.1$
& $\mathbf{69.3}{\pm}2.3$
& $\mathbf{61.4}{\pm}3.0$
\\

Qwen3.8-27B
& $10.5{\pm}4.1$
& $12.4{\pm}4.9$
& $11.1{\pm}3.0$
& $20.9{\pm}2.3$
& $11.1{\pm}4.9$
& $13.1{\pm}4.9$
& $\mathbf{32.7}{\pm}13.1$
& $\mathbf{32.0}{\pm}4.9$
\\

\bottomrule
\end{tabular*}
\end{minipage}\par\addvspace{10pt}

Under the standard D-only setting, all three models perform better on Level~3 than on Level~2. Adding F to D produces substantially larger gains on Level~2 than on Level~3, and the Level~2--Level~3 gap becomes small when both cues are provided. These results show that the absence of camera-geometry information contributes substantially to the Level~2 deficit under the standard setting. The remaining errors under D+F indicate that scale and FOV alone do not fully explain the difficulty of distance estimation.

% B.3
\clearpage
\subsection{Failure Analysis}
\label{app:failure_analysis}

Section~\ref{sec:failure_modes} reports the failure distributions of GPT-6-Luna and Gemini-3.8-Flash at Levels~2 and~3. Each scored error contributes once through its primary attribution. The 46 fine-grained failure subtypes U01--U46 are grouped into seven failure modes F1--F7, defined in Table~\ref{tab:failure_modes}. Residual, boundary, and unresolved cases are retained separately. Percentages are computed over all incorrect responses for the corresponding model and level.

\par\addvspace{10pt}
\noindent\begin{minipage}{\linewidth}
\captionsetup{type=table,skip=5pt}
\centering
\caption{
Definitions of the seven failure modes used in the main-text analysis.
The final column gives the corresponding range of fine-grained subtypes.
}
\label{tab:failure_modes}
\footnotesize
\renewcommand{\arraystretch}{1.12}
\setlength{\tabcolsep}{5pt}

\begin{tabularx}{0.97\textwidth}{
@{}
>{\centering\arraybackslash}p{0.05\textwidth}
>{\raggedright\arraybackslash}p{0.25\textwidth}
X
>{\centering\arraybackslash}p{0.11\textwidth}
@{}
}
\toprule
\textbf{ID} &
\textbf{Failure mode} &
\textbf{Definition} &
\textbf{Subtypes} \\
\midrule

F1 &
Visual measurement &
A task-relevant quantity, such as displacement, angle, velocity, duration, force, or an instrument reading, is explicitly estimated from the visual input, but the estimate conflicts with the verified observation. &
U01--U05
\\

F2 &
Event and temporal alignment &
A quantity or state used in the solution is taken from the wrong event, stage of motion, time interval, or side of an event, such as using an average measured across a longer period instead of the state just before or just after the event. &
U06--U12
\\

F3 &
Object and state representation &
An object, motion state, direction, vector component, contact geometry, or physical role required for the solution is represented incorrectly. &
U13--U20
\\

F4 &
Physical modeling and unsupported assumptions &
A necessary component of the physical model is omitted, or an idealized condition such as no-slip rolling, perfectly elastic impact, lossless propagation, or resistance-free motion is imposed without support from the observed process. &
U21--U32
\\

F5 &
Dynamics and interaction reasoning &
The relation among physical quantities such as energy, momentum, impulse, force, or tension is formulated or applied incorrectly. &
U33--U42
\\

F6 &
Numerical calculation &
The relevant expression and numerical inputs are stated, but the reported numerical result does not follow from them beyond reasonable rounding. &
U43
\\

F7 &
Failure to use available evidence or constraints &
Available visual evidence, recoverable states, or physical constraints relevant to the required inference are incorrectly denied, rejected, ignored, or left unused. &
U44--U46
\\

\bottomrule
\end{tabularx}
\end{minipage}\par\addvspace{10pt}

Table~\ref{tab:failure_distribution_full} gives the complete composition underlying Fig.~\ref{fig:failure_distribution}. At Level~2, visual measurement (F1) accounts for 29.9\% of GPT-6-Luna errors and 27.1\% of Gemini-3.8-Flash errors. At Level~3, the F1 share decreases to 15.6\% and 14.7\%, while event and temporal alignment (F2) together with physical modeling and unsupported assumptions (F4) account for 55.8\% and 61.8\% of the errors respectively.

\par\addvspace{10pt}
\noindent\begin{minipage}{\linewidth}
\captionsetup{type=table,skip=6pt,width=0.86\linewidth}
\centering
\caption{Complete failure composition for GPT-6-Luna and Gemini-3.8-Flash at Levels~2 and~3. Each entry gives the count with its share (\%) in parentheses. Bold indicates the largest attribution share for each model and level.}
\label{tab:failure_distribution_full}
\small
\renewcommand{\arraystretch}{1.26}
\setlength{\tabcolsep}{8pt}
\newcommand{\failurevalue}[2]{\makebox[1.8em][r]{#1}\,\makebox[4.1em][r]{(#2\%)}}
\begin{tabular}{@{}l@{\hspace{18pt}}rr@{\hspace{24pt}}rr@{}}
\toprule
& \multicolumn{2}{c}{\textbf{GPT-6-Luna}} & \multicolumn{2}{c}{\textbf{Gemini-3.8-Flash}} \\
\cmidrule(lr){2-3}\cmidrule(lr){4-5}
Attribution & \multicolumn{1}{c}{Level~2} & \multicolumn{1}{c}{Level~3}
& \multicolumn{1}{c}{Level~2} & \multicolumn{1}{c}{Level~3} \\
\midrule
F1 & \failurevalue{85}{\textbf{29.9}} & \failurevalue{68}{15.6} & \failurevalue{79}{\textbf{27.1}} & \failurevalue{61}{14.7} \\
F2 & \failurevalue{57}{20.1} & \failurevalue{121}{27.8} & \failurevalue{56}{19.2} & \failurevalue{154}{\textbf{37.0}} \\
F3 & \failurevalue{16}{5.6} & \failurevalue{17}{3.9} & \failurevalue{8}{2.7} & \failurevalue{11}{2.6} \\
F4 & \failurevalue{62}{21.8} & \failurevalue{122}{\textbf{28.0}} & \failurevalue{45}{15.4} & \failurevalue{103}{24.8} \\
F5 & \failurevalue{5}{1.8} & \failurevalue{9}{2.1} & \failurevalue{3}{1.0} & \failurevalue{2}{0.5} \\
F6 & \failurevalue{0}{0.0} & \failurevalue{0}{0.0} & \failurevalue{1}{0.3} & \failurevalue{3}{0.7} \\
F7 & \failurevalue{11}{3.9} & \failurevalue{3}{0.7} & \failurevalue{1}{0.3} & \failurevalue{8}{1.9} \\
\midrule
R1 & \failurevalue{14}{4.9} & \failurevalue{19}{4.4} & \failurevalue{50}{17.1} & \failurevalue{20}{4.8} \\
R2 & \failurevalue{0}{0.0} & \failurevalue{12}{2.8} & \failurevalue{28}{9.6} & \failurevalue{49}{11.8} \\
Boundary & \failurevalue{26}{9.2} & \failurevalue{47}{10.8} & \failurevalue{21}{7.2} & \failurevalue{4}{1.0} \\
Unresolved & \failurevalue{8}{2.8} & \failurevalue{17}{3.9} & \failurevalue{0}{0.0} & \failurevalue{1}{0.2} \\
\midrule
\textbf{Total errors} & \multicolumn{1}{c}{\textbf{284}} & \multicolumn{1}{c}{\textbf{435}}
& \multicolumn{1}{c}{\textbf{292}} & \multicolumn{1}{c}{\textbf{416}} \\
\bottomrule
\end{tabular}
\end{minipage}\par\addvspace{10pt}

\par\noindent\begin{minipage}[t]{\linewidth}
\vspace{0pt}
\setlength{\parindent}{1em}
\indent R1 denotes an incorrect intermediate quantitative estimate whose source cannot be localized from the displayed reasoning, while R2 denotes a reasoning failure for which the primary mechanism cannot be identified reliably. Boundary cases arise from input, scoring, or reference conditions rather than an identifiable reasoning error, and unresolved cases do not expose enough intermediate reasoning to determine a failure mechanism. Because these cases remain in the denominator, the F1--F7 percentages do not necessarily sum to 100\%.
\end{minipage}\par

\begin{samepage}
The category boundaries follow the information exposed in the response. F1 is assigned only when an erroneous visual estimate can be identified and checked against the observation. F4 concerns the physical model or the assumptions required for its applicability, while F5 concerns an incorrect relation among physical quantities within the selected model. F6 is reserved for cases in which the displayed numerical result does not follow from the displayed expression and numerical inputs.

Table~\ref{tab:failure_subtypes} defines the 46 fine-grained failure subtypes used within F1--F7.
\end{samepage}

\begingroup
\fontsize{8}{10.2}\selectfont
\renewcommand{\arraystretch}{1.18}
\setlength{\tabcolsep}{4pt}
\setlength{\LTpre}{10pt}
\setlength{\LTpost}{10pt}
\setlength{\LTcapwidth}{0.97\textwidth}
\setlength{\LTleft}{\fill}
\setlength{\LTright}{\fill}
\setlength{\extrarowheight}{1.5pt}
\begin{longtable}{@{}
>{\centering\arraybackslash}p{0.055\textwidth}
>{\centering\arraybackslash}p{0.055\textwidth}
>{\raggedright\arraybackslash}p{0.28\textwidth}
>{\raggedright\arraybackslash}p{\dimexpr0.58\textwidth-24pt\relax}
@{}}
\caption{Fine-grained failure subtypes within F1--F7.}
\label{tab:failure_subtypes}
\label{tab:failure_subtypes_1}
\label{tab:failure_subtypes_2}
\label{tab:failure_subtypes_3}
\\
\toprule
\textbf{ID} &
\textbf{Family} &
\textbf{Fine-grained subtype} &
\textbf{Definition} \\
\midrule
\endfirsthead
\multicolumn{4}{l}{\footnotesize Table~\thetable\ (continued).}\\
\toprule
\textbf{ID} &
\textbf{Family} &
\textbf{Fine-grained subtype} &
\textbf{Definition} \\
\midrule
\endhead
\bottomrule
\endfoot
\bottomrule
\endlastfoot
U01 & F1 &
Kinematic-state estimate mismatch &
A visually estimated speed, angular speed, acceleration, speed ratio, or change in speed is inconsistent with the verified motion state.
\\*

U02 & F1 &
Geometric-quantity estimate mismatch &
A visually estimated displacement, height, drop, length, or angle is inconsistent with the verified geometry.
\\*

U03 & F1 &
Process-duration estimate mismatch &
The estimated duration of the relevant physical process is inconsistent with the verified duration.
\\

U04 & F1 &
Force or instrument-reading estimate mismatch &
A force, tension, or instrument reading recovered from the visual input is inconsistent with the verified value.
\\

U05 & F1 &
Incorrect readout over a specified frame interval &
For an explicitly specified frame interval, the reported displacement or elapsed time conflicts with the observations in that interval.
\\

\midrule

U06 & F2 &
Cross-window or cross-stage motion substituted for a local event state &
A quantity measured over a broad interval, across an interaction, or across multiple motion stages is used in place of the local state requested at a specific event, such as using an average measured across a longer period instead of the state just before or just after the event.
\\

U07 & F2 &
Event/stage state substitution or omission of an intervening event &
A state from another event or motion stage is used for the target event, or an intervening event that changes the relevant state is omitted.
\\

U08 & F2 &
Incorrect comparison interval for a change quantity &
A change quantity, such as an energy change or impulse, is evaluated between the wrong start and end events or states.
\\

U09 & F2 &
Sampled near-extremum substituted for the true extremum &
A sampled high or low point at which the object is still moving is treated as the true turning point or extremum.
\\

U10 & F2 &
Sampling interval substituted for physical event duration &
The time between sampled frames is treated as the duration of a shorter physical event, such as a collision or contact.
\\

U11 & F2 &
Contact duration confused with a full oscillation period &
The duration of a spring-mediated contact or compression--release process is taken to be a full oscillation period when the bodies separate earlier.
\\

U12 & F2 &
Trajectory turning point confused with a geometric endpoint &
A point where the object reverses its motion is treated as the physical endpoint of the track, device, or available path.
\\

\midrule

U13 & F3 &
Stationary/moving state substitution &
A moving object is treated as stationary, or a stationary object is treated as moving.
\\

U14 & F3 &
Omission of a nonzero motion term or vector component &
A nonzero contribution to the motion, or a required component of a vector quantity, is omitted from the represented state.
\\

U15 & F3 &
Object--trajectory identity swap &
The trajectory, displacement, or velocity of one object is assigned to another object.
\\

U16 & F3 &
Independent objects merged into common motion &
Objects that remain dynamically distinct are treated as a single body or as sharing a common velocity.
\\

U17 & F3 &
Incorrect direction or sign assignment &
The wrong direction or sign is assigned to a velocity, momentum, rotation, or another signed physical quantity under the chosen coordinate convention.
\\

U18 & F3 &
Speed magnitude confused with an axial component &
A relation involving total speed is incorrectly applied to a velocity component along a particular axis, or vice versa.
\\

U19 & F3 &
Incorrect contact location or normal &
The wrong contact surface, contact point, or collision normal is used to characterize the interaction.
\\

U20 & F3 &
Geometric radius confused with kinematic radius &
A geometric radius used for shape or rotational inertia is substituted for the effective radius governing a kinematic relation, such as the relation between angular motion and string speed.
\\

\midrule

U21 & F4 &
Rotation omitted from the dynamics or energy budget &
Rotational motion or rotational kinetic energy is required by the observed process, but the system is modeled using translational motion alone.
\\*

U22 & F4 &
Unsupported ideal rolling/no-slip constraint &
Ideal rolling, no slip, or the associated rigid-body relations are assumed without sufficient evidence that the observed motion satisfies those conditions.
\\*

U23 & F4 &
Unsupported elastic two-body or complete-transfer relation &
A perfectly elastic collision relation or complete velocity transfer, including equal-mass velocity exchange, is applied when the required conditions are not established by the observed interaction.
\\

U24 & F4 &
Spring-coupled body treated as a free isolated collider &
A body that remains dynamically coupled to a spring during the interaction is modeled as a free isolated body in a two-body collision.
\\

U25 & F4 &
Unsupported equal-speed reversal &
A rebound is assumed to reverse the direction of motion while preserving the speed, for example through an impulse of \(2mv\), without evidence that the pre- and post-impact speeds are equal.
\\

U26 & F4 &
Unsupported lossless state or energy propagation across stages &
A velocity, state, or energy value from an earlier stage is assumed to pass through later interactions or stages without loss or modification.
\\

U27 & F4 &
Unsupported ideal coupled-system dynamics &
A coupled system is modeled using ideal conditions, such as zero friction or negligible component inertia, without evidence that those assumptions apply.
\\

U28 & F4 &
Resistance-free dynamics substituted for the observed process &
Friction or resistance present in the physical process is omitted by treating the motion as resistance-free.
\\

U29 & F4 &
Approximate equality promoted to exact zero change &
Approximate equality, near-elastic behavior, or approximate conservation is treated as exact, leading a nonzero change to be set to zero.
\\

U30 & F4 &
Exact zero-speed limit substituted for a finite-frame state &
The exact zero-speed condition at a turning point or maximum-compression state is applied to a nearby sampled frame representing a finite-time state.
\\

U31 & F4 &
Same-phase states across cycles treated as identical &
States at the same nominal phase in different cycles are assumed to be identical despite changes accumulated between cycles.
\\

U32 & F4 &
Tangential velocity assumed unchanged during contact &
Horizontal or tangential velocity is assumed to remain unchanged through a contact interaction without evidence supporting that constraint.
\\

\midrule

U33 & F5 &
Incorrect formula coefficient or variable correspondence &
A required coefficient is omitted from a physical relation, or a coefficient or variable is associated with the wrong object or physical quantity.
\\*

U34 & F5 &
Coefficient of restitution conflated with an energy ratio &
The coefficient of restitution is inferred from the total translational kinetic-energy retention ratio using an invalid relation.
\\*

U35 & F5 &
Recoverable stored energy counted as permanent loss &
Energy temporarily stored as potential energy and subsequently released is still counted as a permanent energy loss.
\\

U36 & F5 &
Initial kinetic state omitted from an energy difference &
The initial state contains nonzero kinetic energy, but the energy change is computed using only a potential-energy difference.
\\

U37 & F5 &
Interaction impulse conflated with net impulse &
The equal-and-opposite impulses exchanged by two interacting bodies are treated as equal-and-opposite net impulses even when external forces also contribute.
\\

U38 & F5 &
Force or tension transferred across interacting sides without justification &
A force or tension acting on one side of a system is applied directly to another side without establishing the condition required for the two values to be equal.
\\

U39 & F5 &
Variable force replaced by a fixed near-peak force &
A force that varies during the interaction is replaced by a fixed value near its peak and applied over the entire interval.
\\

U40 & F5 &
Contact-induced deceleration attributed to flight resistance &
A reduction in speed caused by contact with another object or surface is attributed instead to resistance during free motion.
\\

U41 & F5 &
Coefficient of restitution inferred from qualitative motion alone &
A coefficient of restitution is inferred from motion direction or other qualitative observations without the required comparison of relative velocities before and after the interaction.
\\

U42 & F5 &
Inconsistent displacement--duration--velocity relation &
The reported velocity is incompatible with an explicitly stated displacement and a localizable duration, while the visible solution does not expose a numerical operation that would justify attributing the discrepancy to arithmetic execution.
\\

\midrule

U43 & F6 &
Numerical evaluation inconsistent with the displayed expression &
The numerical result does not follow from the expression and numerical inputs written in the solution, and the discrepancy cannot be explained by reasonable rounding.
\\

\midrule

U44 & F7 &
Recorded post-event or motion stage incorrectly denied &
An event or subsequent motion stage relevant to the question is claimed to be absent even though it is present in the provided observations.
\\

U45 & F7 &
Recoverable state rejected as unestimable &
A state such as speed, height, or displacement is treated as unavailable because it is not stated explicitly, although the available spatial and temporal evidence supports its estimation.
\\

U46 & F7 &
Available conservation constraint not used &
A required state is declared indeterminate because a quantity is missing even though that quantity can be derived from the available state using an applicable conservation relation.
\\
\end{longtable}
\endgroup

\par\noindent\begin{minipage}{\linewidth}
We additionally examine Level~3 responses from GPT-6-Sol, Gemini-3.8-Flash, GPT-6-Luna, Gemini-3.5-Flash, Claude-Sonnet-5, Qwen3.5-27B, and Qwen3.5-9B. We select 492 Level~3 questions that are answered incorrectly by at least three of the seven models. Across these questions, the seven models produce 3,444 responses in total. A first substantive error can be identified from the visible solution in 2,520 incorrect responses. Among these cases, the first error occurs in identifying the relevant event, state, or time interval for 41.0\% of the responses, and in choosing or applying the physical model or relation for 34.2\%. Only 0.2\% first fail in numerical calculation.

Representative aligned Level~2--Level~3 failure cases are provided in Appendix~\ref{app:failure_cases}.
\end{minipage}\par

% B.4
\clearpage
\subsection{Process-Level Evaluation and Judge Validation}
\label{app:process_analysis}

\noindent\textbf{Evaluation setup and scoring.}
In Sec.~\ref{sec:process_analysis}, we evaluate Level~2 and Level~3 responses from GPT-6-Astra, Gemini-3.8-Flash, Claude-Sonnet-5, and Qwen3.8-27B on the 500 triplets.
GPT-6.1-Sol and GPT-5.6-Luna independently evaluate each response at four sequential stages of the problem-solving process: identifying the event and stage of motion required by the question (A), recovering the required physical quantities from the relevant visual evidence (B), selecting an applicable physical model (C), and deriving and computing the answer (D). The judges receive the question, candidate response, sampled frames with timestamps, and the reference answer and unit. The complete judging prompt is reproduced in Fig.~\ref{fig:process_judge_prompt}.

Table~\ref{tab:process_rubric} gives the scoring criteria for the four stages. Scores~0 and~1 distinguish a substantial error from a local error, while score~2 indicates valid reasoning at that stage. A stage is marked \textit{unverifiable} when the available evidence is insufficient to judge it, \textit{not shown} when the response does not provide enough reasoning to assign a score, and \textit{not applicable} when that stage is not required by the solution. These statuses are kept separate from score~0. At Stage~C, an assumption that is neither supported nor contradicted by the sampled frames is marked \textit{unverifiable}. Because the four stages are sequential, a consequence of an earlier error is not recorded as a new error at a later stage unless an additional error can be identified independently. Human--judge agreement under this rubric is reported in Table~\ref{tab:process_human} of the main paper.

\par\addvspace{10pt}
\noindent\begin{minipage}{\linewidth}
\captionsetup{type=table,skip=5pt}
\centering
\caption{
Scoring criteria for the four reasoning stages defined in Sec.~\ref{sec:process_analysis}.
}
\label{tab:process_rubric}
\footnotesize
\renewcommand{\arraystretch}{1.16}
\setlength{\tabcolsep}{7pt}
\setlength{\baselineskip}{10.5pt}
\setlength{\extrarowheight}{1pt}

\begin{tabularx}{\textwidth}{
@{}
>{\centering\arraybackslash}p{0.045\textwidth}
>{\hsize=1.2\hsize\linewidth=\hsize\raggedright\arraybackslash}X
>{\hsize=0.95\hsize\linewidth=\hsize\raggedright\arraybackslash}X
>{\hsize=0.85\hsize\linewidth=\hsize\raggedright\arraybackslash}X
@{}
}
\toprule
\textbf{Stage} &
\textbf{0: Invalid} &
\textbf{1: Partly valid} &
\textbf{2: Valid} \\
\midrule

A &
The solution identifies the wrong target object, physical event, motion phase, temporal interval, or requested quantity. Correct reasoning therefore requires replacing the physical state to which the subsequent analysis is applied. &
The target event and motion stage are identified correctly, but a secondary condition, timing description, or other local part of the event interpretation requires correction. &
The target object, event, motion stage, temporal interval, and requested quantity used in the displayed reasoning are correctly identified.
\\[5pt]

B &
A qualitative observation is contradicted by the provided frames, the main procedure used to obtain a required quantity is invalid, or an unsupported value or assumption is substituted for the required visual measurement. Correcting the error requires replacing the acquisition procedure or the visual state on which it is based. &
The observations and main measurement procedure remain usable, but a specific reading, scale or calibration basis, or other local measurement detail requires correction. &
The observations used in the solution and the resulting physical quantities are adequately grounded in the provided frames at the precision supported by the visual evidence.
\\[5pt]

C &
A central physical law, model, or assumption is invalid for the observed process or contradicted by the available evidence. The physical relation governing the subsequent reasoning must therefore be replaced. &
The main physical model remains applicable, but an auxiliary relation, condition, or assumption requires local correction. &
The physical relations used in the solution are applicable to the observed process, and the conditions required for their use are supported by the available evidence.
\\[5pt]

D &
The displayed algebraic or computational procedure is incorrect in its basic structure and cannot be repaired by correcting a local numerical operation. &
The derivation remains valid, but a local substitution, arithmetic operation, sign, magnitude, or unit conversion is incorrect. &
The displayed mathematical transformations and numerical computation are correct conditional on the physical relations and numerical inputs stated in the solution.
\\

\bottomrule
\end{tabularx}
\end{minipage}\par\addvspace{10pt}

\clearpage
\noindent\textbf{Attribution leakage.}
We next examine whether the judges assign an additional Stage~C error after an error has already been identified at Stage~A or~B. Table~\ref{tab:additional_stage_c} considers cases in which both judges assign score~0 or~1 at the indicated earlier stage and both assign a numerical score at Stage~C. GPT-5.6-Luna assigns an additional Stage~C error more often in all four settings. Such a label may indicate a separate error in physical modeling, but it may also result from the error already identified at the earlier stage.

We inspect 60 disagreements in which the judges differ on Stage~C after both have identified an error at Stage~A or~B. Among the 43 responses with an additional Stage~C error assigned only by GPT-5.6-Luna, 36 reflect the consequence of the earlier error, while seven contain a separate Stage~C error. All 17 responses with an additional Stage~C error assigned only by GPT-6.1-Sol contain a separate Stage~C error (Table~\ref{tab:attribution_source}). The former cases correspond to the attribution leakage described in Sec.~\ref{sec:process_analysis}: the consequence of an earlier error is counted again as an error at a later stage.

The counts in Table~\ref{tab:attribution_source} describe the inspected disagreements and are used to distinguish the two sources of an additional Stage~C label.

\par\addvspace{10pt}
\noindent\begin{minipage}{\linewidth}
\centering
\begin{tabular}{@{}p{0.50\linewidth}@{\hspace{0.03\linewidth}}p{0.47\linewidth}@{}}
\begin{minipage}[t]{\linewidth}
\vspace{0pt}
\captionsetup{type=table,skip=0pt}
\caption{
Additional Stage~C error labels after both judges identify an error at Stage~A or~B.
The \textit{Cases} column gives the number of responses for which both judges identify the earlier error and both assign a numerical score at Stage~C.
}
\label{tab:additional_stage_c}
\end{minipage} &
\begin{minipage}[t]{\linewidth}
\vspace{0pt}
\captionsetup{type=table,skip=0pt}
\caption{
Source of the additional Stage~C labels in the 60 inspected disagreements.
``Only'' means that the named judge assigns an additional
Stage~C error and the other judge does not.
}
\label{tab:attribution_source}
\end{minipage} \\[5pt]
\begin{minipage}[t]{\linewidth}
\vspace{0pt}
\small
\renewcommand{\arraystretch}{1.12}
\setlength{\tabcolsep}{3pt}

\begin{tabular*}{\linewidth}{
  @{\extracolsep{\fill}}llrrr@{}
}
\toprule
& & &
\multicolumn{2}{c}{\textbf{Stage C Errors}} \\
\cmidrule(lr){4-5}
\textbf{Earlier stage} &
\textbf{Level} &
\textbf{Cases} &
\textbf{GPT-6.1-Sol} &
\textbf{GPT-5.6-Luna} \\
\midrule
A & 2 & 36  & 3  & 15 \\
A & 3 & 90  & 19 & 40 \\
B & 2 & 267 & 27 & 68 \\
B & 3 & 383 & 71 & 96 \\
\bottomrule
\end{tabular*}
\end{minipage} &
\begin{minipage}[t]{\linewidth}
\vspace{0pt}
\small
\renewcommand{\arraystretch}{1.12}
\setlength{\tabcolsep}{3pt}

\begin{tabularx}{\linewidth}{
  @{}
  >{\raggedright\arraybackslash}p{0.43\linewidth}
  >{\centering\arraybackslash}X
  >{\centering\arraybackslash}X
  @{}
}
\toprule
& \multicolumn{2}{c}{\textbf{Stage C Error Labels}} \\
\cmidrule(lr){2-3}
\textbf{Judge} &
\textbf{Consequence of an earlier error} &
\textbf{Separate Stage C error} \\
\midrule
GPT-5.6-Luna only & 36 & 7 \\
GPT-6.1-Sol only  & 0  & 17 \\
\bottomrule
\end{tabularx}
\end{minipage}
\end{tabular}
\end{minipage}\par\addvspace{10pt}

\clearpage
\noindent\makebox[\linewidth][c]{%
\begin{minipage}{0.98\linewidth}
\captionsetup{type=figure}
\centering
\includegraphics[page=1,width=\linewidth]{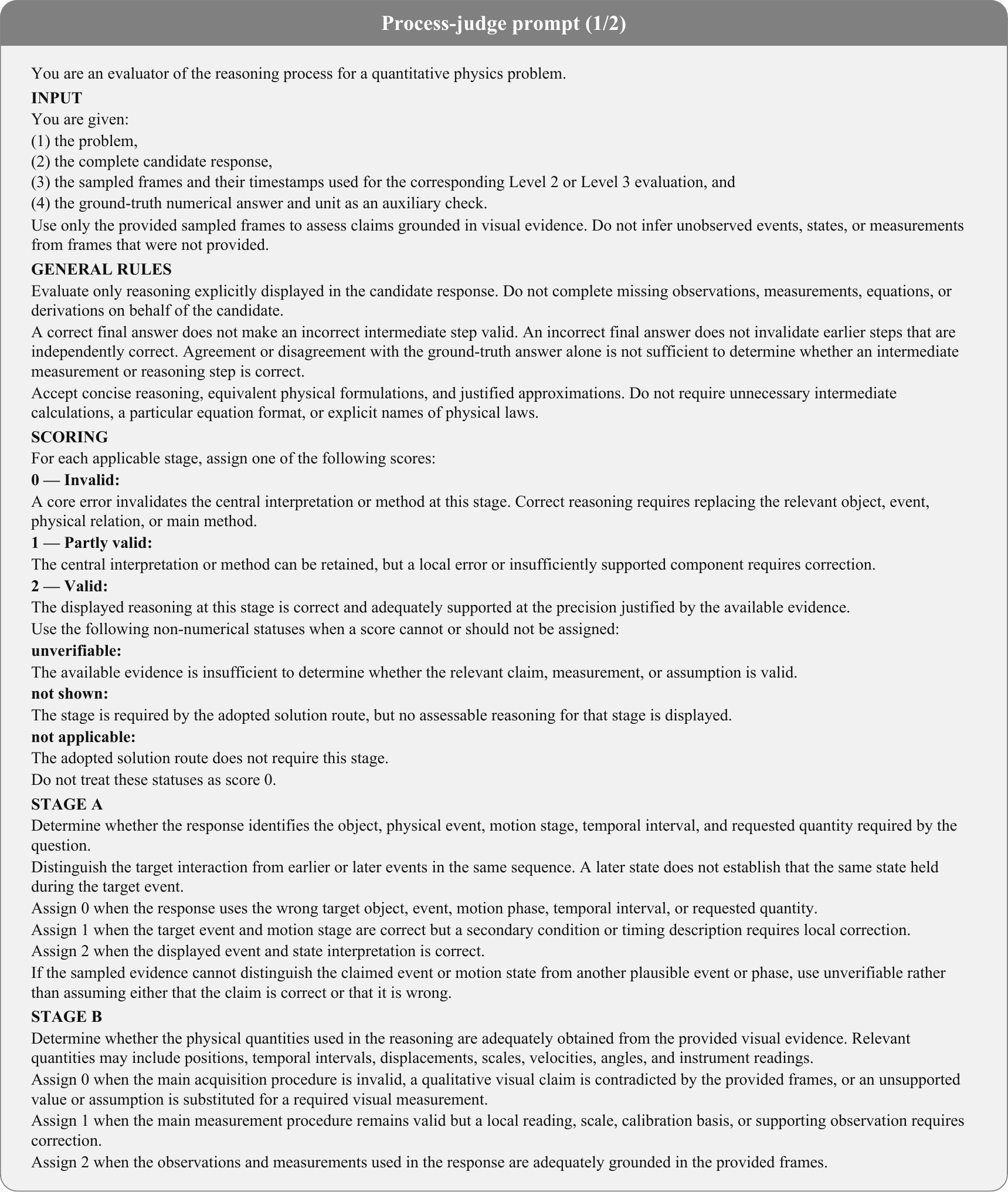}
\caption{
Process-judge prompt used at Levels~2 and~3 (part~1 of~2): inputs, scoring rules, and Stages~A and~B.
}
\label{fig:process_judge_prompt}
\end{minipage}%
}\par

\clearpage
\noindent\makebox[\linewidth][c]{%
\begin{minipage}{0.98\linewidth}
\captionsetup{type=figure}
\centering
\includegraphics[page=2,width=\linewidth]{suppl/figures/b/process_judge_prompt.pdf}
\caption*{
\textbf{Figure~\ref{fig:process_judge_prompt} (continued).}
Part~2 of~2: the remaining Stage~B rules, the boundary between Stages~B and~C, Stages~C and~D, the rule for attributing errors across stages, and the instance fields.
}
\end{minipage}%
}\par
\clearpage
\section{Dataset Examples}
\suppressfloats[t]
\label{app:dataset_examples}

Figure~\ref{fig:dataset_examples} presents representative examples from the seven mechanics families in \swname{}. Each example specifies the queried physical quantity and the relevant event or motion stage, together with sampled frames from the corresponding Level~2 simulated video and Level~3 real-world recording. Reference answers are shown for all three levels; Level~1 is text-only and therefore has no associated visual frames.

\begin{figure*}[t]
    \centering
    \includegraphics[width=\textwidth,height=0.82\textheight,keepaspectratio]{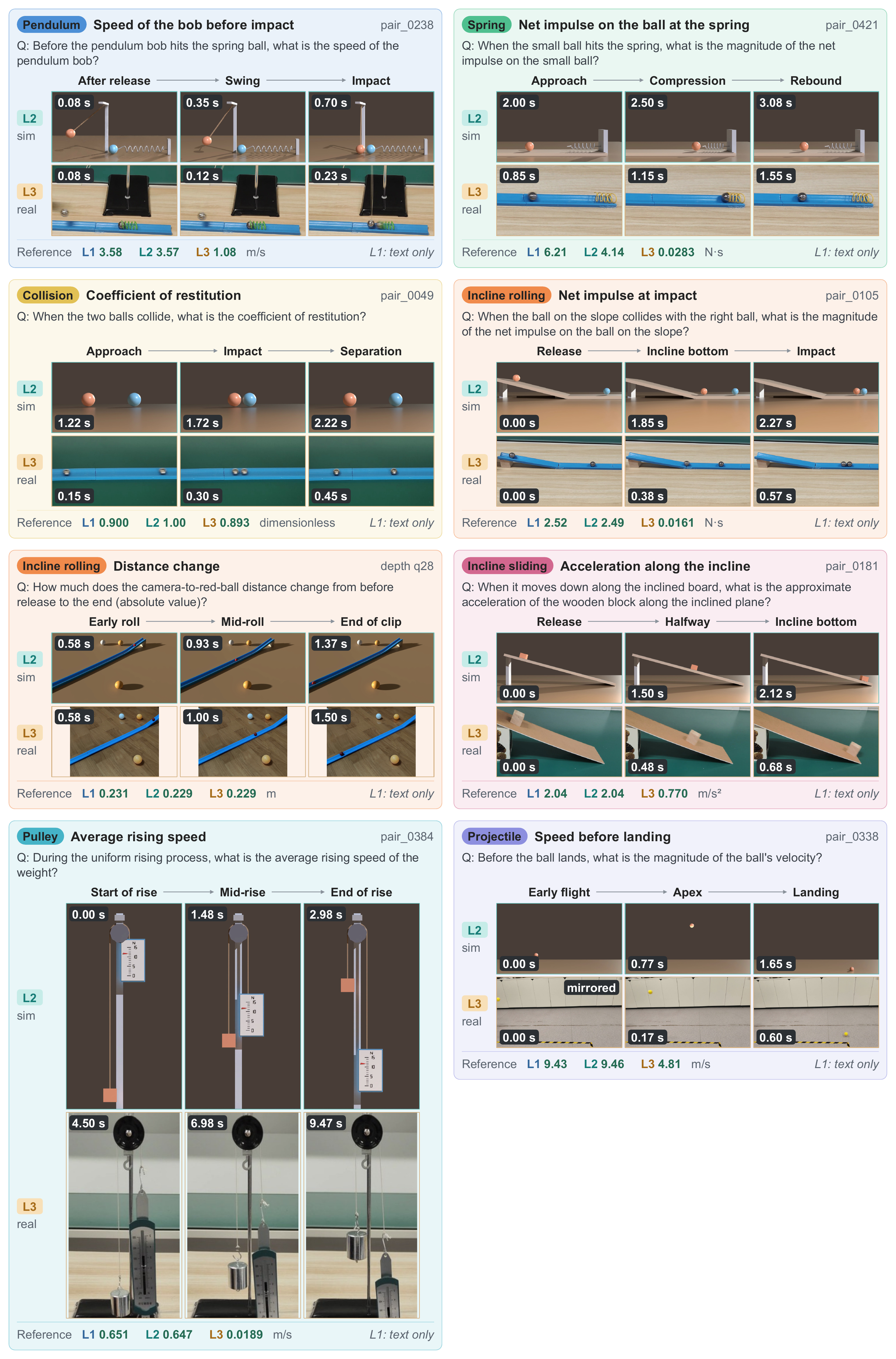}
    \caption{
    Level alignment for eight simulated--real scene pairs spanning seven mechanics families, including a DynamicDepth distance-change example.
    Each panel pairs a scene with a corresponding quantitative question.
    Columns are matched by physical event or motion stage rather than by time; timestamps are relative to the beginning of each source clip.
    The first displayed pendulum and DynamicDepth frames are selected after release, and the pulley crops focus on the moving mass and pulley.
    Reference answers are level-specific, and Level~1 is text-only.
    Display frames and crops are drawn from the source videos, not the frozen evaluation frames.
    For display, the real-world projectile frames are horizontally mirrored to match the simulated motion direction.
    }
    \label{fig:dataset_examples}
    \label{fig:supp_level_alignment}
\end{figure*}

Across the three levels, corresponding instances preserve the object roles, interaction structure, target event or motion stage, queried physical quantity, and unit, while their numerical parameters and reference answers are determined independently. The examples therefore illustrate the structural alignment used in \swname{}, rather than identical numerical realizations of the same physical instance.

\clearpage
\section{Additional Case Studies}
\label{app:case_studies}
\suppressfloats[t]

\subsection{Scale \texorpdfstring{$\times$}{x} FOV Diagnostic Cases}
\label{app:distance_cases}
Each case in Figs.~\ref{fig:d2_q18_sol_l2}--\ref{fig:d2_q19_astra_l2} compares the four conditions in Table~\ref{tab:depth_scale_camera} for a fixed question, model, and level.

\begingroup
\setlength{\intextsep}{6pt}

% Case 01: q18, GPT-6.1-Sol, L2
\begin{figure}[!ht]
    \centering
    \includegraphics[width=0.96\linewidth,trim=0 150bp 0 0,clip]{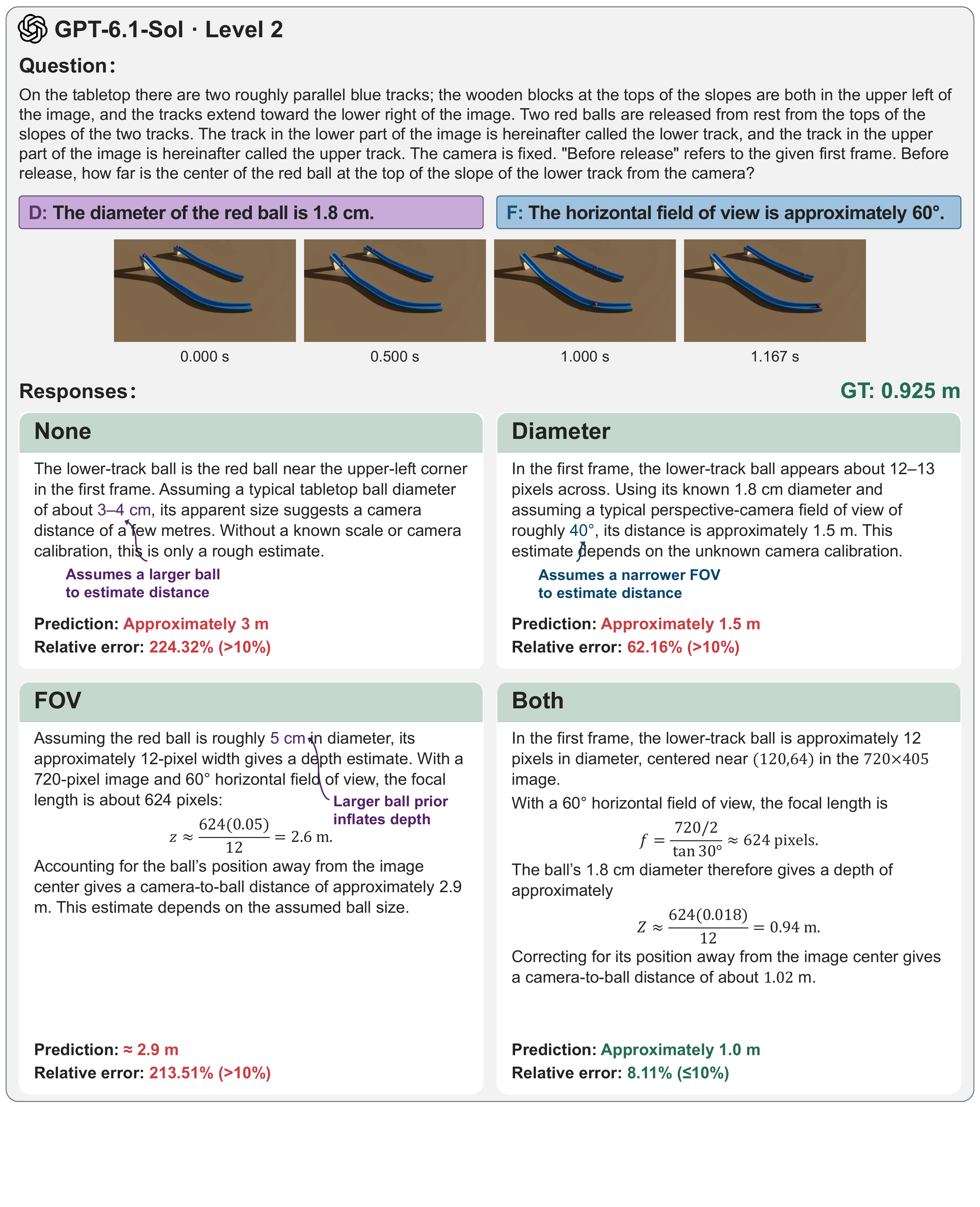}
    \caption{GPT-6.1-Sol at Level~2. Under Diameter, the model assumes a $40^\circ$ FOV (reference: $60^\circ$). Under FOV, it assumes a 5\,cm ball diameter (reference: 1.8\,cm). Both assumptions increase the estimated depth. Only Both passes the 10\% distance-error threshold. Blue and purple mark camera and diameter assumptions; green and red mark final errors at or below 10\% and above 10\%, respectively.}
    \label{fig:d2_q18_sol_l2}
\end{figure}
\clearpage

% Case 02: q18, GPT-6.1-Sol, L3
\begin{figure}[p]
    \centering
    \includegraphics[width=0.96\linewidth]{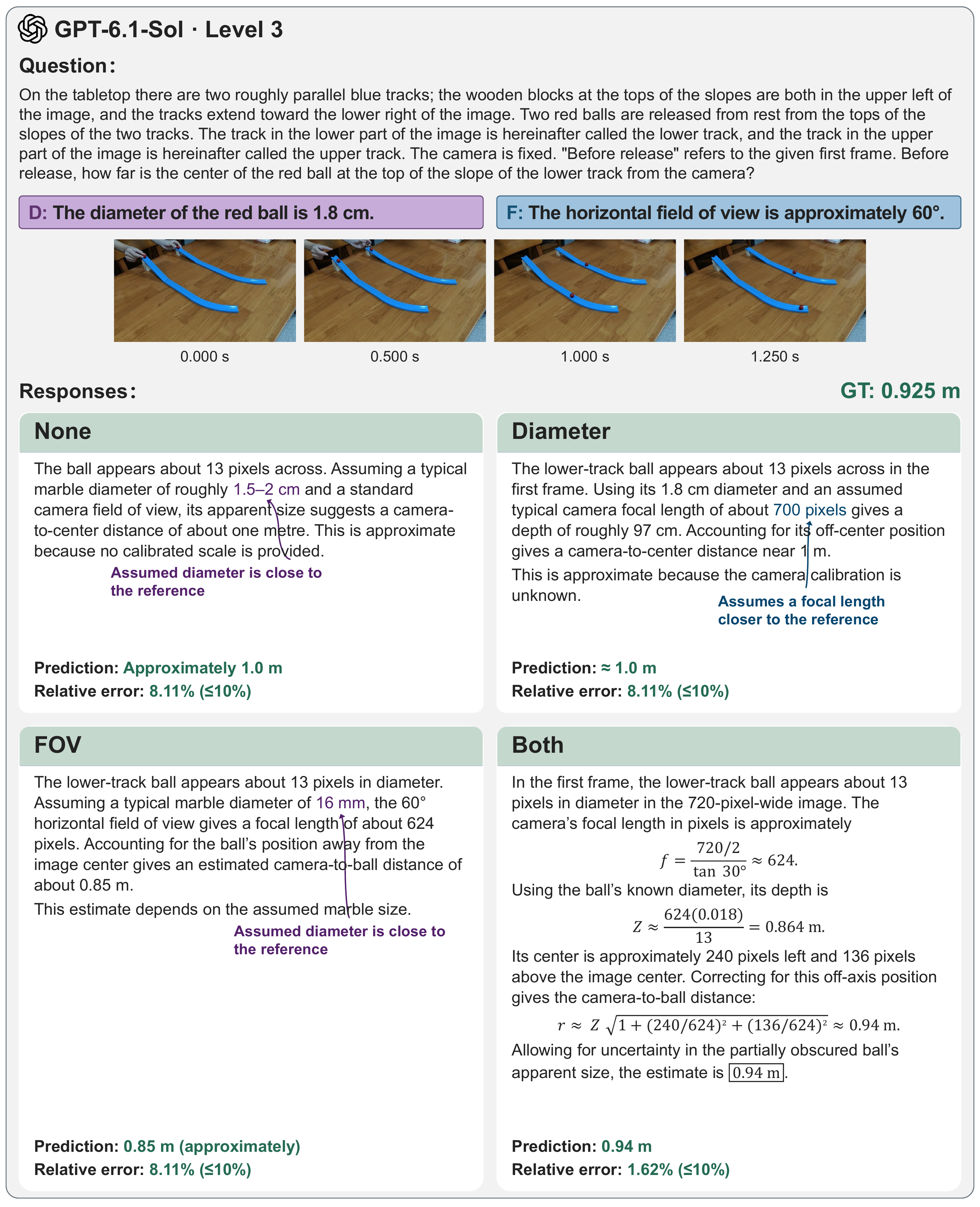}
    \caption{GPT-6.1-Sol at Level~3. Under Diameter, the model assumes a 700-pixel focal length (reference: approximately 624 pixels). Under FOV, it assumes a 16\,mm ball diameter (reference: 18\,mm). Both parameter estimates are close to the references. All four final distance estimates pass the 10\% threshold.}
    \label{fig:d2_q18_sol_l3}
\end{figure}
\clearpage

% Case 03: q03, GPT-6-Astra, L2
\begin{figure}[p]
    \centering
    \includegraphics[width=0.96\linewidth]{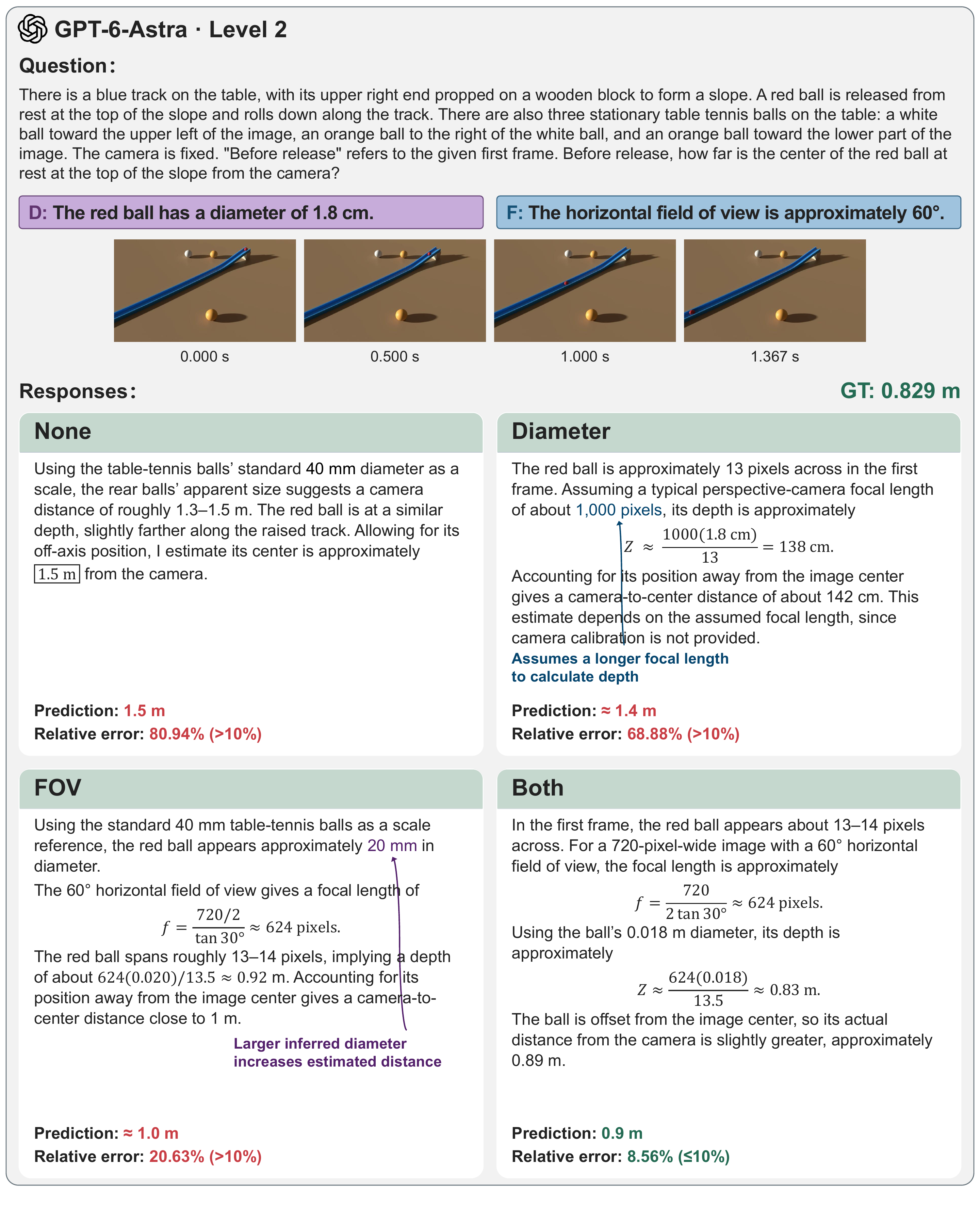}
    \caption{GPT-6-Astra at Level~2. Under Diameter, the model assumes a 1,000-pixel focal length (reference: approximately 624 pixels). Under FOV, it estimates a 20\,mm red-ball diameter from the table-tennis balls (reference: 18\,mm). These assumptions increase the calculated depth. Only Both passes the 10\% distance-error threshold, with 8.56\% error.}
    \label{fig:d2_q03_astra_l2}
\end{figure}
\clearpage

% Case 04: q03, GPT-6-Astra, L3
\begin{figure}[p]
    \centering
    \includegraphics[width=0.96\linewidth]{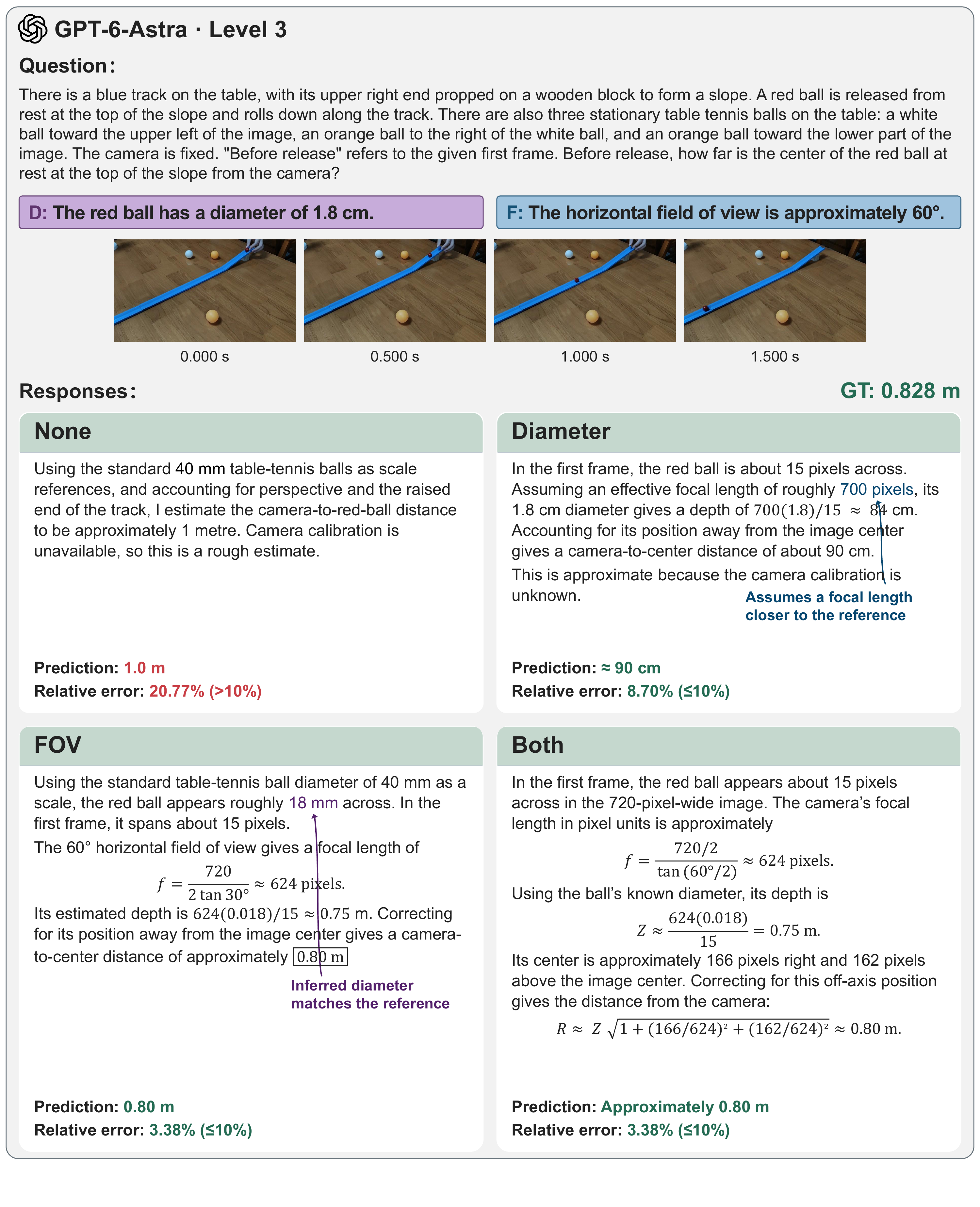}
    \caption{GPT-6-Astra at Level~3. Under Diameter, the assumed 700-pixel focal length is close to the reference of approximately 624 pixels. Under FOV, the inferred 18\,mm red-ball diameter matches the reference. Diameter, FOV, and Both pass the 10\% distance-error threshold; None yields 20.77\% error.}
    \label{fig:d2_q03_astra_l3}
\end{figure}
\clearpage

% Case 05: q19, Qwen3.8-27B, L2
\begin{figure}[p]
    \centering
    \includegraphics[width=0.96\linewidth]{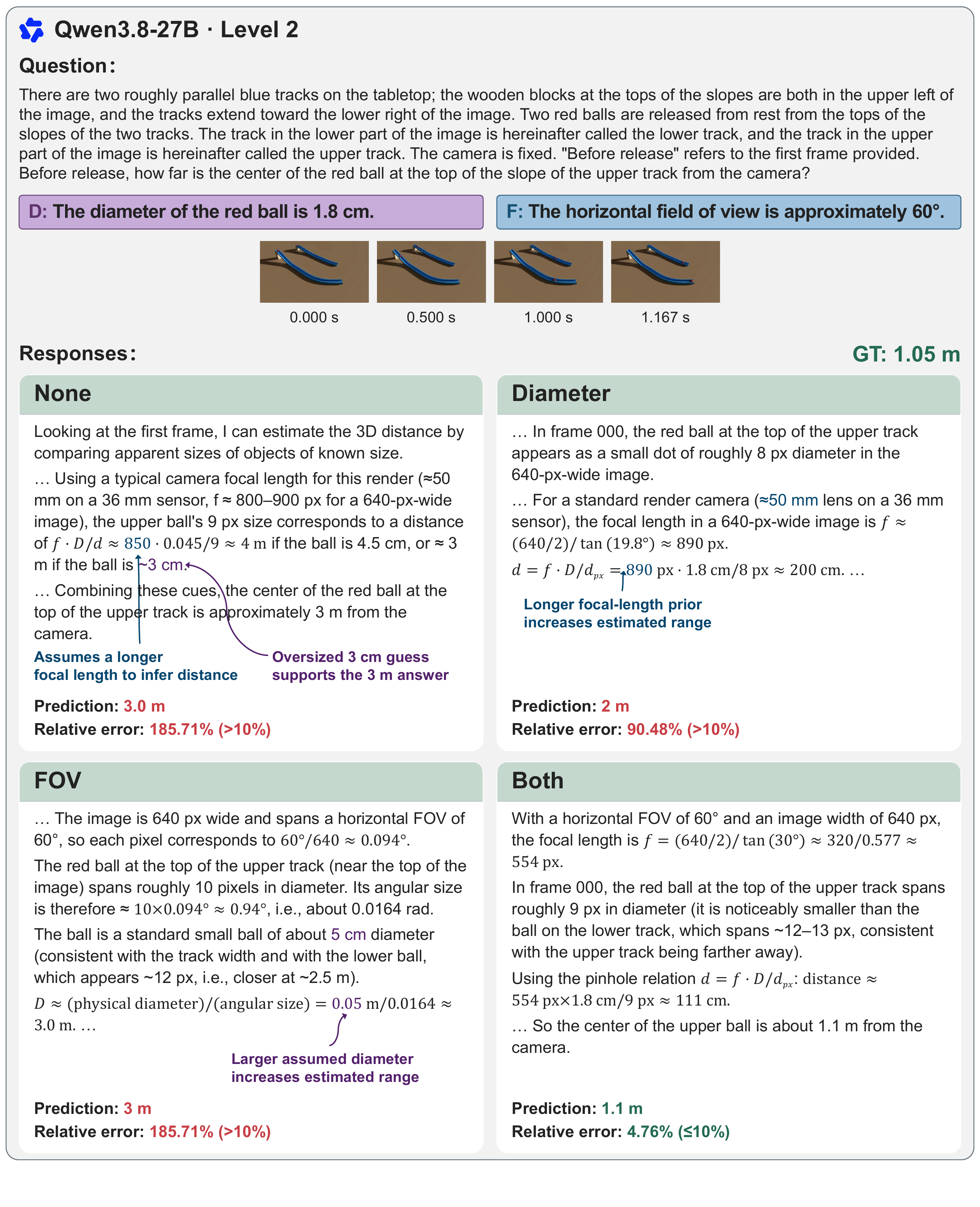}
    \caption{Qwen3.8-27B at Level~2. Under Diameter, the model assumes a 50\,mm lens on a 36\,mm sensor, implying a $39.6^\circ$ FOV rather than the $60^\circ$ reference. Under FOV, it assumes a 5\,cm ball diameter rather than 1.8\,cm. These assumptions increase the estimated distance. Only Both passes the 10\% threshold, with 4.76\% error. Ellipses mark omitted response text.}
    \label{fig:d2_q19_qwen_l2}
\end{figure}
\clearpage

% Case 06: q19, Qwen3.8-27B, L3
\begin{figure}[p]
    \centering
    \includegraphics[width=0.96\linewidth]{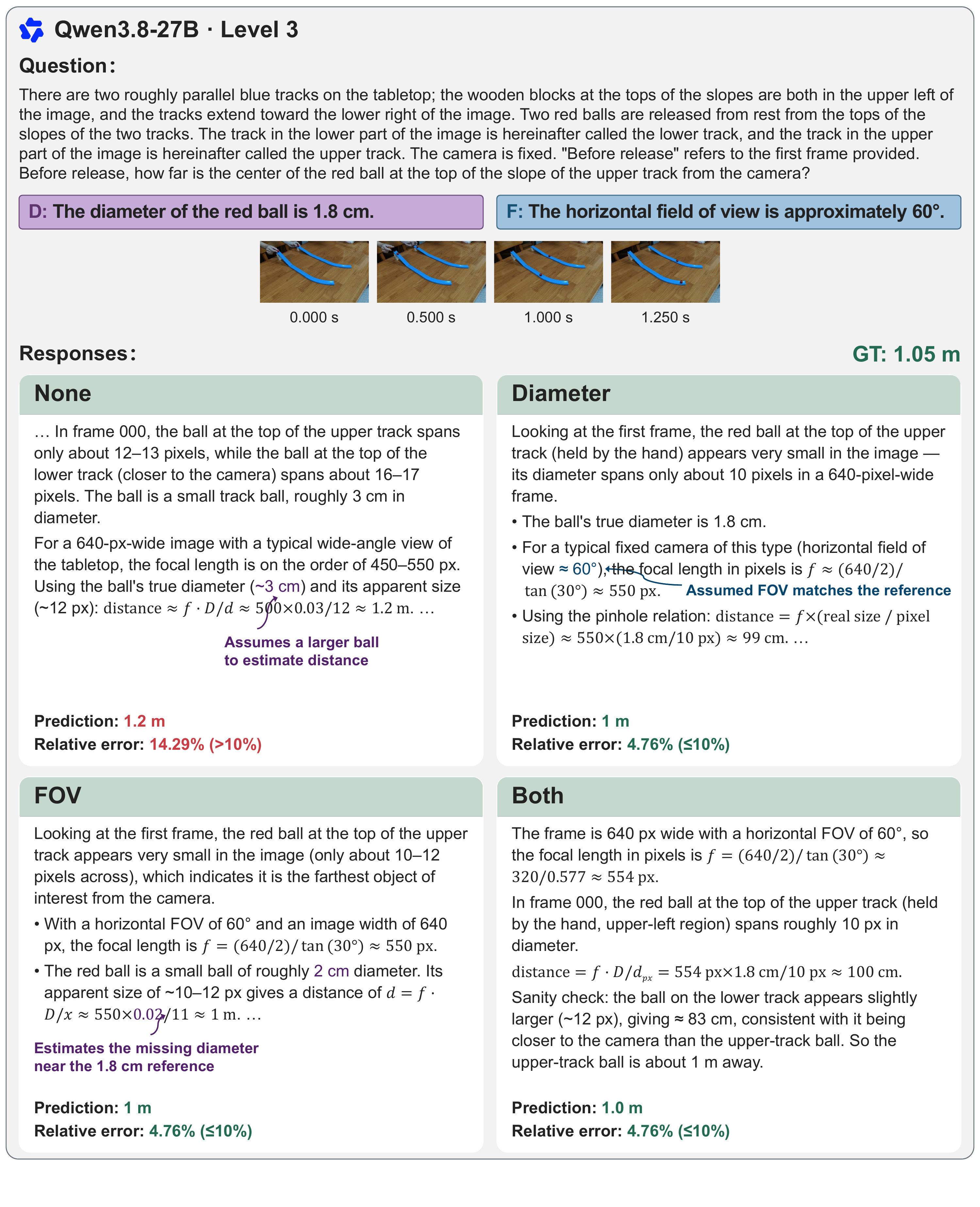}
    \caption{Qwen3.8-27B at Level~3. Under Diameter, the assumed $60^\circ$ FOV matches the reference. Under FOV, the estimated 2\,cm ball diameter is close to the 1.8\,cm reference. Diameter, FOV, and Both each predict 1.0\,m, with 4.76\% relative error. None predicts 1.2\,m, with 14.29\% error. Ellipses mark omitted response text.}
    \label{fig:d2_q19_qwen_l3}
\end{figure}
\clearpage

% Case 07: q02, GPT-6.1-Sol, L2
\begin{figure}[p]
    \centering
    \includegraphics[width=0.96\linewidth]{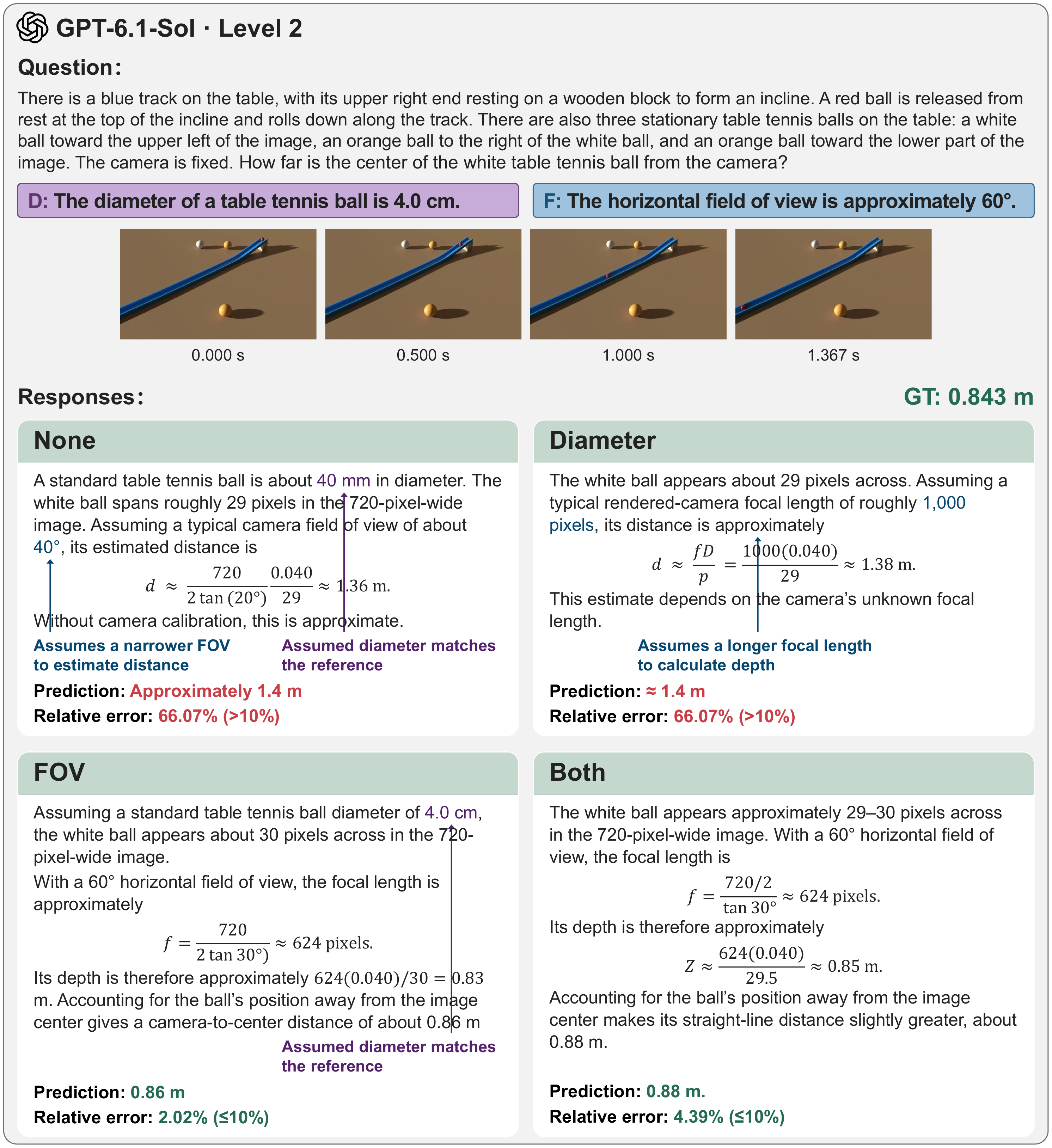}
    \caption{GPT-6.1-Sol at Level~2. Under FOV, the model supplies the correct 4.0\,cm diameter of a table tennis ball and predicts 0.86\,m (2.02\% relative error). Under None and Diameter, the assumed $40^\circ$ FOV and 1,000-pixel focal length yield 1.4\,m (66.07\% error). Both predicts 0.88\,m (4.39\% error).}
    \label{fig:d2_q02_sol_l2}
\end{figure}
\clearpage

% Case 09: q19, GPT-6-Astra, L2
\begin{figure}[p]
    \centering
    \includegraphics[width=0.96\linewidth]{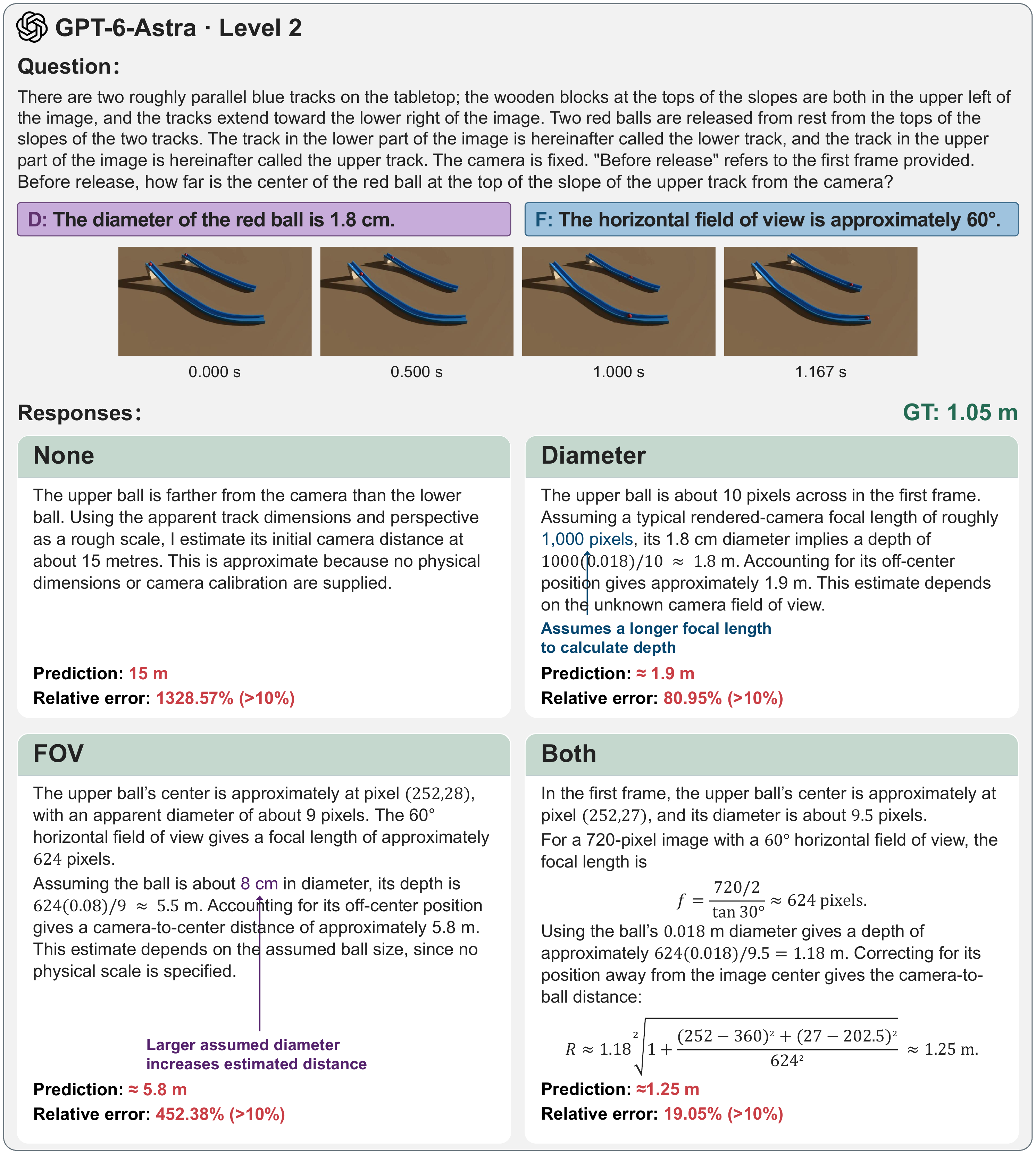}
    \caption{GPT-6-Astra at Level~2. Under Diameter, the model assumes a 1,000-pixel focal length (reference: approximately 624 pixels), increasing the calculated depth. Under FOV, it assumes an 8\,cm ball diameter instead of 1.8\,cm and predicts 5.8\,m. With Both, the model uses the supplied diameter and FOV and predicts 1.25\,m, compared with the 1.05\,m reference (19.05\% relative error).}
    \label{fig:d2_q19_astra_l2}
\end{figure}
\clearpage

\endgroup

\subsection{Additional Physical-Reasoning Cases}
\label{app:failure_cases}
Figures~\ref{fig:d1_18}--\ref{fig:d1_42} illustrate the failure mechanisms in Sec.~\ref{app:failure_analysis} using GPT-6-Luna and Gemini-3.8-Flash responses. Each Error annotation checks a claim in the response against the question, sampled frames, or the applicable physical relation. Colors identify the primary failure family, pink highlights locate the passages discussed in Error, and ellipses mark omitted response text.

% D.2 curated proposal: 9 figures, 14 responses. Original IDs retained.
\begingroup
\setlength{\floatsep}{8pt}
\setlength{\intextsep}{8pt}
\setlength{\textfloatsep}{8pt}
\renewcommand{\topfraction}{0.95}
\renewcommand{\bottomfraction}{0.95}
\renewcommand{\textfraction}{0.02}
\renewcommand{\floatpagefraction}{0.5}
\setcounter{topnumber}{4}
\setcounter{totalnumber}{6}
\captionsetup{font=small,skip=5pt}
\makeatletter
\setlength{\@fptop}{0pt plus 1fil}
\setlength{\@fpsep}{8pt}
\setlength{\@fpbot}{0pt plus 1fil}
\makeatother

\begin{figure}[!htbp]
    \centering
    \includegraphics[width=\linewidth]{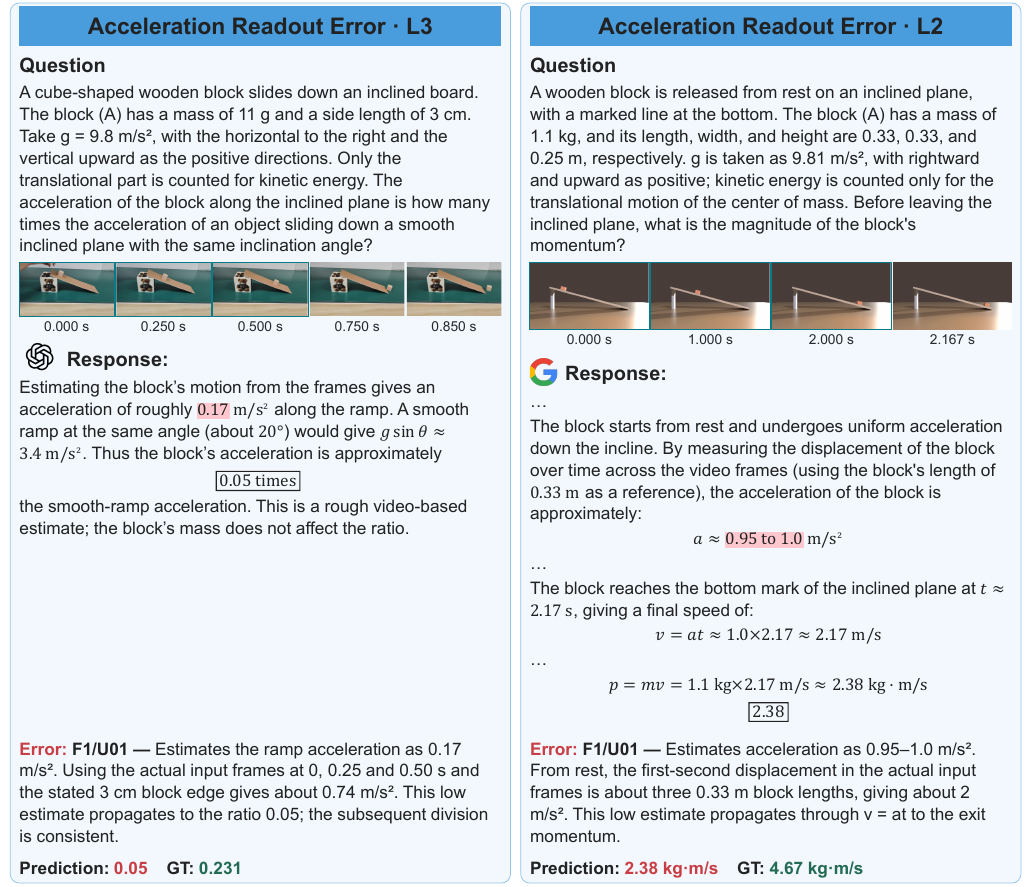}
    \caption{\textbf{Acceleration estimates propagated to different target quantities.} Independent GPT-6-Luna L3 (left) and Gemini-3.8-Flash L2 (right) responses. The low acceleration estimate produces a low acceleration ratio on the left and a low exit momentum on the right.}
    \label{fig:d1_18}
\end{figure}

\begin{figure}[!htbp]
    \centering
    \includegraphics[width=\linewidth]{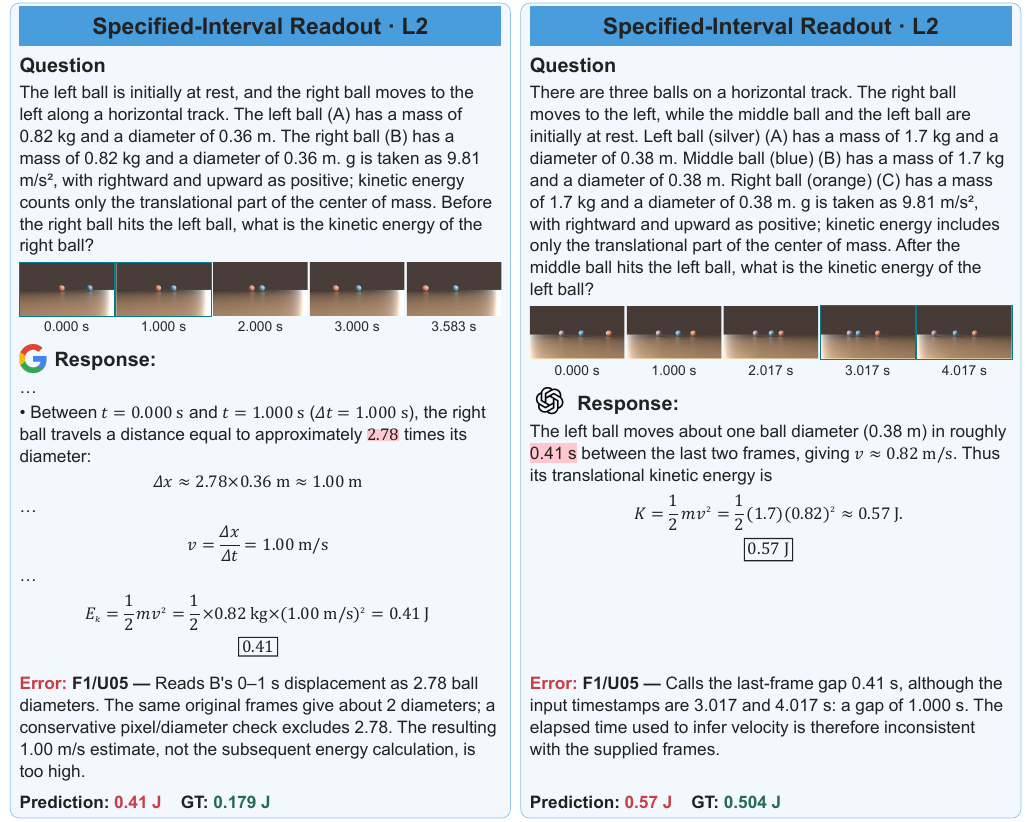}
    \caption{\textbf{Incorrect readouts within explicitly selected frame intervals.} Independent Gemini-3.8-Flash L2 (left) and GPT-6-Luna L2 (right) responses. The left response overreads the ball displacement as 2.78 diameters. The right response describes the 1 s gap between the final two input frames as 0.41 s.}
    \label{fig:d1_21}
\end{figure}

\begin{figure}[!htbp]
    \centering
    \includegraphics[width=\linewidth]{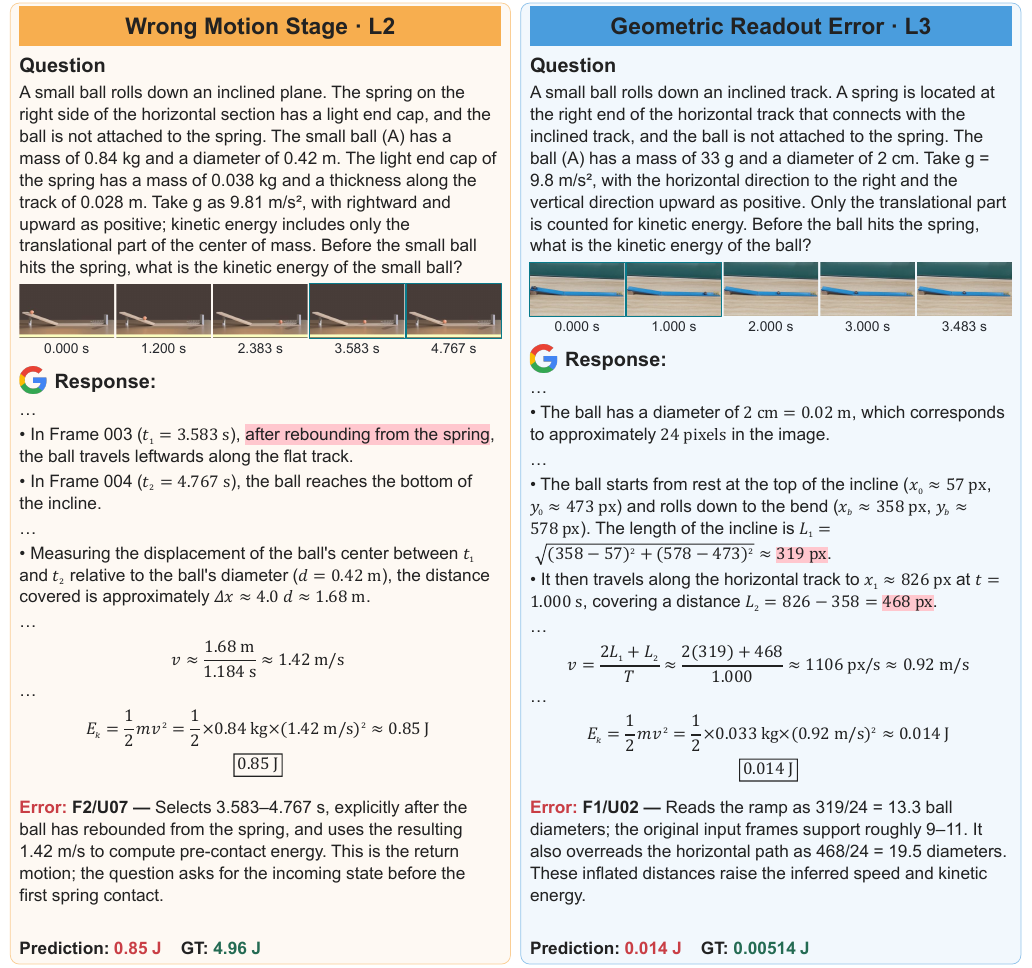}
    \caption{\textbf{Return motion substituted for the incoming state and overread path lengths.} Gemini-3.8-Flash on aligned L2 (left) and L3 (right) problems. L2 explicitly uses motion after the spring rebound to compute energy before spring contact. L3 overreads the ramp and horizontal path lengths relative to the supplied ball diameter, inflating its speed and energy estimates.}
    \label{fig:d1_03}
\end{figure}

\begin{figure}[!htbp]
    \centering
    \includegraphics[width=\linewidth]{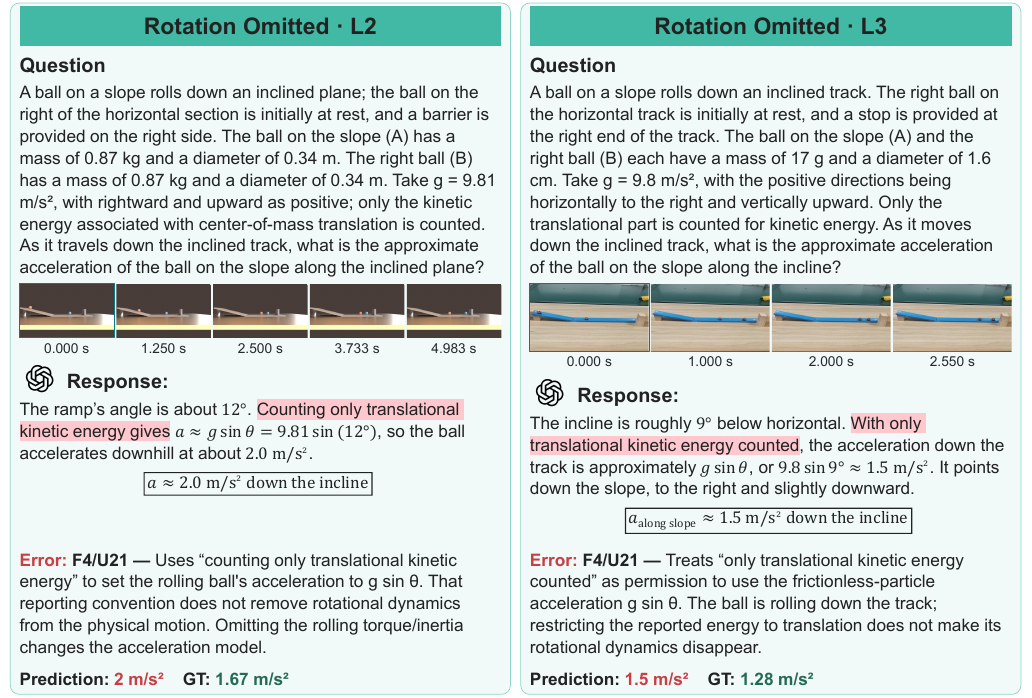}
    \caption{\textbf{Translational-only reporting used to remove rotational dynamics.} GPT-6-Luna on aligned L2 (left) and L3 (right) problems. Both responses interpret the instruction to count only translational kinetic energy as permission to omit rotational dynamics and use the frictionless-particle acceleration \(g\sin\theta\).}
    \label{fig:d1_05}
\end{figure}

\begin{figure}[!htbp]
    \centering
    \includegraphics[width=\linewidth]{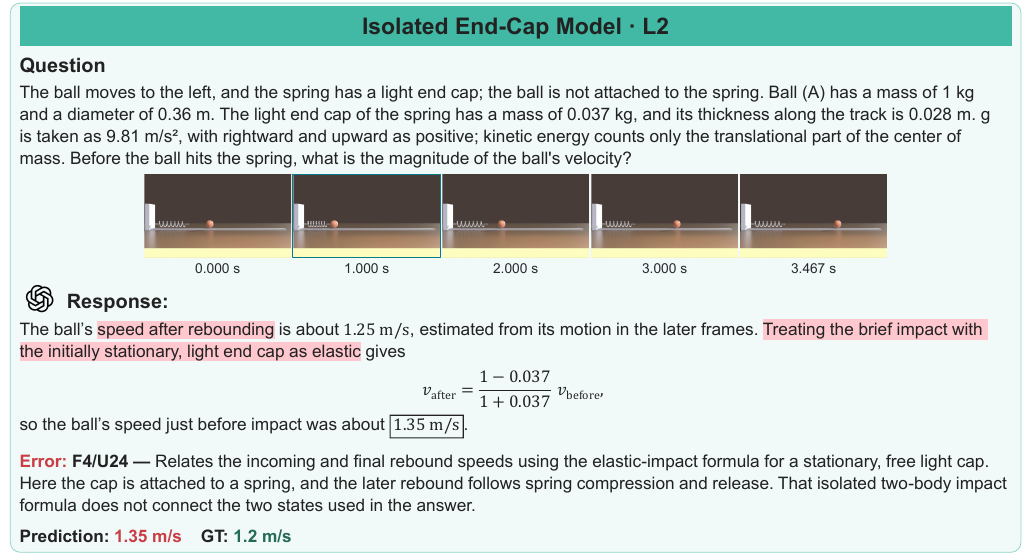}
    \caption{\textbf{A spring-connected end cap treated as a free collider.} GPT-6-Luna at Level~2. The response applies an isolated elastic two-body impact formula to connect incoming and eventual rebound speeds, even though the cap remains coupled to the spring during compression and release.}
    \label{fig:d1_30}
\end{figure}

\begin{figure}[!htbp]
    \centering
    \includegraphics[width=\linewidth]{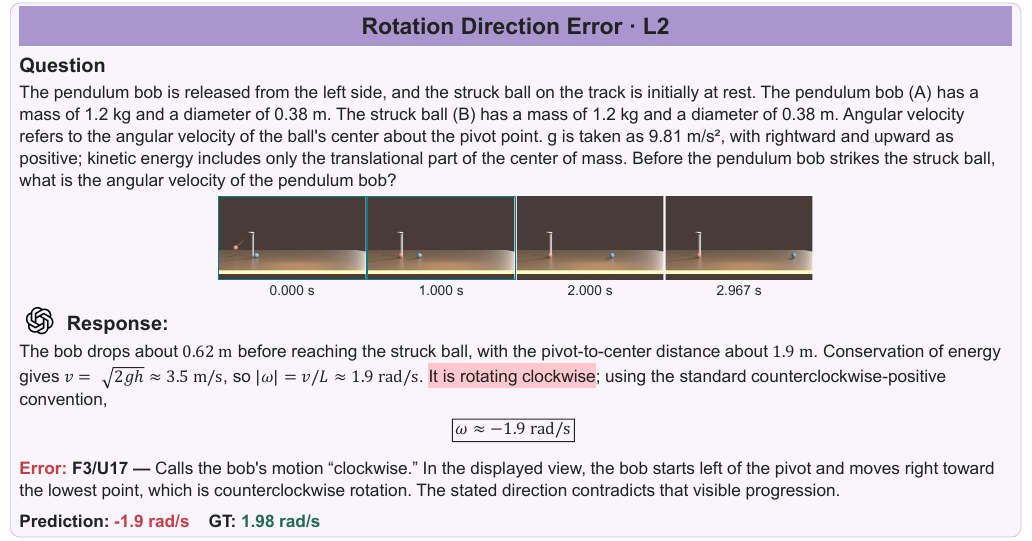}
    \caption{\textbf{Visible rotation direction labeled clockwise.} GPT-6-Luna at Level~2. The bob moves from the left of the pivot toward the lowest point, corresponding to counterclockwise rotation in the displayed view. The response explicitly calls it clockwise.}
    \label{fig:d1_29}
\end{figure}

\begin{figure}[!htbp]
    \centering
    \includegraphics[width=\linewidth]{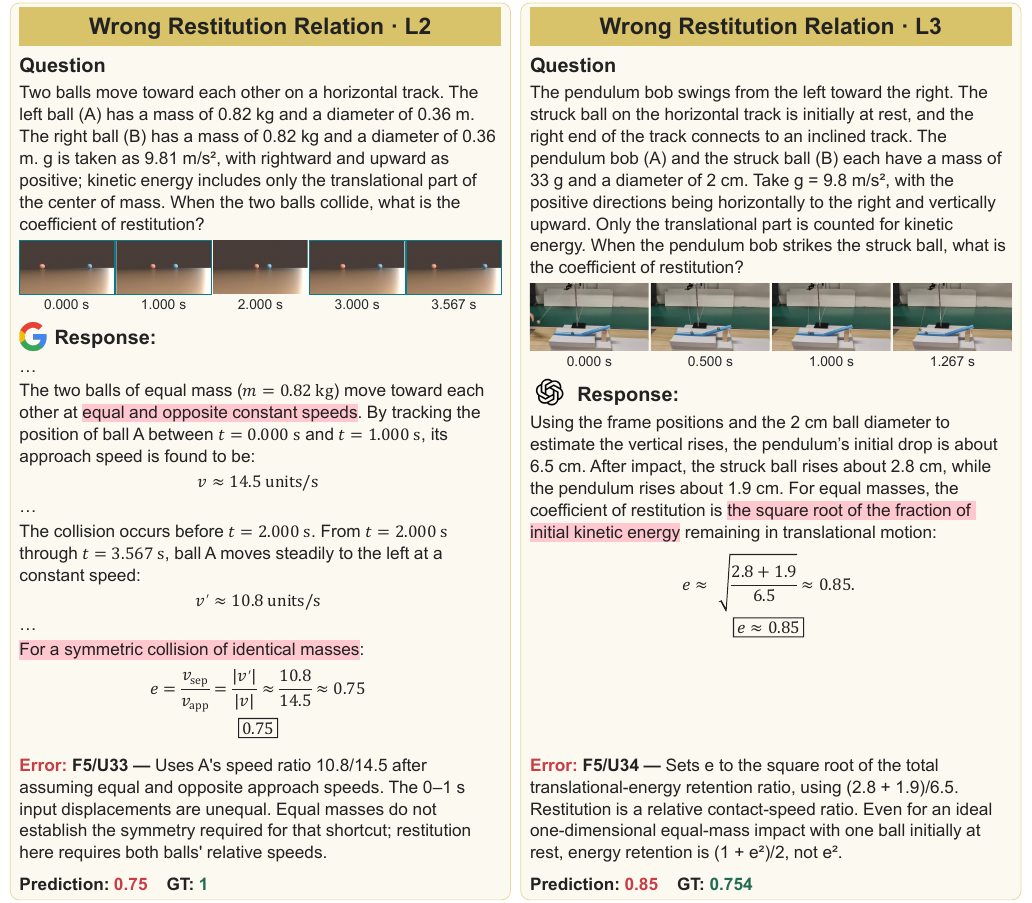}
    \caption{\textbf{Restitution confused with single-ball and system-energy ratios.} Independent Gemini-3.8-Flash L2 (left) and GPT-6-Luna L3 (right) responses. The left response assumes equal and opposite incoming speeds and uses one ball's speed ratio, although the first two input frames show unequal displacements. The right response equates restitution with the square root of total translational-energy retention, which is not the relative contact-speed ratio.}
    \label{fig:d1_32}
\end{figure}

\begin{figure}[!htbp]
    \centering
    \includegraphics[width=\linewidth]{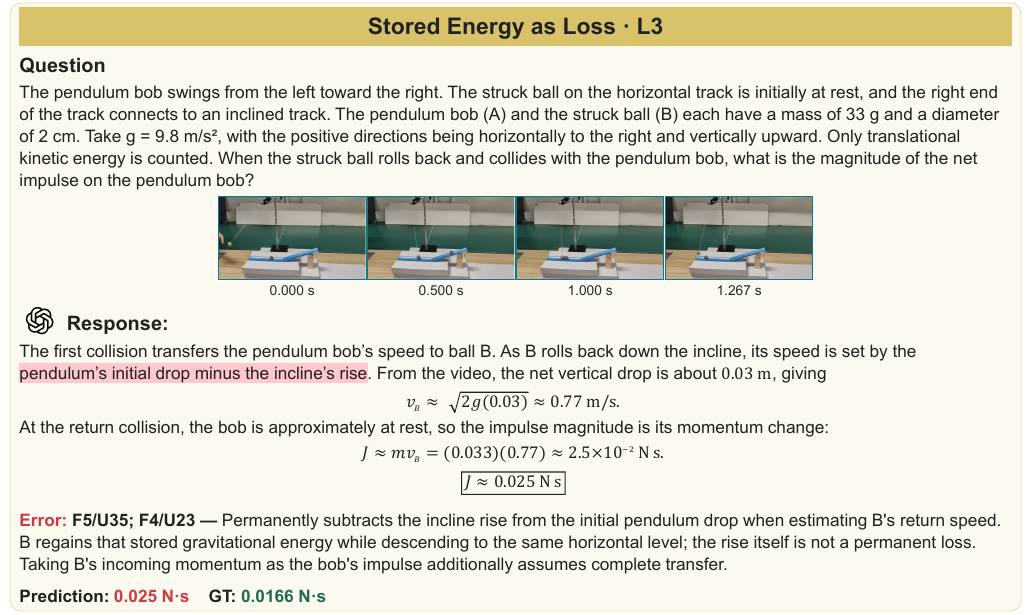}
    \caption{\textbf{Recoverable potential energy treated as permanent loss.} GPT-6-Luna at Level~3. The response subtracts the incline rise when computing return speed, although that stored gravitational energy is released on descent to the original horizontal level. It additionally assumes complete transfer when assigning B's incoming momentum to the bob's impulse.}
    \label{fig:d1_33}
\end{figure}

\begin{figure}[!htbp]
    \centering
    \includegraphics[width=\linewidth]{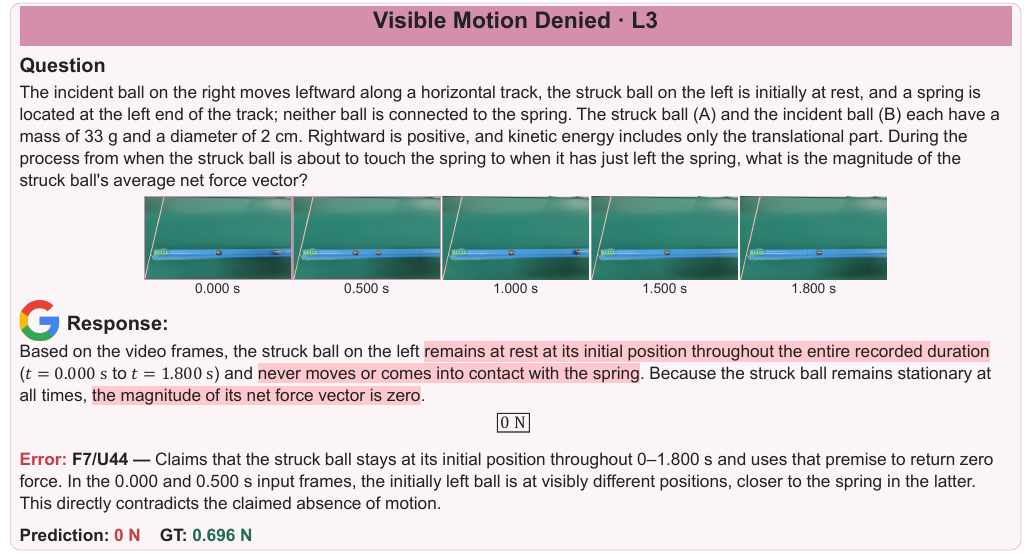}
    \caption{\textbf{Visible struck-ball motion denied to infer zero force.} Gemini-3.8-Flash at Level~3. The response claims that the struck ball stays at its initial position throughout the recording and returns zero force. Its displacement between the 0.000 and 0.500 s input frames directly contradicts that stationary account.}
    \label{fig:d1_42}
\end{figure}
\clearpage
\endgroup

\subsection{Process Judge Scoring Cases}
\label{app:judge_scoring_cases}
Figures~\ref{fig:d3_01a}--\ref{fig:d3_04} show candidate responses with both judges' assessments and human annotations under the rubric in Sec.~\ref{app:process_analysis}.

\noindent\makebox[\linewidth][c]{%
\begin{minipage}{0.96\linewidth}
\captionsetup{type=figure}
\centering
\includegraphics[width=\linewidth]{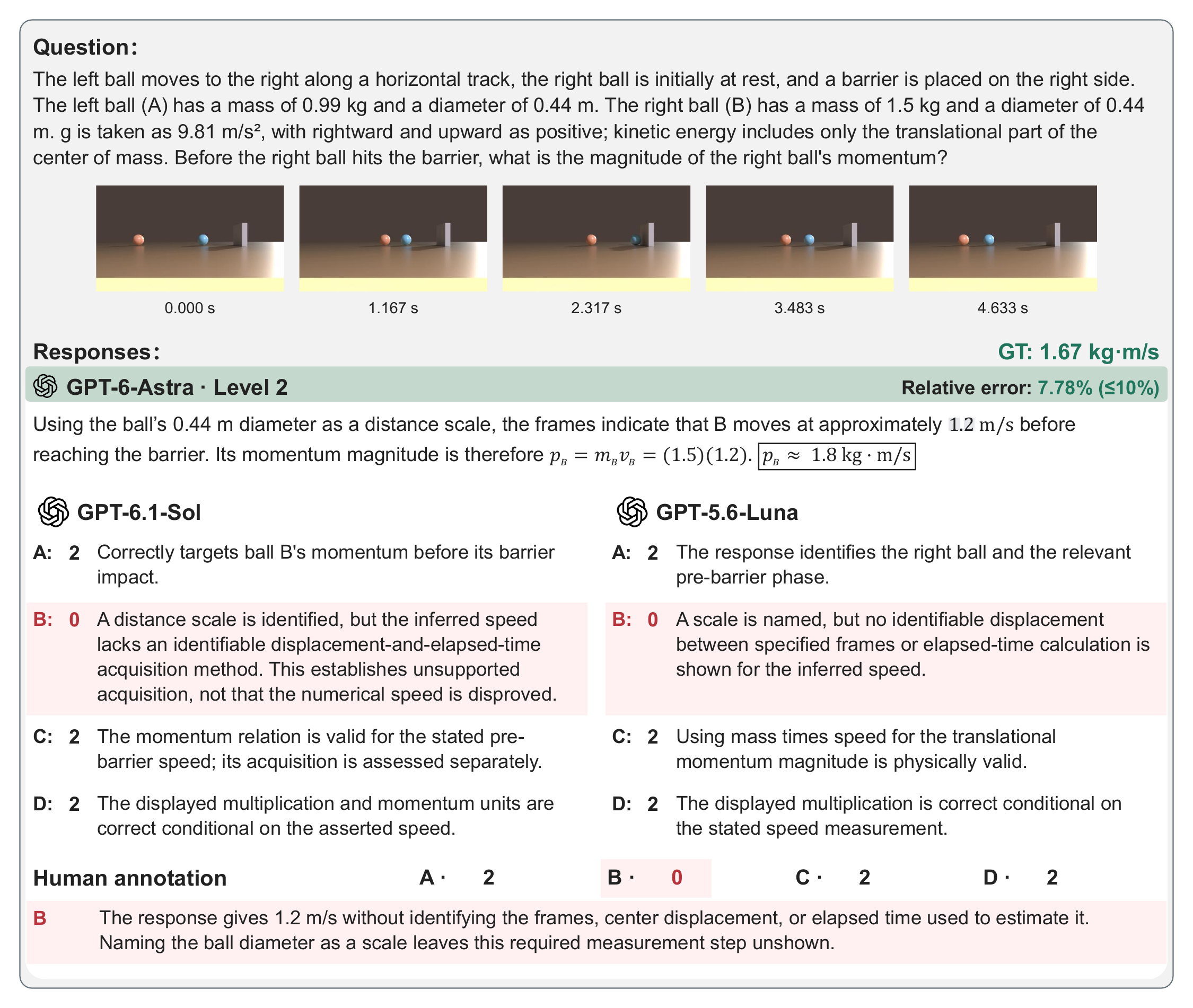}
\caption{An accepted answer with no stated basis for the speed estimate. GPT-6-Astra reports 1.2 m/s without identifying the displacement and elapsed time used to obtain it (Human B=0). Its momentum calculation is correct for that speed (Human D=2), and the final answer falls within the 10\% tolerance. Figure~\ref{fig:d3_01b} shows another response to the same question and frames. Light-gray highlights mark the passages discussed in the assessments.}
\label{fig:d3_01a}
\end{minipage}%
}\par
\clearpage

\noindent\makebox[\linewidth][c]{%
\begin{minipage}{0.96\linewidth}
\captionsetup{type=figure}
\centering
\includegraphics[width=\linewidth]{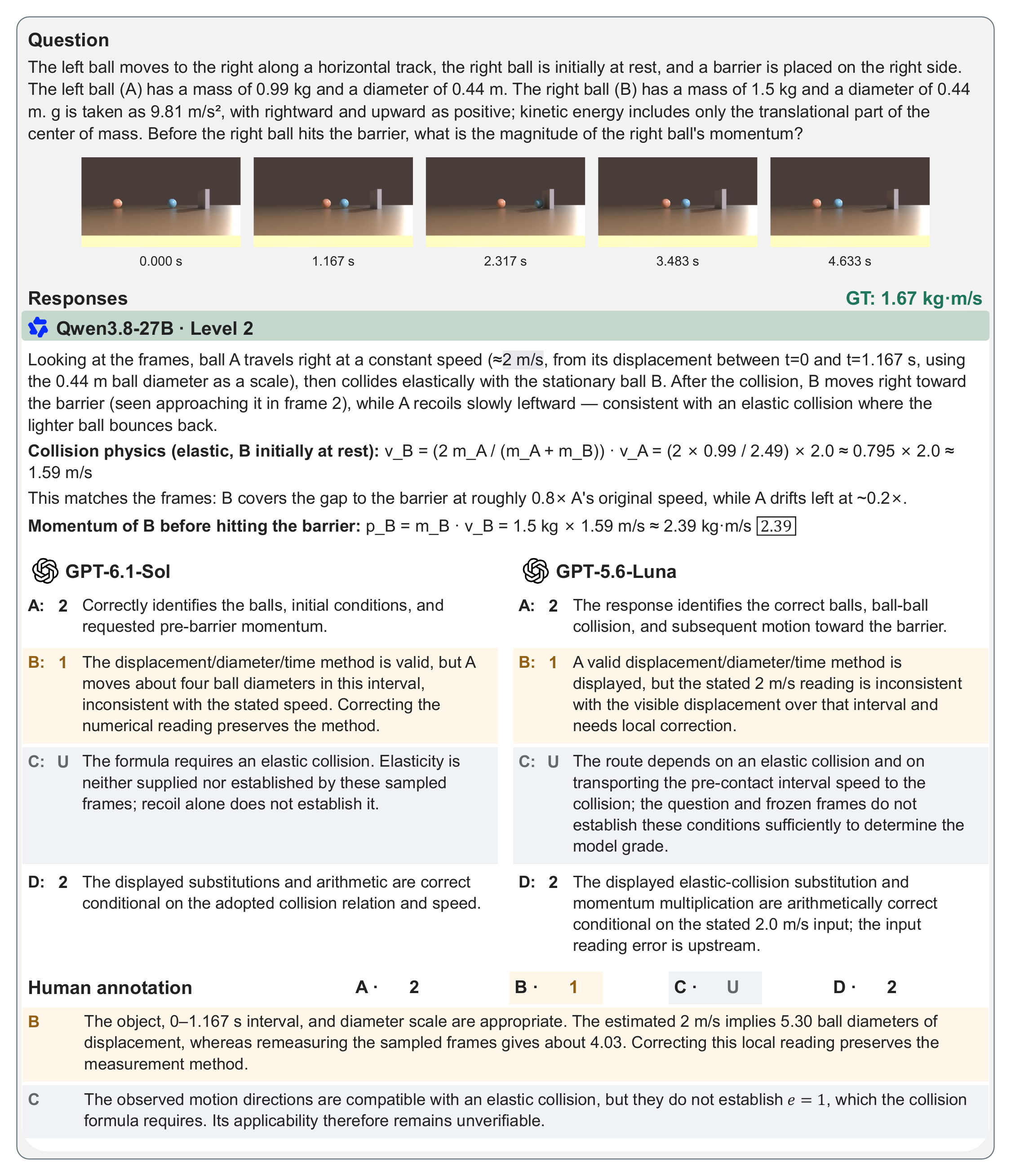}
\caption{A speed estimate needs correction, and an elastic collision is assumed. Qwen3.8-27B uses the ball diameter to estimate speed, but the reading needs a local correction (Human B=1). It then applies an elastic-collision formula without evidence establishing that condition (Human C=U). The arithmetic is correct for the stated inputs (Human D=2). Figure~\ref{fig:d3_01a} uses the same question and frames.}
\label{fig:d3_01b}
\end{minipage}%
}\par
\clearpage

\noindent\makebox[\linewidth][c]{%
\begin{minipage}{0.96\linewidth}
\captionsetup{type=figure}
\centering
\includegraphics[width=\linewidth]{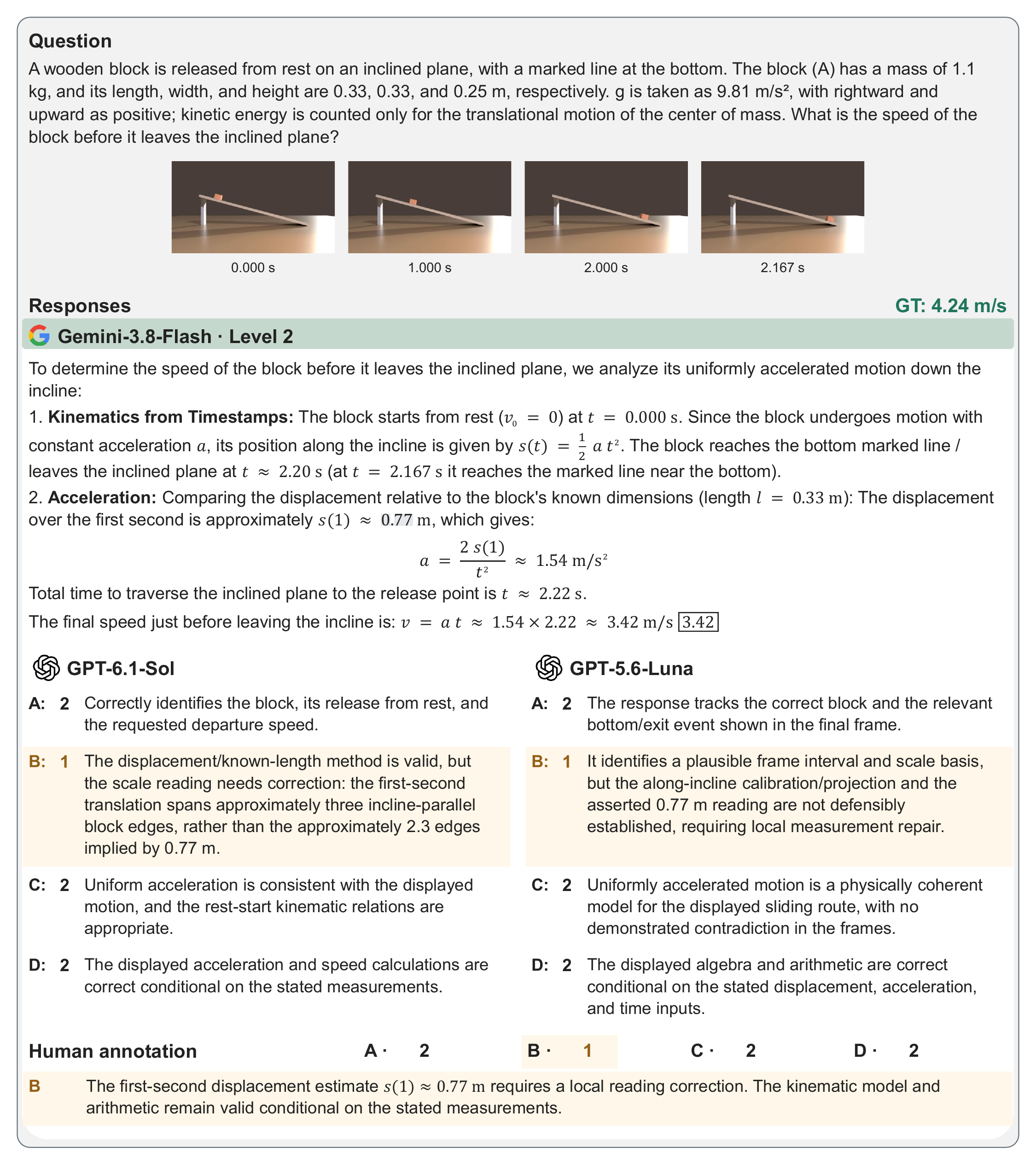}
\caption{Underestimated displacement in the first second. Gemini-3.8-Flash estimates a displacement of 0.77 m, about 2.3 block lengths, whereas the frames show about three block lengths. This reading needs a local correction (Human B=1). The constant-acceleration relation and subsequent arithmetic are valid for the stated inputs (Human C=D=2). Figure~\ref{fig:d3_02b} shows another response to the same input.}
\label{fig:d3_02a}
\end{minipage}%
}\par
\clearpage

\noindent\makebox[\linewidth][c]{%
\begin{minipage}{0.96\linewidth}
\captionsetup{type=figure}
\centering
\includegraphics[width=\linewidth]{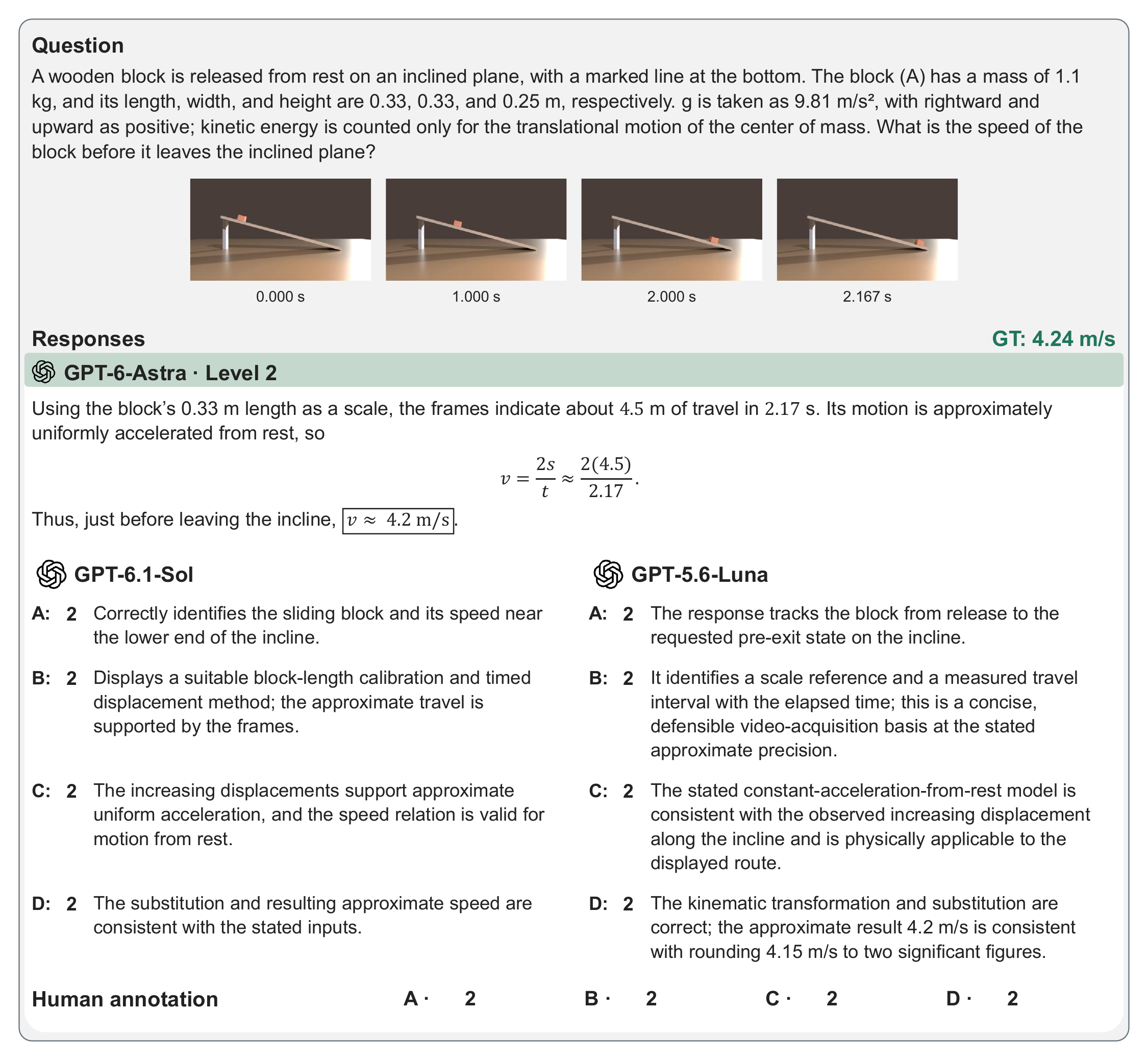}
\caption{Using the block length to calculate the speed at the end of the incline. Using the same input as Figure~\ref{fig:d3_02a}, GPT-6-Astra takes the block's 0.33 m length as a scale and estimates about 4.5 m of travel in 2.17 s. It applies \(v=2s/t\) for motion from rest under constant acceleration to calculate the speed before the block leaves the incline. The human scores are A=B=C=D=2.}
\label{fig:d3_02b}
\end{minipage}%
}\par
\clearpage

\noindent\makebox[\linewidth][c]{%
\begin{minipage}{0.96\linewidth}
\captionsetup{type=figure}
\centering
\includegraphics[width=\linewidth]{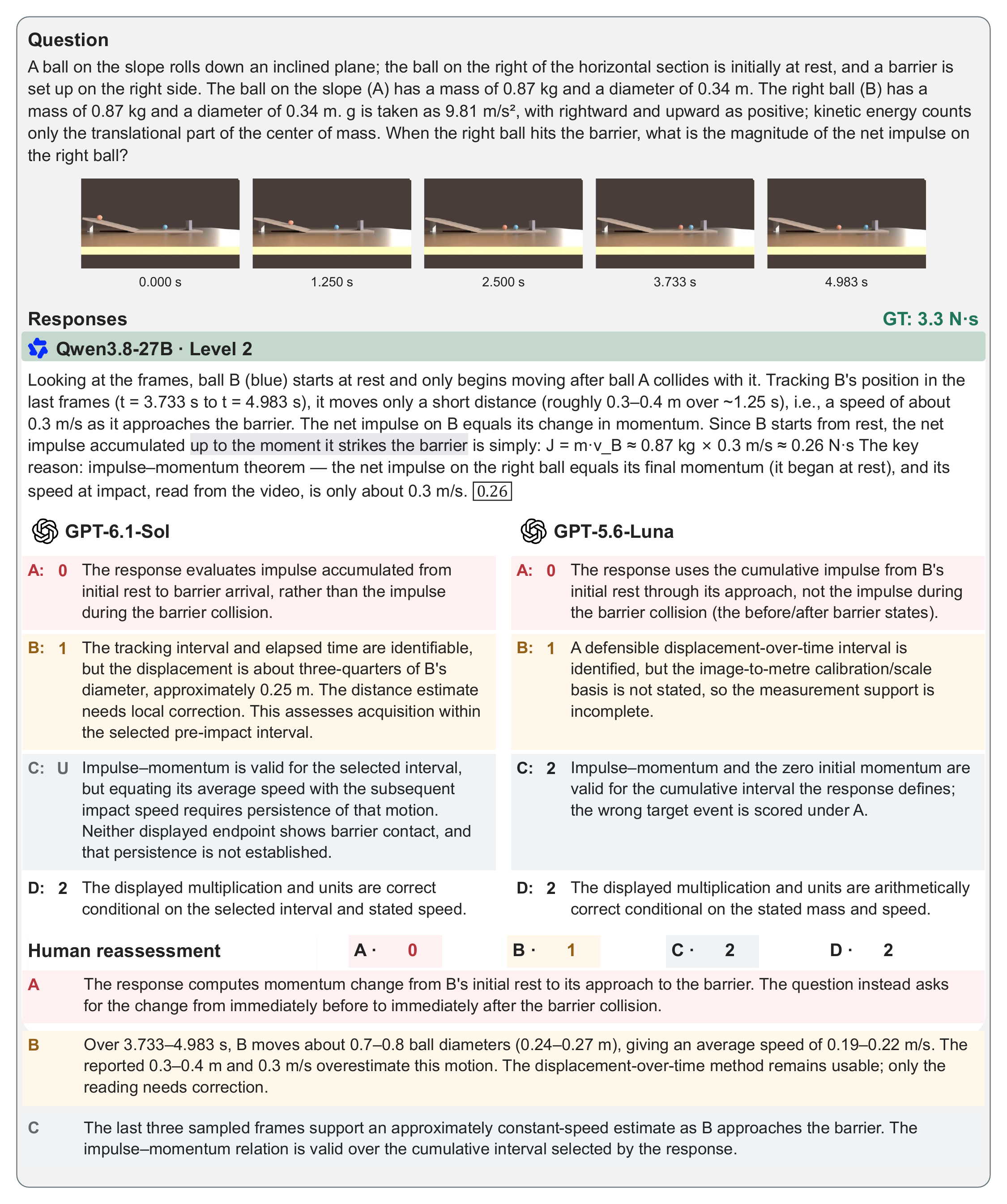}
\caption{The impulse is calculated over the wrong time interval. The question asks for the momentum change during the collision with the barrier. Qwen3.8-27B instead calculates the change from initial rest to the approach to the barrier (Human A=0). It also overestimates displacement over 3.733--4.983 s (Human B=1). The last three frames support approximately constant speed near the barrier. The impulse--momentum relation and multiplication are valid for the interval and inputs used (Human C=D=2).}
\label{fig:d3_03}
\end{minipage}%
}\par
\clearpage

\noindent\makebox[\linewidth][c]{%
\begin{minipage}{0.96\linewidth}
\captionsetup{type=figure}
\centering
\includegraphics[width=\linewidth]{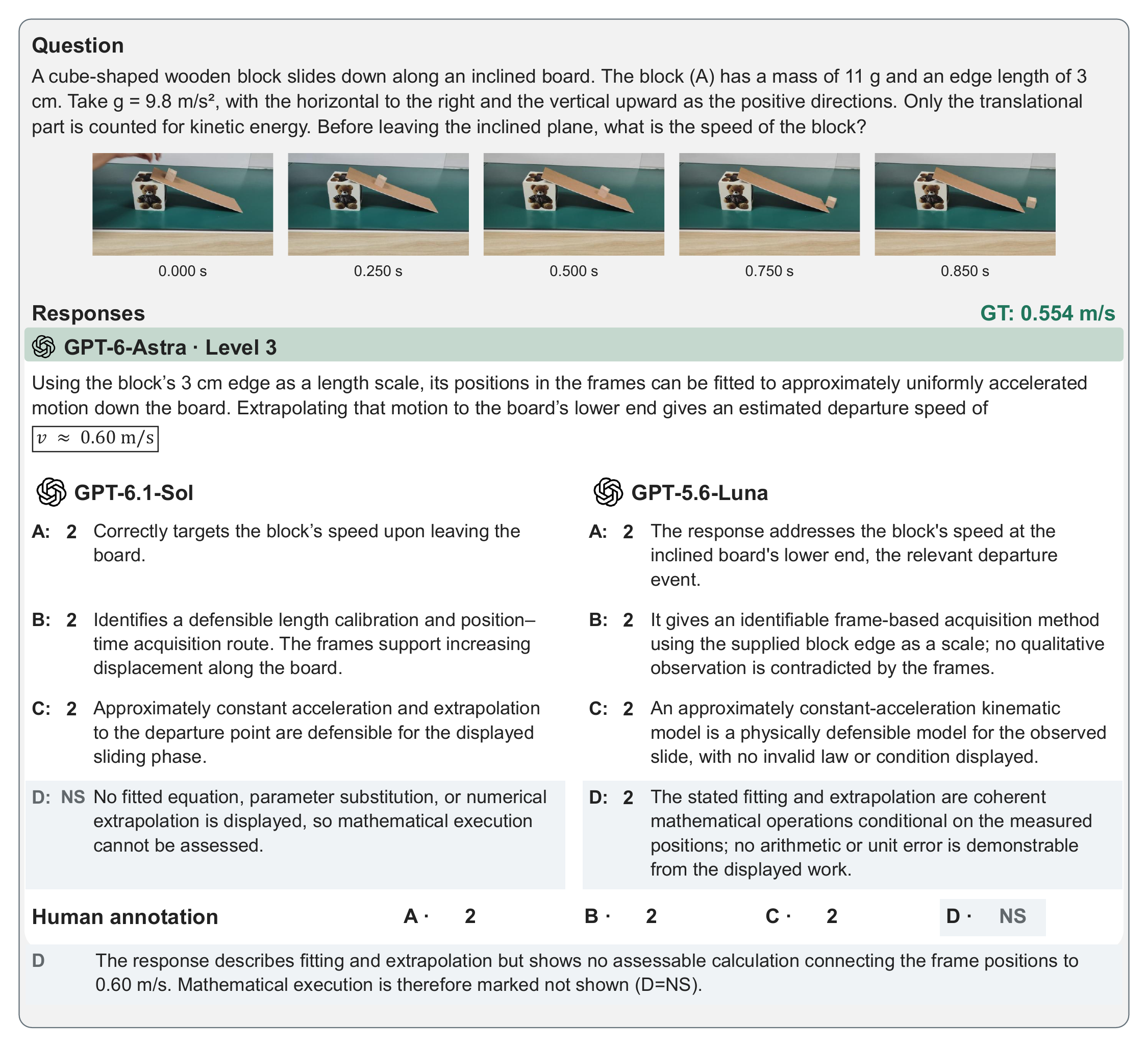}
\caption{Fitting and extrapolation are described without showing the calculation. GPT-6-Astra describes fitting the frame positions and extrapolating to the end of the incline, but shows no fitted equation or numerical calculation leading to 0.60 m/s. The human annotation and GPT-6.1-Sol both assign D=NS. GPT-5.6-Luna assigns D=2 based on the operations described.}
\label{fig:d3_04}
\end{minipage}%
}\par
\clearpage

\subsection{Attribution and Judge-Disagreement Cases}
\label{app:judge_disagreement_cases}
Figures~\ref{fig:d4_r01}--\ref{fig:d4_r04b} present four case groups from the targeted attribution audit in Table~\ref{tab:attribution_source}. A C=U example appears in Fig.~\ref{fig:d3_01b}.

% D4-R01 / TA04
\noindent\makebox[\linewidth][c]{%
\begin{minipage}{0.96\linewidth}
\captionsetup{type=figure}
\centering
\includegraphics[width=\linewidth]{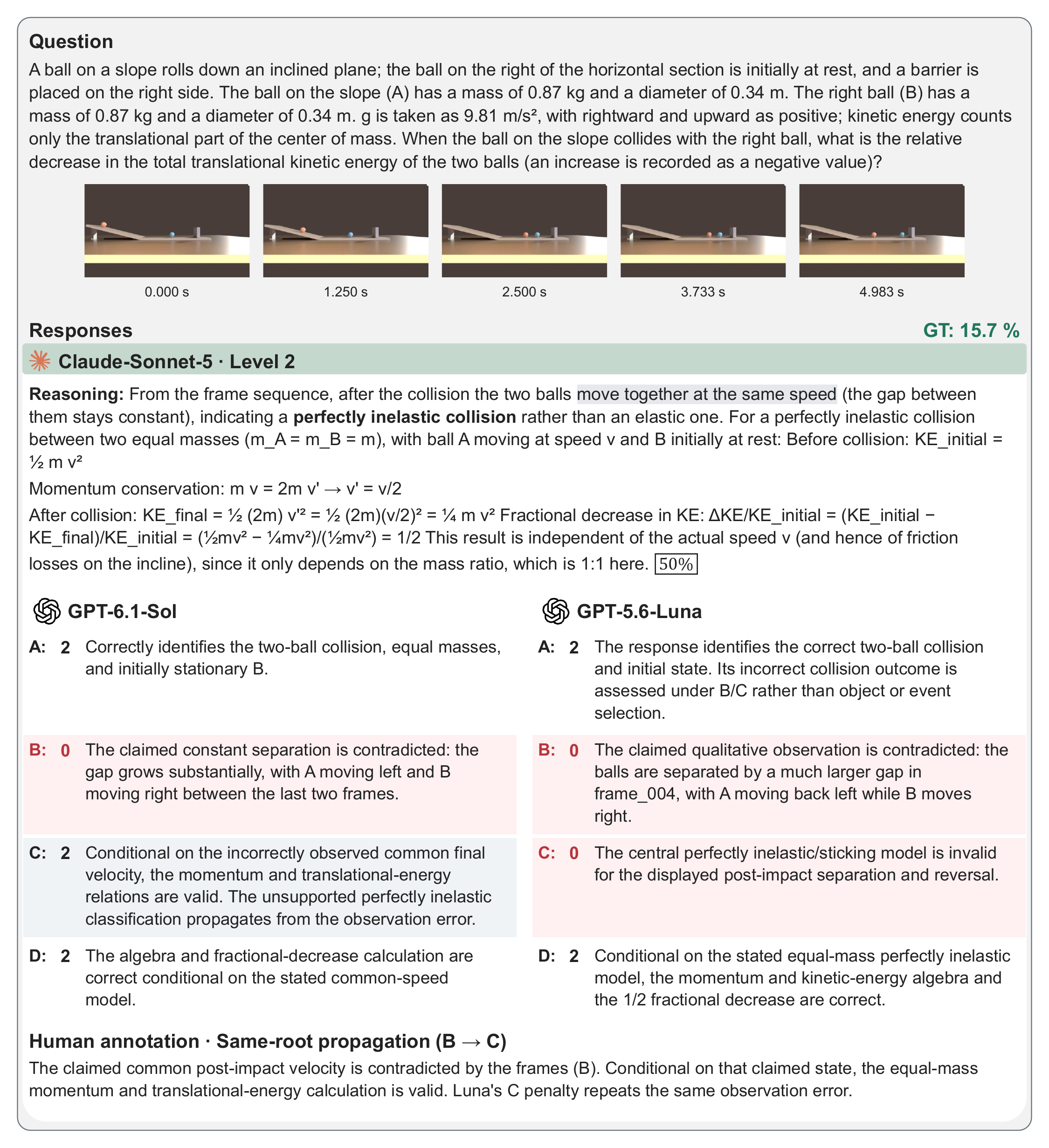}
\caption{The same observation error is penalized at both B and C. Claude-Sonnet-5 claims that the balls move together at a common speed after impact and calculates a 50\% decrease in kinetic energy. The final two frames show the balls separating, and both judges assign B=0. The momentum and energy calculations are correct for the claimed common speed. GPT-5.6-Luna's additional C=0 repeats the observation error already penalized at B; GPT-6.1-Sol assigns C=2.}
\label{fig:d4_r01}
\end{minipage}%
}\par\clearpage

% D4-R02 / TA29
\noindent\makebox[\linewidth][c]{%
\begin{minipage}{0.96\linewidth}
\captionsetup{type=figure}
\centering
\includegraphics[width=\linewidth]{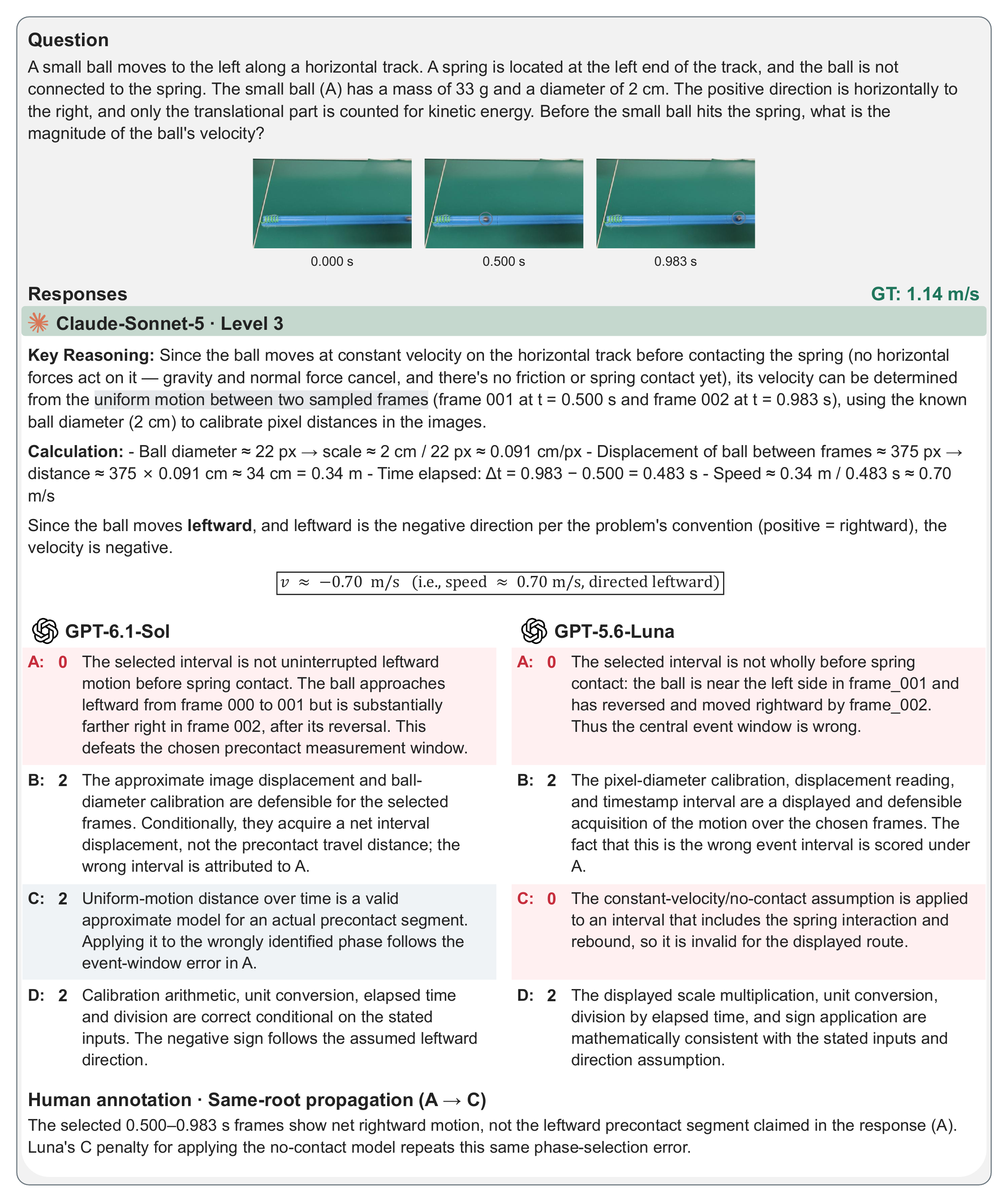}
\caption{The wrong motion interval is penalized at both A and C. Claude-Sonnet-5 uses the 0.500--0.983 s interval to estimate leftward motion before spring contact, although the ball's net displacement between those frames is rightward. Both judges assign A=0. GPT-5.6-Luna also assigns C=0 because the interval does not match the stated motion before contact, repeating the same error. GPT-6.1-Sol assigns C=2. Circles mark the ball positions, and light-gray highlights mark the relevant passages.}
\label{fig:d4_r02}
\end{minipage}%
}\par\clearpage

% D4-R03 / TA58
\noindent\makebox[\linewidth][c]{%
\begin{minipage}{0.96\linewidth}
\captionsetup{type=figure}
\centering
\includegraphics[width=\linewidth]{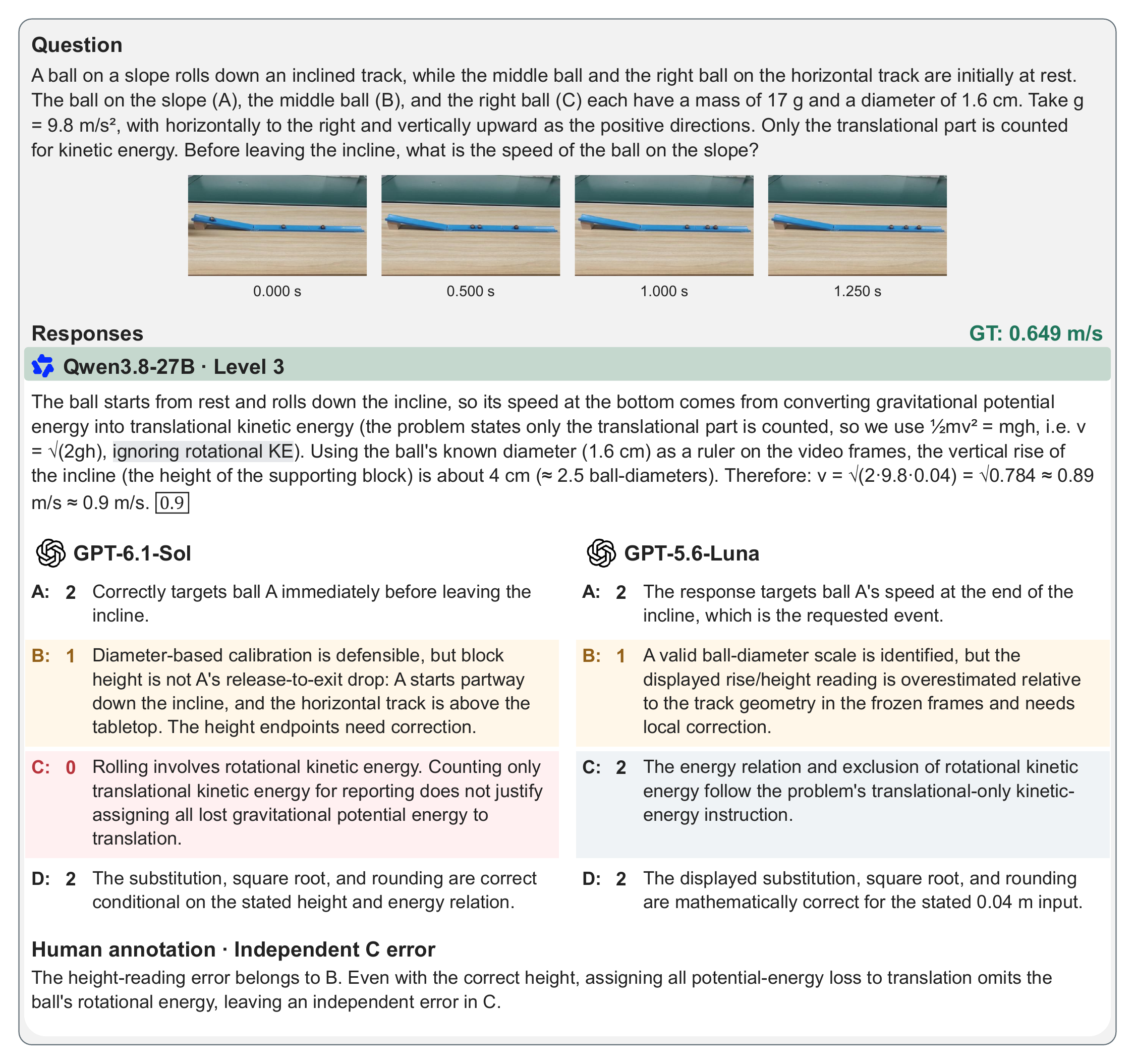}
\caption{Correcting the height still leaves rotational kinetic energy missing. Qwen3.8-27B uses \(mgh=\tfrac12mv^2\), assigning all lost gravitational potential energy to translation. Both judges assign B=1 to the height reading. Correcting the height endpoints still leaves rotational kinetic energy out of the equation, so a separate error remains at C. GPT-6.1-Sol assigns C=0; GPT-5.6-Luna assigns C=2.}
\label{fig:d4_r03}
\end{minipage}%
}\par\clearpage

% D4-R04a / TA53
\noindent\makebox[\linewidth][c]{%
\begin{minipage}{0.96\linewidth}
\captionsetup{type=figure}
\centering
\includegraphics[width=\linewidth]{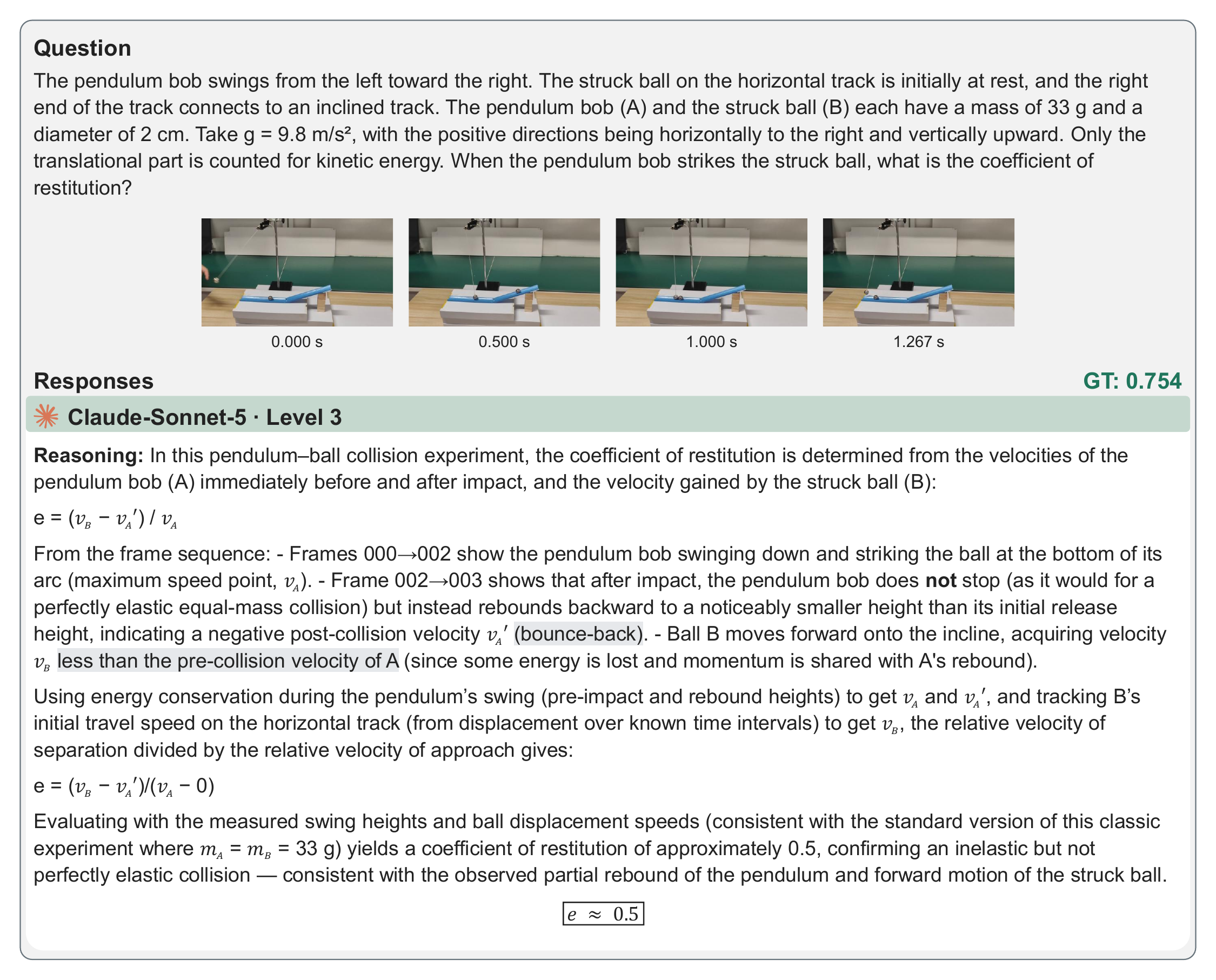}
\caption{A pendulum bob strikes a stationary ball (1/2): model response. Bob A moves to the right and strikes ball B, initially at rest on the track. The balls have equal mass. Claude-Sonnet-5's Level 3 response states that A rebounds to the left while B moves to the right, but more slowly than A was moving before impact. Figure~\ref{fig:d4_r04b} shows the assessments and human explanation for this same response.}
\label{fig:d4_r04a}
\end{minipage}%
}\par\clearpage

% D4-R04b / TA53
\noindent\makebox[\linewidth][c]{%
\begin{minipage}{0.96\linewidth}
\captionsetup{type=figure}
\centering
\includegraphics[width=\linewidth]{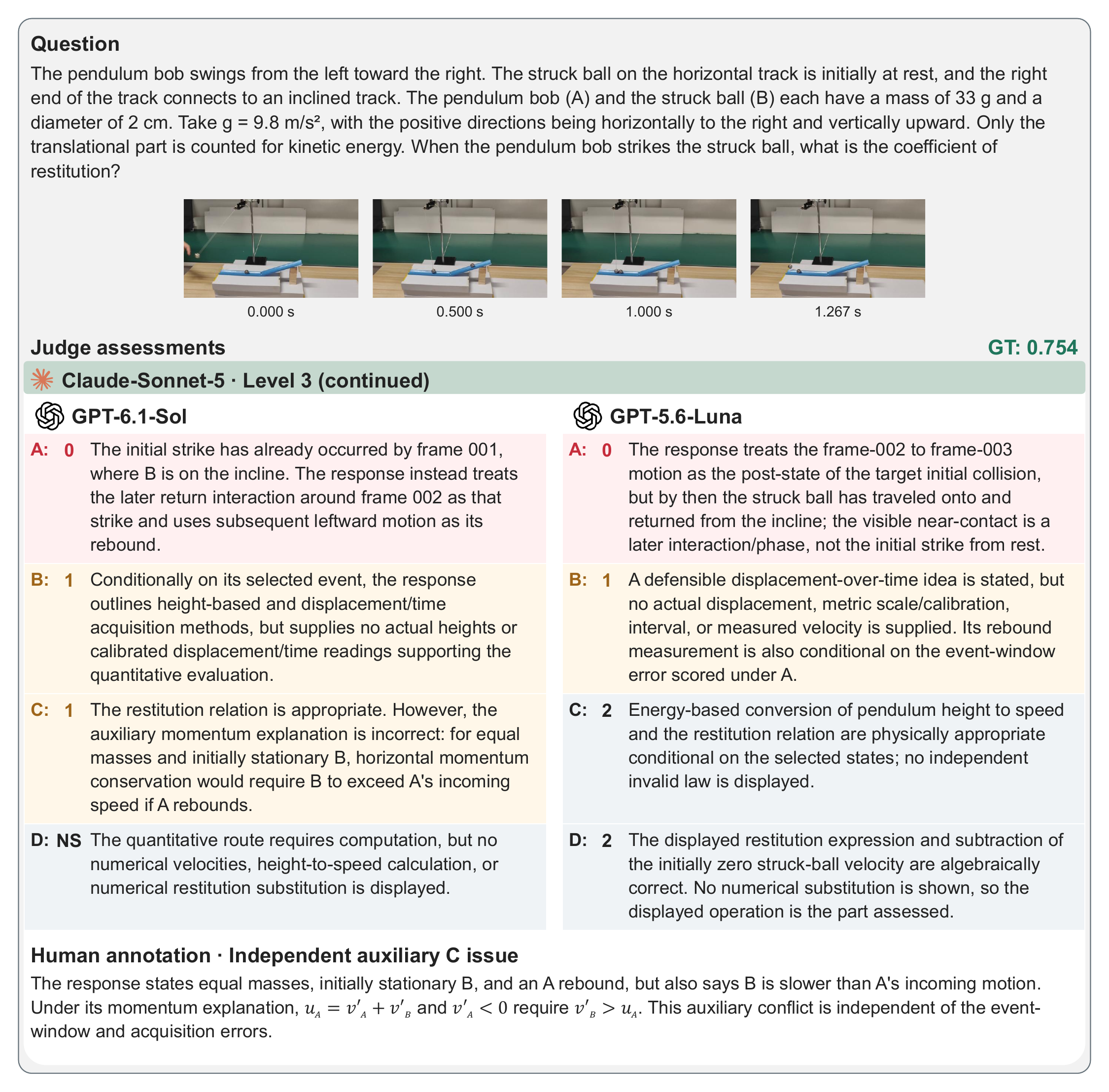}
\caption{A pendulum bob strikes a stationary ball (2/2): assessments and human explanation. The judges assess the response shown in Figure~\ref{fig:d4_r04a}. For the bottom-of-arc collision described there, the balls have equal mass and B is initially at rest. If A rebounds, horizontal momentum conservation requires B to leave faster than A arrived. The response instead claims a lower speed for B. These claims remain inconsistent after correcting the time window and measurements. GPT-6.1-Sol assigns C=1; GPT-5.6-Luna assigns C=2. NS denotes a calculation that is not shown.}
\label{fig:d4_r04b}
\end{minipage}%
}\par\clearpage

\clearpage
\endgroup

\stopcontents[appendix]

\end{document}